\documentclass[10pt,twocolumn,letterpaper]{article}

\usepackage[pagenumbers]{cvpr} % To force page numbers, e.g. for an arXiv version

\usepackage{cuted}   % strip environment
\usepackage{caption} % \captionof

\definecolor{cvprblue}{rgb}{0.21,0.49,0.74}
\usepackage[pagebackref,breaklinks,colorlinks,allcolors=cvprblue]{hyperref}

\usepackage{booktabs,graphicx,amsmath}
\usepackage{dsfont}
\usepackage{placeins}
\usepackage{bibunits}
\usepackage{colortbl}
\definecolor{imgblue}{HTML}{CE419E}
\definecolor{molteal}{HTML}{227C70}
\definecolor{amber}{HTML}{B77320}
\definecolor{cream}{HTML}{FFF8EC}
\definecolor{beige}{HTML}{DFC8A7}
\definecolor{negpurple}{HTML}{8256A3}
\definecolor{inkmuted}{HTML}{637080}
\newcommand{\std}[1]{{\scriptsize$\,\pm$#1}}

\newcommand{\gr}[1]{#1} % reference rows: plain black text
\newcommand{\ours}{\rowcolor{cream}}
\newcommand{\oursname}{\textcolor{amber}{\textbf{BRUSH}} (ours)}
\newcommand{\oursrule}{\arrayrulecolor{beige}\midrule\arrayrulecolor{black}}
\newcommand{\vsrow}[2]{\multicolumn{#1}{@{}r}{\scriptsize\textcolor{amber}{\textit{#2}}}}
\newcommand{\dpospct}[1]{{\scriptsize\textcolor{amber}{+#1\%}}}
\newcommand{\dpos}[2]{{\scriptsize\textcolor{amber}{+#1 (+#2\%)}}}

\usepackage[T1]{fontenc}

\def\confName{CVPR}
\def\confYear{2027}

\title{BRUSH: Bottleneck Retrieval Using Stain-level Human-interpretable concepts}

\author{%
    Sebastian~Musiał\textsuperscript{1,2},\quad
    Michał~Szymocha\textsuperscript{1,3},\quad
    Matthias~Zeppelzauer\textsuperscript{4}\\
    Bartosz~Zieliński\textsuperscript{1,5},\quad
    Tomasz~Danel\textsuperscript{6},\quad
    Dawid~Rymarczyk\textsuperscript{1,7,*}\\[4pt]
    { \textsuperscript{1} Faculty of Mathematics and Computer Science, Jagiellonian University}\\
  { \textsuperscript{2} Doctoral School of Exact and Natural Sciences, Jagiellonian University}\\
  { \textsuperscript{3} Faculty of Computer Science, AGH University of Krakow}\\
  { \textsuperscript{4} Institute of Creative Media Technologies, University of Applied Sciences St. Pölten}\\
  {\textsuperscript{5} Jagiellonian Center for Artificial Intelligence, Jagiellonian University}\\
  { \textsuperscript{6} Faculty of Chemistry, Jagiellonian University}\\
{\textsuperscript{7} Ardigen SA}\\[4pt]
{\small \textsuperscript{*} Corresponding author: \texttt{dawid.rymarczyk@uj.edu.pl}}
}
\begin{document}
\maketitle
\begin{strip}
    \centering
    \includegraphics[width=0.92\textwidth]{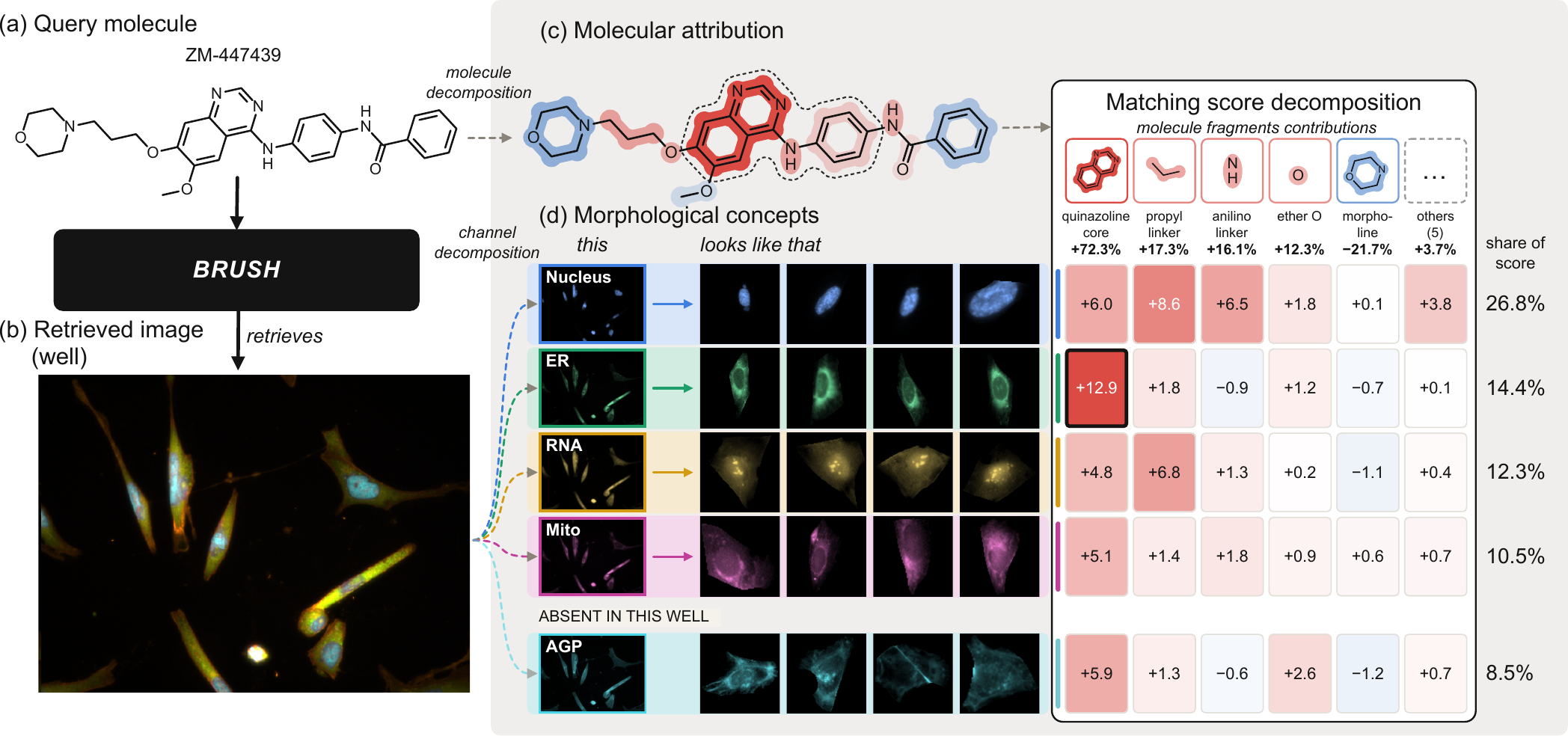}
    \captionsetup{hypcap=false}
\captionof{figure}{\textbf{Retrieval example with explanation from BRUSH.} (a)~Query molecule ZM-447439, a selective Aurora kinase inhibitor~\cite{ditchfield2003aurora}. (b)~Retrieved well image showing sparsely distributed, elongated cells. (c)~Molecular attribution: red and blue mark fragments that increase and decrease the molecule--well matching score, respectively (darker: larger contribution). The attribution concentrates on the 4-anilinoquinazoline core, the hinge-binding scaffold of this inhibitor class~\cite{stamos2002structure,abdel2024recent}. (d)~Morphological concepts used to explain the match, each shown with the corresponding imaging channel of the retrieved well (\emph{this}) and example cells of the concept (\emph{looks like that}). The leading concepts show elongated cells (authors derived the name); the last row is an AGP concept that is absent in this well and that the molecule also predicts to be absent, so it still adds to the score. \emph{Matching score decomposition:} columns are molecule fragments, rows are the concepts of~(d). Each cell gives the percentage of the matching score contributed by that fragment through that concept.}
\captionsetup{hypcap=true}
    \label{fig:teaser}
\end{strip}
\begin{abstract}
Retrieving molecules from Cell Painting images, and images from molecules, is becoming a standard tool for linking chemistry to cell biology. But a match alone says little: to understand a mechanism or improve a drug candidate, scientists need to know which chemical group causes which cellular change. Current retrieval models cannot answer this, nor let scientists steer the search toward the effect they care about. To make this possible, we introduce BRUSH, which represents molecules and cells in a shared space of interpretable concepts. Each concept has two faces: on the molecular side, it is expressed by chemical fragments, and on the image side, by prototypical cells in a single fluorescence channel. Every retrieval can therefore be traced to the fragments, concepts, and individual cells behind it. Moreover, a scientist can steer the retrieval by removing a fragment from the query molecule or excluding the cells that carry a concept from the query well, and directly observe how the ranking changes. BRUSH outperforms black-box retrieval models while using a fraction of their parameters. On a synthetic screen with predefined causes, it recovers the true fragment, cellular change, and affected cells. Molecule–phenotype retrieval can thus be both accurate and interpretable, making it a practical tool for mechanism discovery and drug design. The code and dataset are available at \url{https://github.com/gmum/BRUSH}.
\end{abstract}
\begin{figure*}[t]
    \centering
    \includegraphics[width=0.86\linewidth]{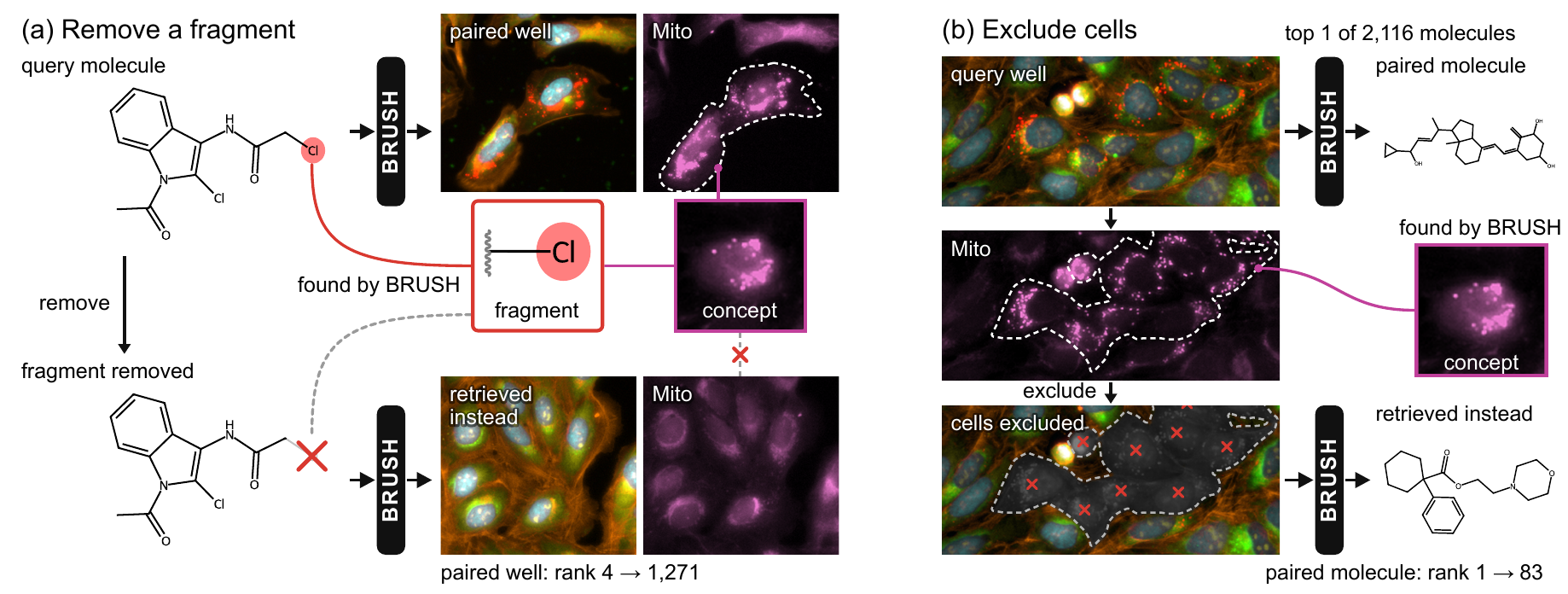}
    \caption{\textbf{Steering with BRUSH.} (a)~Remove a fragment (molecule-to-well retrieval): BRUSH links the highlighted chlorine to a mitochondrial (Mito) concept. Removing it drops the paired well from rank 4 to 1,271 of 2,116, and BRUSH instead retrieves a well in which this concept is not active. (b)~Exclude cells (well-to-molecule retrieval): BRUSH points to the same concept. Excluding the 54 of 588 cells in which it is active changes the retrieved molecule: the paired molecule falls from rank 1 to 83 of 2,116, whereas excluding 54 random cells never moves it (1,000 draws).}    \label{fig:interventionfig2}
    \vspace{-12pt}
\end{figure*}

\section{Introduction}
\label{sec:intro}
\begin{figure}[t]
    \centering
    \includegraphics[width=\linewidth]{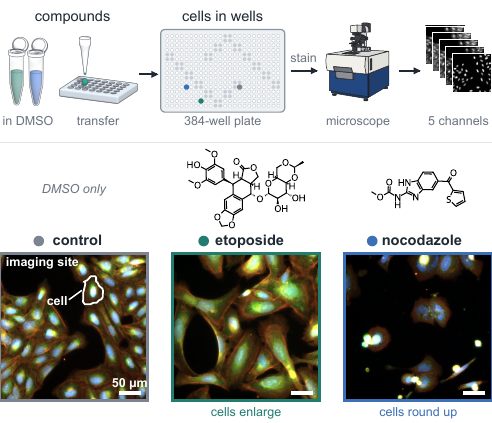}
    \caption{\textbf{A Cell Painting experiment.} Compounds are added to cells in plate wells, which are then stained with fluorescent dyes and imaged in five channels. Compared with the control, each compound visibly changes cell morphology~\cite{bray2017dataset}.}
    \label{fig:preliminaries}
    \vspace{-20pt}
\end{figure}

A compound’s effect on a cell may be seen in its morphology. Cell Painting (CP) captures this effect at scale by staining cellular structures such as the nucleus and mitochondria, and imaging the resulting phenotype~\cite{bray2017dataset, chandrasekaran2023jump}. In such a screen, cells grow in plates divided into small \textit{wells}, and each well is treated with one known compound and imaged (\cref{fig:preliminaries}). Each screen therefore yields pairs of a molecule and images of the cells it treated. 
Recent methods leverage contrastive learning based on these pairs to align the two modalities in a shared space~\cite{lu2026cellclip, sanchez2023cloome}, enabling retrieval in both directions. Phenotype-to-molecule retrieval supports mechanism-of-action (MoA) discovery by matching an uncharacterized compound to known ones with similar effects~\cite{ljosa2013comparison}, while molecule-to-phenotype retrieval enables virtual phenotypic screening of compounds before they reach the lab~\cite{fradkin2024molecules}. However, in current state-of-the-art models, each retrieved match comes with a similarity score, but no reason. They lack in providing indications that tell the biologist which morphological changes, in which channels, made a molecule the match~\cite{serrano2026progress}.

To address this, we introduce BRUSH, a retrieval model that explains every match by design. Instead of training a black-box model and explaining it afterwards with a separate method, BRUSH compares molecules and wells only through a shared set of interpretable concepts. Each concept has two sides. In the image, it is a prototype of single-cell appearance in one stain, such as condensed nuclei in the DNA channel. In the molecule, it is expressed by the chemical fragments that contribute to it. Wells and molecules thus both get one value per concept. For a well, it measures how much more or less its cells show the concept than a learned reference, and for a molecule, how strongly its fragments are predicted to change it. Because the matching score is computed from these shared concepts, it decomposes exactly into contributions of concepts and fragments, and can be traced down to individual cells (\cref{fig:teaser}). Each match thus shows which fragments raise the score, through which concepts, and which cells express these concepts. Learning such concepts is challenging because existing datasets do not annotate which morphological changes a compound causes. They only record which compound treated which well, so BRUSH learns the concepts from these image–molecule pairs alone.

We evaluate BRUSH on three datasets for both retrieval directions: two real-world Cell Painting datasets (Bray et al.~\cite{bray2017dataset} and JUMP-CP~\cite{chandrasekaran2023jump}), and a novel synthetic one  -- FunnyCells -- that we introduce, where the ground-truth concepts are known. BRUSH matches or surpasses black-box models such as CellCLIP~\cite{lu2026cellclip} in retrieval accuracy while explaining every match. The learned concepts correlate with biological knowledge as they can be used to recover known mechanisms of action. Finally, because the score is a sum of concept contributions, the explanations are faithful by construction. This allows interventions that can steer the retrieval process as presented in~\cref{fig:interventionfig2}.
Our contributions are as follows:
\begin{itemize}
\item We introduce BRUSH, a retrieval model for Cell Painting that is interpretable by design: it learns concepts end-to-end from image-molecule pairs alone.
\item We introduce FunnyCells, a synthetic benchmark with ground-truth concepts for evaluating whether retrieval models recover and explain the concepts behind a match.
\item We show that BRUSH matches or surpasses black-box models in both retrieval directions, that its concepts align with known mechanisms of action, and that its explanations are faithful, as verified by test-time interventions.
\end{itemize}
\section{Related Work}

\noindent \textbf{Representations of Cell Painting Images.} Early work on image-based profiling introduced CellProfiler that produces human-defined features~\cite{carpenter2006cellprofiler,caicedo2017data}. These features number over a thousand and are highly correlated, so individual features rarely correspond to a morphological change a biologist can recognize~\cite{seal2024biomorph}. Attempts to make them interpretable, such as MoA subprofiles~\cite{pahl2023subprofile} and BioMorph~\cite{seal2024biomorph}, rely on reference compounds or Cell Health assays instead of learning from data. They furthermore do not incorporate molecular structure. In contrast, deep models learn features directly from pixels, using weak supervision from treatment labels~\cite{caicedo2018weakly,moshkov2024learning}, masked autoencoders~\cite{kraus2024masked}, or channel-adaptive transformers~\cite{bourriez2024chadavit}. Borowa et al.~\cite{borowa2024decoding} compare such representations for phenotypic screening and point out the need of their interpretation. 

A second line of works connects morphology with chemistry. CLOOME~\cite{sanchez2023cloome} contrasts images with molecular fingerprints. MolPhenix~\cite{fradkin2024molecules} adds a pretrained phenomic encoder and deals with batch effects and inactive molecules, MINER~\cite{rao2025miner} recalibrates negative pairs, and CellCLIP~\cite{lu2026cellclip} aligns per-channel DINOv2 features with molecules encoded as text. InfoAlign~\cite{liu2025infoalign} learns molecular representations from a graph of molecules, genes, and morphology profiles, PhenMol~\cite{lin2026phenmol} separates shared and private information to preserve chemical neighborhoods, and PhAME~\cite{janisiow2026phame} edits a seed molecule toward a target Cell Painting or transcriptomic phenotype with latent diffusion. Apart from generation, above models provide only an embedding and a similarity score but no explanations. BRUSH uses the same paired supervision, but its shared space is made of stain-specific concepts, so the score itself can be traced back to its causes.
\begin{figure*}[t]
    \centering
    \includegraphics[width=1\linewidth]{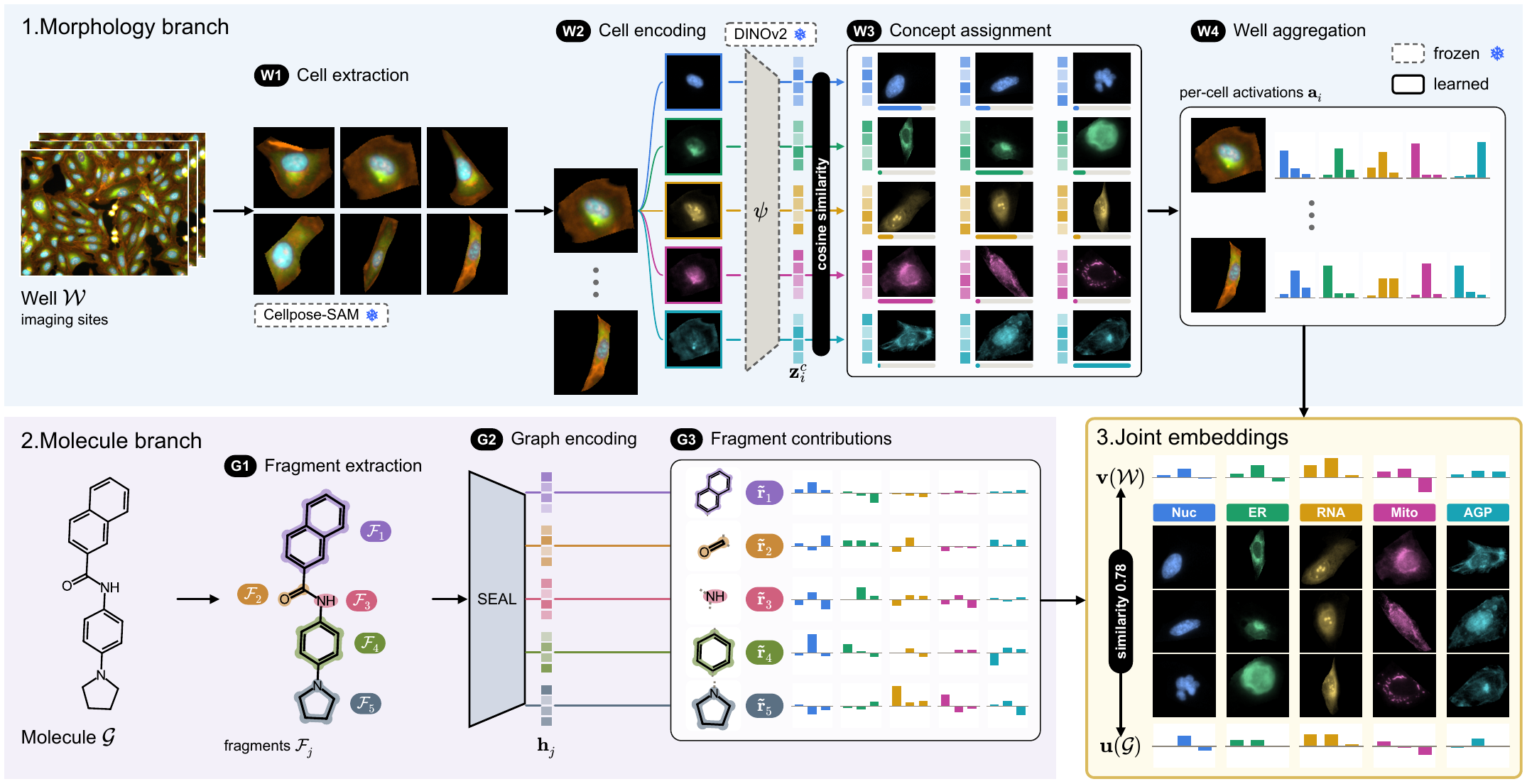}
    \caption{\textbf{Overview of BRUSH.} (1) Morphology branch: Each cell of a well $\mathcal{W}$ is encoded per stain by a frozen DINOv2 and assigned to learned prototypes by cosine similarity, then averaging the activations $\mathbf{a}_i$ over cells gives $\mathbf{v}(\mathcal{W}).$ (2) Molecule branch: SEAL~\cite{musial2025fragment} maps each fragment $\mathcal{F}_j$ of the molecule $\mathcal{G}$ to a contribution $\tilde{\mathbf{r}}_j$, their aggregation is $\mathbf{u}(\mathcal{G})$. (3) Joint embeddings: Training makes $\mathbf{v}(\mathcal{W})$ and $\mathbf{u}(\mathcal{G})$ of a matching pair similar, score decomposes over concepts, cells and fragments.}
    \label{fig:architecture}
    \vspace{-10pt}
\end{figure*}

\noindent \textbf{Interpretable retrieval, prototypes, and concepts.} Part-prototype networks explain a prediction by comparing parts of the input with learned prototypes~\cite{chen2019protopnet}. Later variants share prototypes across classes~\cite{nauta2023pipnet,rymarczyk2022protopool}, and ProtoQuant~\cite{janusz2026protoquant} quantizes them into a codebook on top of a frozen backbone, although it still classifies from continuous similarity scores. ProtoMIL~\cite{rymarczyk2022protomil} extends the idea to bags of instances, which fits a well made of many cells. Only a few works use prototypes for similarity. ProtoMetric~\cite{ukai2023protometric} adapts ProtoPNet to similarity learning, and DIML~\cite{zhao2021diml} writes the similarity of two images as a sum of part-wise contributions found by optimal matching of their feature maps. Both work within a single modality. An alternative approach is concept bottleneck models (CBMs), which route a prediction through human-readable concepts~\cite{koh2020concept}. Recent work in this direction leverages language models to describe the concepts~\cite{yuksekgonul2023posthoc,oikarinen2023labelfree}, decompose frozen CLIP embeddings over a text dictionary~\cite{bhalla2024splice}, or name discovered concepts afterwards~\cite{rao2024dncbm}. CFM~\cite{wittenmayer2026cfm} builds a spatially grounded concept dictionary on a language-aligned backbone and names its concepts from a text vocabulary. DisParQ~\cite{pardyl2026disparq} learns discrete part concepts from a frozen vision-only backbone without labels or language, and Donhauser et al.~\cite{donhauser2025dictionary} apply dictionary learning to microscopy foundation models. Only few works share concepts across modalities. SHARCS~\cite{dominici2023sharcs} maps concepts of different modalities into one space for multimodal prediction, while Multimodal CBMs~\cite{shi2026mmcbm} and EZPC~\cite{ozdemir2026ezpc} compare image and text through concepts on top of CLIP, using text-defined concepts on natural images. Additive MIL~\cite{javed2022additive} shows that a bag-level score can be decomposed exactly into instance contributions. None of these works, however, targets molecule-phenotype retrieval. BRUSH for the first time brings all necessary ingredients together: its concepts are learned end-to-end without annotations or text, each concept belongs to one stain and is expressed by cells in the image and by chemical fragments in the molecule, and every match can be traced to concepts, fragments, and individual cells.
\section{BRUSH}
BRUSH (Bottleneck Retrieval Using Stain-level Human-interpretable concepts) describes a molecule and the cells treated with it using the same set of interpretable concepts (see Figure~\ref{fig:architecture} for an overview). Each concept is defined on the image side as a learned prototype of single-cell appearance in one stain channel. The molecule side has no prototypes and maps chemical fragments onto the same concepts. 

\noindent \textbf{Preliminaries.}
Cell Painting captures cell morphology by staining cells with fluorescent dyes (\cref{fig:preliminaries}). Each dye highlights different structures, such as nuclei or mitochondria. Cells are cultured in plates that hold a grid of small \emph{wells}. In each well, a microscope takes images at several positions, called \emph{imaging sites}. Each site image shows many cells in several fluorescence channels. Plates that are processed together form an \emph{experimental batch}.
Each well is treated with one compound, so our data can be described as pairs $(\mathcal W,\mathcal G)$ of a well and its compound. We represent the well as the set of its site images, $\mathcal W=\{I_1,\ldots,I_S\}$, where $I_s\in\mathbb R^{H\times W\times C}$ has height $H$, width $W$ and $C$ channels. We represent the compound as a molecular graph $\mathcal G=(V,E)$, whose nodes are atoms and edges are bonds.

\subsection{Morphology branch}
\label{sec:morphology}
To represent a well $\mathcal W$, we first extract individual cells from its imaging sites (Step~W1). We then encode each cell separately for each fluorescence channel (Step~W2). Next, we compare the cell features (embeddings) with learned prototypes to obtain concept activations (Step~W3). Finally, we aggregate these activations across cells and imaging sites to represent the well (Step~W4).

\noindent \textbf{Step~W1. Cell identification and extraction.}
We use Cellpose-SAM~\cite{pachitariu2025cellpose} to identify single cells in each site image and extract a crop containing all fluorescence channels for each cell. See details in Supplement~\cref{sec:app_morphology}.

\noindent \textbf{Step~W2. Cell image encoding.}
We encode each fluorescence channel of a cell separately, so that the structures highlighted by different stains stay independent and every concept refers to a single channel. Let $x_i^c$ be the crop of cell $i$ in channel $c$. We repeat this grayscale image across the three input channels of a frozen DINOv2 encoder $\psi$~\cite{oquab2023dinov2} and center its output:
\begin{equation}
    \mathbf z_i^c=\psi(x_i^c)-\mathbf m_c
    \in\mathbb R^D,
    \label{eq:cell_features}
\end{equation}
where $\mathbf m_c$ is the average of $\psi(x_i^c)$ over all cells $i$ in the training wells and $D$ is the feature dimension of $\psi$. We center because the DINOv2 features of cells lie in a narrow cone. Without centering, their cosine similarities to the prototypes are almost equal~\cite{liang2022mind}.

\noindent \textbf{Step~W3. Concept identification and assignment.}
We describe all cells with one set of morphological concepts. For each fluorescence channel $c$, we learn a separate bank of $K_c$ prototypes $\mathbf p_1^c,\ldots,\mathbf p_{K_c}^c\in\mathbb R^D$. Each prototype is a vector in the cell feature space and defines one concept of that channel.

\noindent We compare each cell feature $\mathbf z_i^c$ with the prototypes of its channel using cosine similarity~\cite{moffett2026cosine} and convert the scores into soft assignments via softmax to obtain concept activations:
\begin{equation}
    a_{ik}^c
    = \operatorname{softmax}_{k}\bigl(
      \operatorname{cos}(\mathbf z_i^c  ,\mathbf p_k^c)/\tau_c
      \bigr),
    \label{eq:assign}
\end{equation}
where $\operatorname{cos}$ denotes cosine similarity and the softmax operates over all $K_c$ prototypes in channel $c$. Thus $a_{ik}^c$ is the activation of concept $k$ of channel $c$ in cell $i$, and a larger activation indicates a closer match to prototype $k$ relative to the other prototypes. The learned temperature $\tau_c>0$ controls how concentrated the activations are. The activations of cell $i$ in channel $c$ form the vector $\mathbf a_i^c=(a_{i1}^c,\ldots,a_{iK_c}^c)\in\mathbb R^{K_c}$.

\begin{figure}[t]
    \centering
    \includegraphics[width=0.8\linewidth]{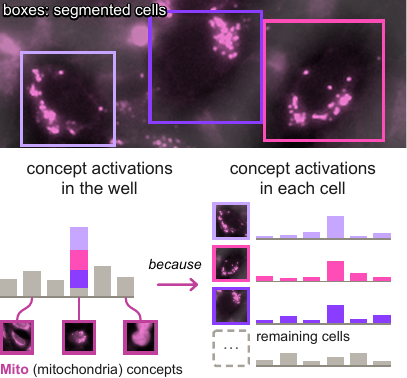}
    \caption{\textbf{Cell contributions to a concept activation.} The top shows a zoomed-in part of an imaging site in the mitochondria channel (Mito), with boxes around three segmented cells. The bottom right shows the concept activations of each boxed cell (Eq.~\eqref{eq:assign}) in the color of its box, and those of the remaining cells in gray. The bottom left shows the concept activations of the well, which are their average over cells (first term of Eq.~\eqref{eq:pool}).}
    \label{fig:decomposition}
    \vspace{-10pt}
\end{figure}

\noindent \textbf{Step~W4. Aggregating cells into well representation.}
We average the concept activations over the cells of each imaging site and over the sites of the well, and subtract a reference (see~\cref{fig:decomposition}):
\begin{equation}
    \mathbf v^c(\mathcal W)
    = \frac{1}{S}\sum_{s=1}^{S}
      \left(\frac{1}{|\mathcal C_s|}\sum_{i\in\mathcal C_s}\mathbf a_i^c\right)
      - \mathbf b^c,
    \label{eq:pool}
\end{equation}
where $\mathcal C_s$ is the set of cells at site $s$ and $|\mathcal C_s|$ is their number. The reference $\mathbf b^c\in\mathbb R^{K_c}$ is a parameter of the model. It is the same for all wells and is trained together with the prototypes (Section~\ref{sec:training}). Its entries sum to one, like the average activations, so $\mathbf v^c(\mathcal W)$ sums to zero. A positive coordinate means that the concept is more active in the well than in the reference, and a negative coordinate means that it is less active. Supplement~\cref{sec:app_morphology} describes how the reference is parameterized and initialized.

To represent the well across all $C$ channels without entangling stain-level concepts, we concatenate the channel representations into $\mathbf v(\mathcal W)=\big[\mathbf v^1(\mathcal W)^\top,\ldots,\mathbf v^C(\mathcal W)^\top\big]^\top\in\mathbb R^K$, where $K=\sum_{c=1}^{C}K_c$ is the total number of concepts. Each coordinate of $\mathbf v(\mathcal W)$ therefore describes the relative activation of one concept in one fluorescence channel.

\subsection{Molecule branch}
\label{sec:molecule}
We represent a molecule $\mathcal G$ by extracting chemical fragments (Step G1), encoding them (Step G2), and mapping them to concept contributions (Step G3).

\noindent \textbf{Step G1. Fragment extraction.}
We decompose each molecular graph $\mathcal G=(V,E)$ into $J$ fragments using the BRICS algorithm~\cite{degen2008art} followed by SEAL~\cite{musial2025fragment}:
\begin{equation}
    \mathcal F=\{\mathcal F_1,\ldots,\mathcal F_J\},
    \qquad \mathcal F_j\subseteq V,
    \label{eq:fragments}
\end{equation}
where $\mathcal F_j$ is the set of atoms belonging to fragment $j$. These fragments represent chemical substructures, such as ring systems and side chains (see example of fragmentation in~\cref{fig:architecture}). Fragments are meaningful for chemists, who reason about molecules in this form. This makes an explanation in terms of fragments more intuitive than one in terms of single atoms.

\noindent \textbf{Step G2. Molecule graph encoding.}
We encode the molecular graph with SEAL~\cite{musial2025fragment}, which uses different message-passing weights for bonds within a fragment and bonds connecting different fragments. Let $\mathbf h_v^{(L)}\in\mathbb R^{D'}$ denote the representation of atom $v$ after $L$ message-passing layers, where $D'$ is the hidden dimension of SEAL. Following SEAL, we sum the atom representations within each fragment and apply layer normalization ($\operatorname{LN}$), which gives the fragment representation $\mathbf h_j=\operatorname{LN}\bigl(\sum_{v\in\mathcal F_j}\mathbf h_v^{(L)}\bigr)\in\mathbb R^{D'}$. Each fragment representation $\mathbf h_j$ is then used to compute its contributions to the morphological concepts.

\noindent \textbf{Step G3. Extracting fragment contributions.}
We compute fragment contributions as $\mathbf r_j=\mathbf g_j\odot(\mathbf W\mathbf h_j)$, where $\mathbf W\in\mathbb R^{K\times D'}$ is a learned linear map and $\odot$ denotes elementwise multiplication. Each concept has a learned query vector. The weight $g_{jk}$ of concept $k$ for fragment $j$ is the sigmoid of the scaled dot product between this query and a learned linear projection of $\mathbf h_j$, divided by the sum of these values over all concepts. We center each fragment's contributions within each fluorescence channel:
\begin{equation}
    \tilde r_{jk}^c
    = r_{jk}^c
    - \frac{1}{K_c}\sum_{\ell=1}^{K_c}r_{j\ell}^c,
    \label{eq:centered_contributions}
\end{equation}
where $r_{jk}^c$ is the contribution of fragment $j$ to concept $k$ in channel $c$. This expresses contributions relative to their channel mean and ensures a zero sum within each channel, consistent with the well representation. We concatenate the centered channel vectors $\tilde{\mathbf r}_j^c\in\mathbb R^{K_c}$ and sum over fragments:
\begin{equation}
    \tilde{\mathbf r}_j
    =\big[\tilde{\mathbf r}_j^1,\ldots,\tilde{\mathbf r}_j^C\big]
    \in\mathbb R^K,
    \qquad
    \mathbf u(\mathcal G)=\sum_{j=1}^{J}\tilde{\mathbf r}_j.
    \label{eq:contributions}
\end{equation}
The molecular and well representations share the same concept coordinates, and the additive form allows an exact score decomposition over fragments (\cref{sec:joint}). Supplement~\cref{sec:app_molecule} provides extended details.

\subsection{Joint embedding}
\label{sec:joint}
The well representation $\mathbf v(\mathcal W)$ and molecular representation $\mathbf u(\mathcal G)$ use the same $K$ concept coordinates. We write $\mathbf v$ and $\mathbf u$ for short and compare them using scaled cosine similarity:
\begin{equation}
    s(\mathcal W,\mathcal G)
    = \eta\,\frac{\mathbf v^\top\mathbf u}
    {\|\mathbf v\|_2\|\mathbf u\|_2},
    \label{eq:score}
\end{equation}
where $\eta>0$ controls the score scale.

\noindent\textbf{Score decomposition.}
Each match can be traced to concepts, chemical fragments, and individual cells. Concept $k$ in channel $c$ contributes $A_{ck}^{\mathrm{concept}} = \eta\,v_k^c u_k^c/(\|\mathbf v\|_2\|\mathbf u\|_2)$. Since the molecular representation is additive, fragment $j$ contributes $A_j^{\mathrm{fragment}} = \eta\,\mathbf v^\top\tilde{\mathbf r}_j/ (\|\mathbf v\|_2\|\mathbf u\|_2)$. Both decompositions recover the score exactly:
\begin{equation}
    s(\mathcal W,\mathcal G)
    = \sum_{c=1}^{C}\sum_{k=1}^{K_c}A_{ck}^{\mathrm{concept}}
    = \sum_{j=1}^{J}A_j^{\mathrm{fragment}}.
    \label{eq:attribution_sum}
\end{equation}
Matching signs give positive concept contributions, and opposite signs give negative ones. Each fragment's contribution sums this agreement across concepts. Cell contributions and more detailed formulas are presented in the supplement~\cref{sec:app_contributions} (see also \cref{fig:decomposition}). These decompositions explain the score without post-hoc attribution and guide targeted interventions.

\subsection{Training}
\label{sec:training}

We train BRUSH to retrieve the molecule associated with a treated well and the wells associated with a molecule, while learning concepts that connect cellular morphology with molecular structure. The objective combines contrastive learning $\mathcal L_{\mathrm{CL}}$, concept alignment $\mathcal L_{\mathrm{BT}}$, prototype regularization $\mathcal L_{\mathrm{proto}}$, and SEAL's interfragment regularization $\mathcal L_{\mathrm{SEAL}}$:
\begin{equation}
    \begin{aligned}
        \mathcal L
        = \mathcal L_{\mathrm{CL}}
        + \lambda_{\mathrm{BT}}\mathcal L_{\mathrm{BT}}+ \mathcal L_{\mathrm{proto}}
        + \lambda_{\mathrm{SEAL}}\mathcal L_{\mathrm{SEAL}}.
    \end{aligned}
    \label{eq:loss}
\end{equation}
Detailed loss definitions and training settings are provided in the Supplement~\cref{sec:app_losses}.

\section{Experimental setup}

\noindent \textbf{Datasets.}
We train and evaluate \textbf{BRUSH} on the Cell Painting screen of~\citet{bray2017dataset}, in which U2OS cells were treated with compounds and imaged in five fluorescence channels at six sites per well. For MoA evaluation, we use the MorphoHELM benchmark~\cite{hayir2026morphohelm} and the BBBC036 dataset~\cite{bray2017dataset}. To test transfer to other laboratories, we use JUMP Cell Painting~\cite{chandrasekaran2023jump}. To evaluate interpretability, a key contribution of our method, we use FunnyCells, our synthetic benchmark inspired by FunnyBirds~\cite{hesse2023funnybirds} and \mbox{B-XAIC}~\cite{proszewska2025b}. It is easier than real data, but the cause of every change is known (Supplement~\cref{sec:app_dataset,sec:app_funnycells}).

\noindent \textbf{Baselines.}
For retrieval, we compare against the contrastive models PhenMol~\cite{lin2026phenmol}, CLOOME~\cite{sanchez2023cloome}, CLOOME$^{\ddagger}$ (mean-pooled embeddings per molecule, also with the CLOOB loss~\cite{furst2022cloob}), MolPhenix$^{*}$ (the reimplementation of MolPhenix~\cite{fradkin2024molecules} by~\cite{lu2026cellclip}, with the S2L and SigLIP~\cite{zhai2023sigmoid} losses) and CellCLIP~\cite{lu2026cellclip}. For MoA enrichment and replicate detection, we add the frozen representations evaluated by MorphoHELM~\cite{hayir2026morphohelm}: CellProfiler~\cite{carpenter2006cellprofiler}, ResNet101~\cite{he2016deep}, DINOv2~\cite{oquab2023dinov2}, OpenPhenom~\cite{kraus2024masked}, and SubCell~\cite{gupta2025subcell}. For explanations, we compare against two post-hoc methods: GNNExplainer~\cite{ying2019gnnexplainer} on BRUSH without fragment decomposition and Integrated Gradients~\cite{sundararajan2017axiomatic} on CellCLIP (definitions and our changes in Supplement~\cref{sec:app_eval}). 

\noindent \textbf{Metrics.}
We report Recall@$k$ for retrieval in both directions, I-AUROC for the explanations on FunnyCells, the fraction of enriched queries and the odds ratio for MoA enrichment, top-$k$ accuracy for MoA probing, and mean average precision (mAP) for replicate detection. Supplement~\cref{sec:app_metrics,sec:app_eval} provide all details.
\begin{figure}[tbp]
    \centering
    \includegraphics[width=1\linewidth]{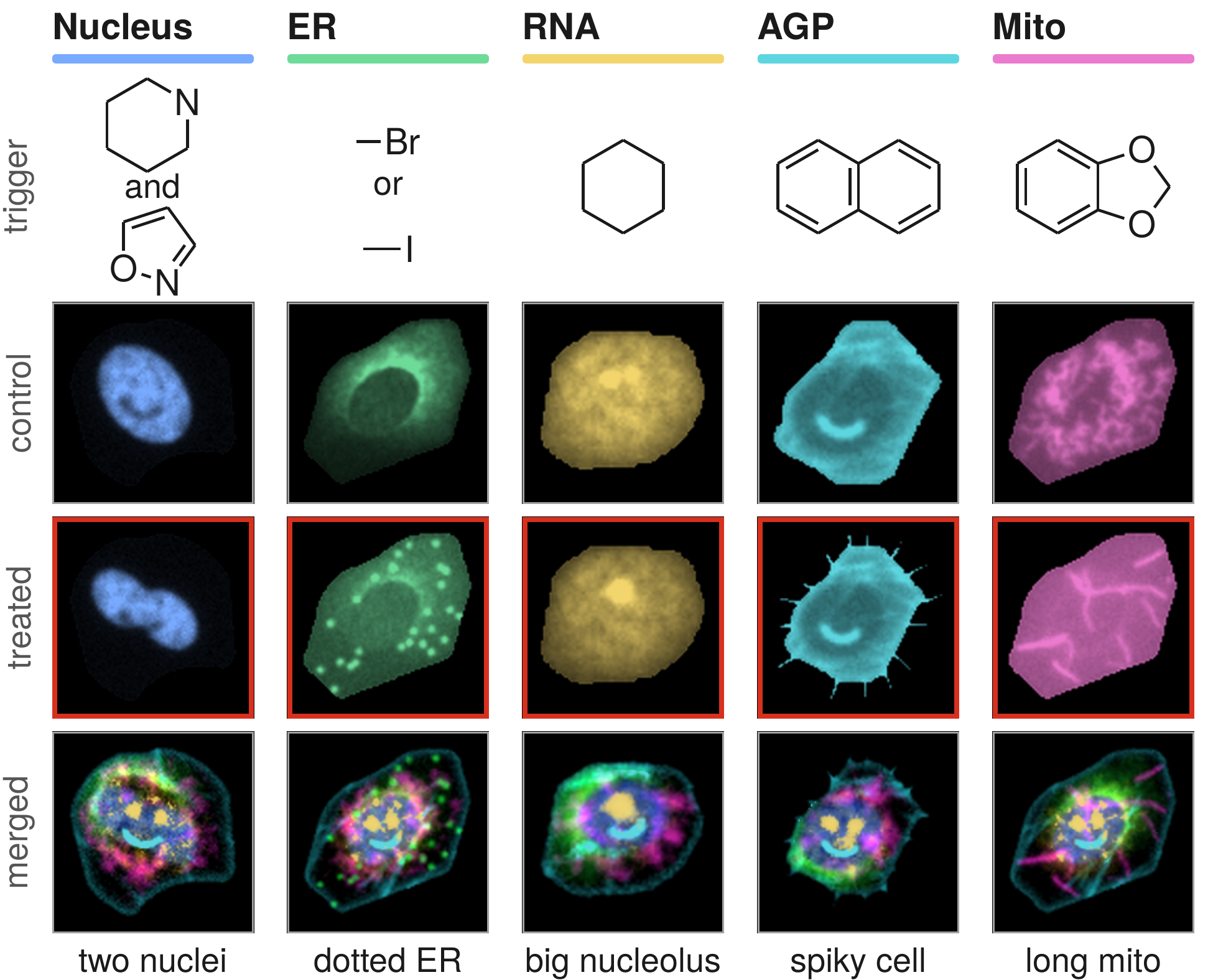}
     \caption{\textbf{FunnyCells synthetic dataset.} Each column shows a different cell in one stain. First row: the fragment triggering the change. Second row: an untreated cell. Third row: the same cell with the change. Last row: the treated cell with all stains merged.}
    \label{fig:funny_cells}
    \vspace{-15pt}
\end{figure}
\begin{table*}[htbp]
\centering
\scriptsize
\caption{\textbf{BRUSH retrieves the right match more often than every baseline, in both directions.}
Cross-modal retrieval on the~\citet{bray2017dataset}, Recall@$k$ in \%, mean\,$\pm$\,s.d.\ over three seeds, \textbf{Bold}: best, \underline{underline}: second best. Shaded: BRUSH, with its gain over the best baseline, absolute and, in parentheses, relative. RN50: ResNet-50; OP: OpenPhenom; B/G: base/giant; FP: fingerprint. BERT encodes text.}
\label{tab:retrieval_benchmark}
\resizebox{\textwidth}{!}{%
\begin{tabular}{@{}lllcccccc@{}}
\toprule
& & & \multicolumn{3}{c}{Molecule \,$\to$\, Well} & \multicolumn{3}{c}{Well \,$\to$\, Molecule} \\
\arrayrulecolor{beige}\cmidrule(lr){4-6}\cmidrule(l){7-9}\arrayrulecolor{black}
Model & Image enc. & Molecule enc. & R@1\,$\uparrow$ & R@5\,$\uparrow$ & R@10\,$\uparrow$ & R@1\,$\uparrow$ & R@5\,$\uparrow$ & R@10\,$\uparrow$ \\
\midrule
\multicolumn{9}{@{}l}{\gr{\textit{Reference}}} \\
\gr{Random chance} & \gr{--} & \gr{--} & \gr{0.05} & \gr{0.24} & \gr{0.47} & \gr{0.05} & \gr{0.24} & \gr{0.47} \\
\midrule
\multicolumn{9}{@{}l}{\textit{Contrastive methods}} \\
CLOOME & RN50 & FP MLP & 0.27\std{0.20} & 1.25\std{0.42} & 2.46\std{0.56} & 0.07\std{0.09} & 1.44\std{0.48} & 2.56\std{0.89} \\
CLOOME$^{\ddagger}$ & OP-S/16 & FP MLP & 0.45\std{0.13} & 1.60\std{0.12} & 3.04\std{0.12} & 0.48\std{0.16} & 1.79\std{0.13} & 3.12\std{0.25} \\
CLOOME$^{\ddagger}$ (CLOOB) & OP-S/16 & FP MLP & 0.37\std{0.10} & 1.56\std{0.10} & 2.75\std{0.02} & 0.20\std{0.03} & 1.76\std{0.10} & 3.13\std{0.17} \\
MolPhenix$^{*}$ (S2L) & OP-S/16 & MPNN++ & 0.28\std{0.11} & 1.56\std{0.19} & 3.00\std{0.26} & 0.42\std{0.08} & 1.54\std{0.03} & 3.01\std{0.20} \\
MolPhenix$^{*}$ (SigLIP) & OP-S/16 & MPNN++ & 0.56\std{0.12} & 2.78\std{0.23} & 4.30\std{0.16} & 0.66\std{0.22} & 2.55\std{0.05} & 4.34\std{0.24} \\
PhenMol & DINOv2-G & FP MLP & 0.95\std{0.21} & 3.10\std{0.41} & 5.07\std{0.07} & 0.96\std{0.40} & 3.20\std{0.14} & 5.07\std{0.22} \\
CellCLIP & DINOv2-B & BERT & 1.19\std{0.12} & 4.03\std{0.20} & 6.24\std{0.40} & \underline{1.25}\std{0.12} & 3.95\std{0.18} & 6.32\std{0.38} \\
CellCLIP & DINOv2-G & BERT & 1.18\std{0.20} & 4.49\std{0.06} & 7.37\std{0.20} & \underline{1.25}\std{0.10} & 4.82\std{0.10} & 7.39\std{0.23} \\
\oursrule
\ours \oursname & DINOv2-B & SEAL & \underline{1.34}\std{0.14} & \underline{4.88}\std{0.35} & \underline{7.89}\std{0.17} & \textbf{1.65}\std{0.08} & \underline{5.17}\std{0.31} & \underline{7.92}\std{0.34} \\
\ours \vsrow{1}{vs.\ best baseline}  & & & \dpos{0.15}{13} & \dpos{0.39}{9} & \dpos{0.52}{7} & \dpos{0.40}{32} & \dpos{0.35}{7} & \dpos{0.53}{7} \\
\ours \oursname & DINOv2-G & SEAL & \textbf{1.64}\std{0.18} & \textbf{5.23}\std{0.18} & \textbf{7.94}\std{0.17} & \textbf{1.65}\std{0.25} & \textbf{5.67}\std{0.29} & \textbf{8.22}\std{0.05} \\
\ours \vsrow{1}{vs.\ best baseline} & & & \dpos{0.45}{38} & \dpos{0.74}{16} & \dpos{0.57}{8} & \dpos{0.40}{32} & \dpos{0.85}{18} & \dpos{0.83}{11} \\
\bottomrule
\end{tabular}%
}
\end{table*}
\begin{figure*}[tbp]
    \centering
    \includegraphics[width=0.92\textwidth]{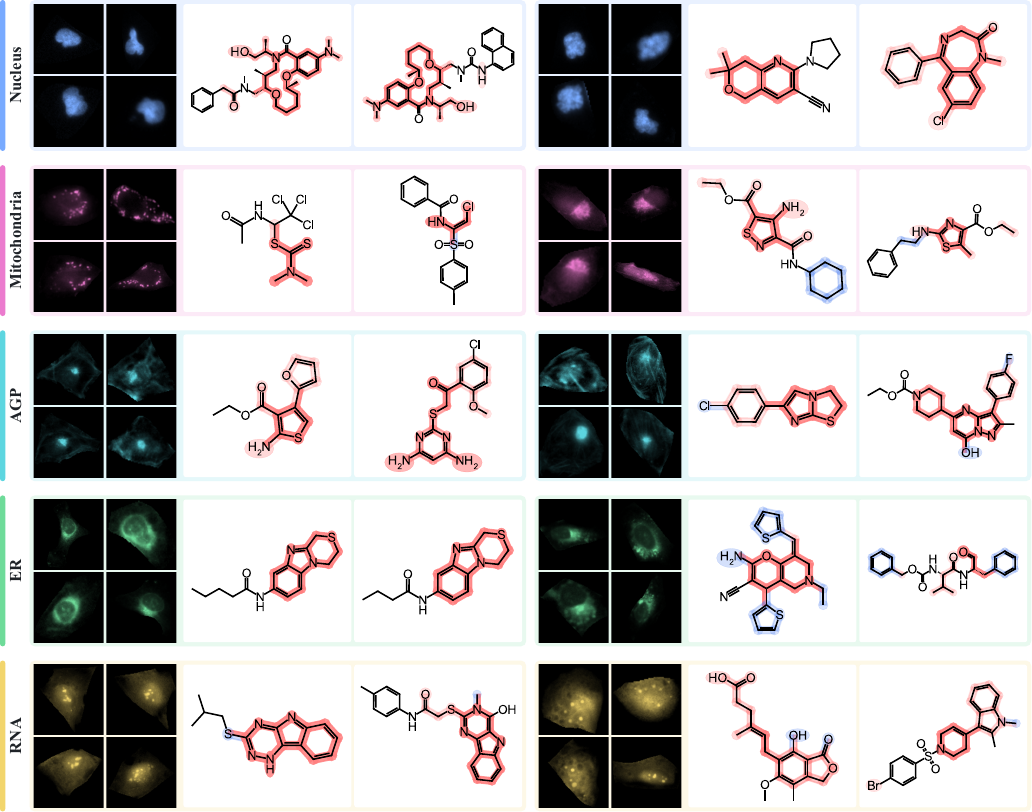}
    \caption{\textbf{Concepts and attributions learned by BRUSH.} Each row shows two of the 32 concepts of one stain channel. AGP stands for actin, Golgi and plasma membrane, ER for endoplasmic reticulum, and RNA for nucleoli and cytoplasmic RNA. For each concept, the four cells on the left are the training cells most strongly assigned to it. The two molecules on the right have the largest value of the concept. Each fragment is colored by its contribution, red when it is positive and blue when it is negative.}
    \label{fig:qualitative}
    \end{figure*}
\begin{table}[t]
\centering
\scriptsize
\caption{\textbf{BRUSH leads in attribution.}
FunnyCells test set (10\% changed cells), mean\,$\pm$\,s.d.\ over three seeds. R@10 (\%) counts matches as correct if they share the same triggered rules. I-AUROC measures separation of trigger atoms from other atoms and changed cells from unchanged cells. \textbf{Bold}: best; \underline{underline}: second best.}
\label{tab:funnycells}
\setlength{\tabcolsep}{4pt}
\resizebox{\columnwidth}{!}{%
\begin{tabular}{@{}lcccc@{}}
\toprule
& \multicolumn{2}{c}{R@10\,$\uparrow$} & \multicolumn{2}{c}{I-AUROC\,$\uparrow$} \\
\arrayrulecolor{beige}\cmidrule(lr){2-3}\cmidrule(l){4-5}\arrayrulecolor{black}
Method & Well.\,$\to$\,Mol. & Mol.\,$\to$\,Well. & Atoms & Cells \\
\midrule
Chance & 25.6 & 25.6 & 0.50 & 0.50 \\
GCN + GNNExplainer & \textbf{97.5}\std{0.2} & \textbf{82.4}\std{0.3} & \underline{0.64}\std{0.01} & \textbf{0.95}\std{0.00} \\
CellCLIP + IG & 75.1\std{5.3} & 55.9\std{1.9} & 0.61\std{0.01} & 0.74\std{0.04} \\
\oursrule
\ours \oursname & \underline{97.3}\std{0.0} & \underline{80.1}\std{0.6} & \textbf{0.97}\std{0.00} & \textbf{0.95}\std{0.00} \\
\bottomrule
\end{tabular}}
\end{table}
\begin{figure}[tbp]
    \centering
    \includegraphics[width=1\linewidth]{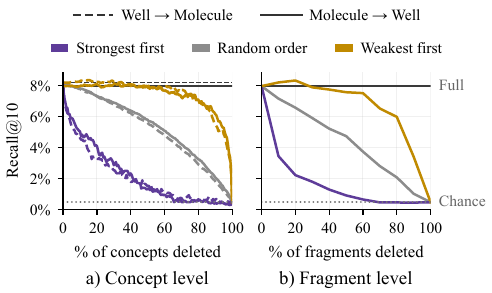}
    \caption{\textbf{BRUSH keeps its recall while the weakest half of the concepts or fragments is deleted, and loses it fast when the strongest are deleted first.}     (a)~Concepts, both retrieval directions. (b)~Fragments, Molecule\,$\to$\,Well. Strength: a concept's absolute value, or a fragment's contribution. Full: nothing deleted. Chance: random ranking. Mean over three seeds.}    \label{fig:faithfulness}
    \vspace{-10pt}
\end{figure}
\section{Results and analysis}
% BRUSH achieves superior results on retrieval 
\noindent \textbf{Cross-modal retrieval.}
BRUSH achieves the superior results on every retrieval metric presented in Table~\ref{tab:retrieval_benchmark}. BRUSH improves R@$1$ over the best baseline by \textbf{0.45 p.p (+38\%)} and \textbf{0.40 p.p (+32\%)} in both directions, and R@$10$ by \textbf{0.57 p.p (+8\%)} and \textbf{0.83 p.p (+11\%)}. \cref{fig:qualitative} shows examples of learned concepts, each with the cells most strongly assigned to it and the molecules whose fragments contribute most to it. \cref{fig:faithfulness} presents deletion curves for concepts and fragments.

\noindent \textbf{Interpretability.}
BRUSH identifies the trigger atoms and affected cells on FunnyCells more accurately than the evaluated post-hoc baselines. It achieves an I-AUROC of 97\% for trigger atoms and 95\% for affected cells (\cref{tab:funnycells}). This benchmark verifies that its explanations recover the known causes in a controlled setting. Supplement~\cref{sec:app_funnycells,sec:app_results_synth} describe all rules and provide additional results. 

\noindent \textbf{Mechanism of action.}
BRUSH more accurately classifies MoA from both well and molecular representations than the evaluated contrastive baselines (\cref{tab:moa}). Using a linear probe on frozen embeddings, it improves top-1 accuracy over the best contrastive baseline by \textbf{3.2 p.p (+23\%)} for wells and \textbf{18.2 p.p (+126\%)} for molecules. BRUSH ranks first in MoA enrichment (Supplement \cref{sec:app_results}).
\begin{table}[t]
\centering
\scriptsize
\caption{\textbf{BRUSH leads contrastive methods in MoA prediction from both modalities.}
Linear probes on frozen embeddings: 505 compounds across 43 MoAs. Top-$k$ accuracy (\%), mean\,$\pm$\,s.d.\ over five scaffold-disjoint folds. \textbf{Bold}: best; \underline{underline}: second best, excluding reference methods.}
\label{tab:moa}
\resizebox{\columnwidth}{!}{%
\begin{tabular}{@{}lcccc@{}}
\toprule
& \multicolumn{2}{c}{From Well} & \multicolumn{2}{c}{From Molecule} \\
\arrayrulecolor{beige}\cmidrule(lr){2-3}\cmidrule(l){4-5}\arrayrulecolor{black}
Method & Top-1\,$\uparrow$ & Top-5\,$\uparrow$ & Top-1\,$\uparrow$ & Top-5\,$\uparrow$ \\
\midrule
\multicolumn{5}{@{}l}{\gr{\textit{Reference}}} \\
\gr{Random chance} & \gr{2.3} & \gr{11.6} & \gr{2.3} & \gr{11.6} \\
\gr{Most frequent MoA} & \gr{7.9\std{0.1}} & \gr{29.9\std{1.5}} & \gr{7.9\std{0.1}} & \gr{29.9\std{1.5}} \\
\gr{Cell count} & \gr{8.3\std{2.1}} & \gr{32.7\std{1.2}} & \gr{--} & \gr{--} \\
\gr{ECFP4 fingerprint} & \gr{--} & \gr{--} & \gr{40.8\std{3.0}} & \gr{65.7\std{3.1}} \\
\gr{CellProfiler} & \gr{13.9\std{5.1}} & \gr{36.1\std{4.2}} & \gr{--} & \gr{--} \\

\midrule
\multicolumn{5}{@{}l}{\textit{Contrastive methods}} \\
CLOOME & 11.3\std{3.1} & 36.6\std{2.0} & 13.3\std{2.3} & \underline{38.6}\std{3.6} \\
PhenMol & 12.7\std{2.2} & \underline{38.0}\std{3.1} & 14.3\std{3.9} & 36.0\std{4.3} \\
CellCLIP & \underline{13.9}\std{4.4} & 33.7\std{4.4} & \underline{14.5}\std{4.8} & 33.3\std{3.9} \\
\oursrule
\ours \oursname & \textbf{17.0}\std{6.5} & \textbf{40.2}\std{5.4} & \textbf{32.7}\std{6.1} & \textbf{63.2}\std{5.1} \\
\ours \vsrow{1}{vs.\ best baseline} & \dpos{3.2}{23} & \dpos{2.2}{6} & \dpos{18.2}{126} & \dpos{24.5}{64} \\
\bottomrule
\end{tabular}}
\vspace{-10pt}
\end{table}

\begin{table}[t]
\scriptsize
\centering
\setlength{\tabcolsep}{0pt}
\renewcommand{\arraystretch}{0.8}
\setlength{\extrarowheight}{1.2pt}
\caption{\textbf{BRUSH leads in zero-shot replicate retrieval across all settings.}
MorphoHELM benchmark~\cite{hayir2026morphohelm}, mAP in \%.
\textbf{Bold}: best; \underline{underline}: second best.
NR: no restriction. NSB, NSS, NSL: exclude wells sharing the query's
batch, source, or plate layout, respectively.}
\label{tab:replicate_heatmap}
\begin{tabular}{@{}l<{\hspace{5pt}}>{\centering\arraybackslash}p{0.155\columnwidth}>{\centering\arraybackslash}p{0.155\columnwidth}>{\centering\arraybackslash}p{0.155\columnwidth}>{\centering\arraybackslash}p{0.155\columnwidth}@{}}
\toprule
mAP (\%) & NR & NSB & NSS & NSL \\
\midrule
CLOOME & 1.69 & 1.86 & 0.93 & 0.35 \\
CellCLIP & 1.96 & 2.11 & 1.40 & 0.38 \\
OpenPhenom & 2.34 & 2.50 & 1.74 & 0.47 \\
SubCell & 2.44 & 2.59 & 2.03 & 0.51 \\
DINOv2 CLS & 3.53 & 3.69 & 3.12 & \underline{0.74} \\
CellProfiler & \underline{4.66} & \underline{4.82} & \underline{3.93} & 0.68 \\
\oursrule
\ours \oursname & \textbf{5.22} & \textbf{5.38} & \textbf{4.40} & \textbf{0.86} \\
\ours \vsrow{1}{vs.\ best baseline} & \dpospct{12} & \dpospct{12} & \dpospct{12} & \dpospct{16} \\
\bottomrule
\end{tabular}
\vspace{-15pt}
\end{table}

\noindent \textbf{Robustness.}
BRUSH transfers to images from other laboratories without fine-tuning, outperforming the evaluated baselines in replicate retrieval~ (\cref{tab:replicate_heatmap}). On JUMP, it improves mAP over the best baseline by \textbf{0.56 p.p (+12\%)} without restrictions and by \textbf{0.47 p.p (+12\%)} when all wells from the query's source are excluded. The latter setting specifically evaluates retrieval across laboratories.

The supplement provides the MoA enrichment benchmark, ablations, extended FunnyCells results, and concept visualizations.

\section{Conclusions}
We introduced BRUSH, a molecule--phenotype retrieval model that connects chemical fragments to cellular morphology through stain-specific concepts learned from image--molecule pairs without concept annotations. Each matching score decomposes exactly into contributions from concepts, fragments, and individual cells. BRUSH outperforms retrieval baselines in both directions, retains mechanism-of-action information, and transfers to other laboratories without fine-tuning. On FunnyCells, our synthetic benchmark with known fragment--phenotype relationships, it recovers the trigger atoms and affected cells.

BRUSH lets scientists inspect a match, attribute it to specific fragments and cell populations, and steer retrieval through targeted interventions, which supports testable hypotheses for mechanism discovery and compound design. More broadly, it shows that aligning modalities in biological profiling need not come at the cost of interpretability. The same concept interface extends naturally to transcriptomic and other cellular readouts, connecting chemical structure, morphology, and molecular response.

\section{Acknowledgments}
The work of S.M., M.S., D.R., and B.Z. was funded by "Interpretable and Interactive Multimodal Retrieval in Drug Discovery" project. The "Interpretable and Interactive Multimodal Retrieval in Drug Discovery" project (FENG.02.02-IP.05-0040/23) is carried out within the First Team programme of the Foundation for Polish Science co-financed by the European Union under the European Funds for Smart Economy 2021-2027 (FENG). The work of T.D. was carried out within the "AI-Based Virtual Screening Assistant" project (LIDER15/0033/2024) funded by the National Center for Research and Development (Poland) under the LIDER XV program. The work of M.Z. was co-funded by the Austrian Research Promotion Agency (FFG) under project grants 898085 (TrustAI) and FO999904624 (FairAI). We gratefully acknowledge Polish high-performance computing infrastructure PLGrid (HPC Center: ACK Cyfronet AGH) for providing computer facilities and support within computational grant no. PLG/2026/019504. Some experiments were performed on servers purchased with funds from the flagship project entitled “Artificial Intelligence Computing Center Core Facility” from the DigiWorld Priority Research Area within the Excellence Initiative – Research University program at Jagiellonian University in Kraków.

{
    \small
    \bibliographystyle{ieeenat_fullname}
    \bibliography{main}
}

\clearpage
\maketitlesupplementary
\makeatletter
\newcommand{\supptableofcontents}{%
  \section*{Contents}%
  \begingroup
  \setcounter{tocdepth}{2}%
  \renewcommand{\@pnumwidth}{2.2em}%
  \let\supp@contentsline\contentsline
  \def\numberline##1{\hb@xt@1.2em{\hss##1}\hskip 1em}%
  \def\contentsline##1##2##3##4{}%
  \def\suppcontentsstart{\let\contentsline\supp@contentsline}%
  \@starttoc{toc}%
  \endgroup}
\makeatother

\makeatother
\addtocontents{toc}{\protect\suppcontentsstart}
\supptableofcontents
\section{BRUSH: additional method details}
\label{sec:method_details}

\subsection{Morphology branch}
\label{sec:app_morphology}
\paragraph{Cell extraction (Step W1).}
\begin{figure}[htbp]
    \centering
    \includegraphics[width=1.0\linewidth]{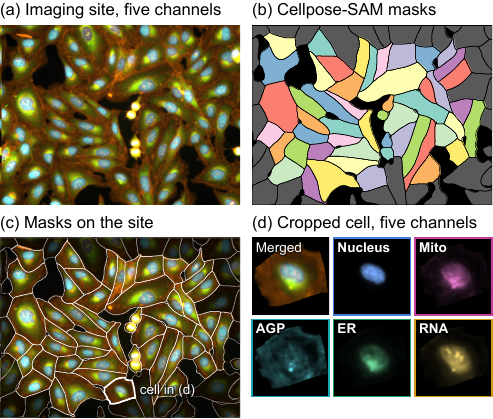}
\caption{\textbf{Single-cell extraction from a Cell Painting image.}
(a) The five fluorescence channels merged for one imaging site. (b) Cell masks predicted by Cellpose-SAM. (c) Mask outlines overlaid on the original image. The thick white outline marks the cell shown in (d). (d) The cropped cell with pixels outside its mask set to zero, shown with all five channels merged and with each channel separately.}
\label{fig:cellpose}
\end{figure}

Cellpose-SAM~\cite{pachitariu2025cellpose} is used to identify single cells in each imaging site. Segmentation input has two channels, the nucleus stain and the mean of the four other channels. We map the 1st and 99th percentiles of each channel over the site to 0 and 1 and clip the values outside this range. We discard all masks which are smaller than 15 pixels or touch the image border. We set the pixels outside the mask to zero, which removes the background. We then zero-pad each crop to a square. \Cref{fig:cellpose} shows these steps for one site.
\paragraph{Cell encoding (Step W2).}
We encode each channel of single cells separately. We map the 1st and 99th percentiles of channel crop $x_i^c$ to 0 and 1, clip the values outside this range, convert the results to 8 bits and repeat over the three color channels. We apply the standard processing of DINOv2 $\psi$~\cite{oquab2023dinov2} which resizes and normalizes input. We use the class token as the cell embedding $\psi(x_i^c)$. Then we center the cell features by $\mathbf m_c$ the mean feature vector for channel \(c\) across all cells in the training wells.

\paragraph{Prototype initialization (Step~W3).}
We initialize the prototypes of each channel from the cells of the training wells. We sample 100,000 training-cell embeddings and normalize
each to unit length. In each channel, we cluster these vectors into $K_c$ clusters with $k$-means. At the end, we replace the final clusters with nearest training cell that has the highest cosine similarity to centroid cluster.

\paragraph{Well representation (Step~W4).}
We average the concept activations over the cells of each site and then over the sites. A cell $i$ at site $s$ therefore enters the well representation with the weight
\begin{equation}
    w_i=\frac{1}{S\,|\mathcal C_s|},
    \qquad
    \sum_{i} w_i = 1 ,
    \label{eq:app_cell_weight}
\end{equation}
so that every site has the same weight. Here $|\mathcal C_s|$ is the number of cells at site $s$, and $S$ is the number of sites. To describe how the cells of a well differ from typical cells, we subtract a reference $\mathbf b^c$ from this average, which gives $\mathbf v^c(\mathcal W)=\sum_i w_i\,\mathbf a_i^c-\mathbf b^c$ (\cref{eq:pool}).
The reference is
\begin{equation}
    \mathbf b^c=\operatorname{softmax}\bigl(\log\boldsymbol\rho^c+\boldsymbol\delta^c\bigr)\in\mathbb R^{K_c},
    \label{eq:app_reference}
\end{equation}
where $\boldsymbol\rho^c$ is the mean activation $\mathbf a_i^c$ of 100,000 random cells of the training wells . We therefore let the model adjust it with a learned offset $\boldsymbol\delta^c$.
The softmax keeps the entries of the reference positive with a sum of one, like the activations of a cell.

\subsection{Molecule branch}
\label{sec:app_molecule}

\paragraph{Molecule encoding.}
Each atom is described by its atomic number, degree, formal charge, hydrogen count, hybridization, chirality, aromaticity, ring membership, number of radical electrons, and atomic mass. Each bond is described by its type, double-bond stereochemistry, conjugation, and ring membership. SEAL~\cite{musial2025fragment} uses separate message-passing weights for bonds within a fragment and bonds between fragments. After the final layer, we sum the atom embeddings within each fragment $\mathcal F_j$ and apply layer normalization to obtain its representation $\mathbf h_j$. Messages across fragment boundaries allow this vector to reflect the fragment's molecular context.

\paragraph{Fragment contributions (Step~G3).}
For each fragment, BRUSH predicts a signed value for each of the $K$ morphological concepts. A bias-free linear map $\mathbf W$ gives the values $\mathbf W\mathbf h_j$. A second bias-free map $\mathbf W_g$ projects the fragment into the space of the learned concept queries $\mathbf q_k\in\mathbb R^d$. The weight for concept $k$ is obtained by normalizing its response over all $K$ queries,
\begin{equation}
e_{jk}=\sigma\!\left( \frac{\mathbf q_k^\top\mathbf W_g\mathbf h_j}{\sqrt d} \right), \qquad g_{jk}=\frac{e_{jk}}{\sum_{\ell=1}^{K} e_{j\ell}} .
    \label{eq:app_weights}
\end{equation}
Here $\sigma$ is the logistic sigmoid. For a given fragment, the weights $g_{jk}$ are positive and sum to one across all concepts. The product $r_{jk}=g_{jk}(\mathbf W\mathbf h_j)_k$ is its raw contribution to concept $k$.

We subtract the mean of each fragment's raw contributions within each stain channel to obtain $\tilde{\mathbf r}_j$ (\cref{eq:centered_contributions}). On the well side, the cell assignments and the reference each sum to one within a channel, so their difference sums to zero. Because of that, adding the same constant to every molecular concept score in channel $c$ leaves the molecule--well dot product unchanged. This shift can still change the cosine similarity by changing the norm of the molecular profile. We therefore subtract each fragment's mean score within each channel and sum
the centered fragment vectors to obtain the molecular profile (\cref{eq:contributions}).

\subsection{Decomposition in detail}
\label{sec:app_contributions}
\paragraph{Cell-level decomposition}
Consider a well $\mathcal W$ and a candidate molecule $\mathcal G$. Let $\mathbf a_i$ collect cell $i$'s concept activations across all channels, and let $\mathbf b$ collect the corresponding learned reference values. Each of the $S$ imaging sites has equal weight, so a cell in site $s$ receives weight $w_i=1/(S|\mathcal C_s|)$, where $|\mathcal C_s|$ is the number of cells in that site. Since the weights sum to one, we can express the well profile as a sum of cell-level deviations from the reference,
\[
\mathbf v=\sum_i w_i\mathbf a_i-\mathbf b =\sum_i w_i(\mathbf a_i-\mathbf b).
\]
Substituting the cell sum into the scaled cosine score $s(\mathcal W,\mathcal G)=\alpha\,\mathbf v^\top\mathbf u$, where $\alpha=\eta/(\|\mathbf v\|_2\|\mathbf u\|_2)$ gives
\begin{equation}
    \begin{aligned}
A_i^{\mathrm{cell}} &=\alpha\,w_i(\mathbf a_i-\mathbf b)^\top\mathbf u,\\
s(\mathcal W,\mathcal G)&=\sum_i A_i^{\mathrm{cell}} .
    \end{aligned}
    \label{eq:app_cell_contribution}
\end{equation}
A cell supports the match when its deviations from the reference agree, on balance, with the molecule's signed concept values. For example, if the molecule has a negative value for an AGP concept, a cell with below-reference activation of that concept contributes positively through it.

\paragraph{Which cells support a particular fragment?}
Expanding $\mathbf u$ into its fragments gives one term for cell $i$ and fragment $j$ through concept $k$ of channel $c$,
\[
A_{ijck}=\alpha\,w_i(a_{ik}^{c}-b_k^{c})\,\tilde r_{jk}^{c}.
\]
For a chosen fragment $j$, summing $A_{ijck}$ over $c$ and $k$ gives one score per cell. Summing over cells instead gives $\alpha\,v_k^{c}\tilde r_{jk}^{c}$, the fragment-by-concept entry. Summing across fragments gives the contribution of each concept, and summing across concepts gives the contribution of each fragment (Eq.~\eqref{eq:attribution_sum}).

\subsection{Training losses}
\label{sec:app_losses}
For a batch of $B$ well--molecule pairs, let $S\in\mathbb{R}^{B\times B}$ be the score matrix with entries $S_{ab}=s(\mathcal W_a,\mathcal G_b)$. Each entry scores well $a$ against molecule $b$, and the diagonal entries $S_{aa}$ give the scores of the observed matched pairs.

\textbf{Contrastive learning.}
We use the standard cross-modal contrastive objective of CLIP~\cite{radford2021learning}, which aligns the latent representations of two modalities. In our case, the modalities are molecular graphs and cell images (well):
\begin{equation}
    \begin{aligned}
        \mathcal L_{\mathrm{CL}}
        ={}& -\frac{1}{B}\sum_{a=1}^{B}
        \log\frac{\exp(S_{aa})}
        {\sum_{b=1}^{B}\exp(S_{ab})}\\
        &-\frac{1}{B}\sum_{a=1}^{B}
        \log\frac{\exp(S_{aa})}
        {\sum_{b=1}^{B}\exp(S_{ba})}.
    \end{aligned}
    \label{eq:nce}
\end{equation}
This is the InfoNCE loss in both directions, and each term is a cross-entropy over the scores of the batch. The first term encourages each well to match its paired molecule among the molecules in the batch. The second encourages each molecule to match its paired well among the wells in the batch.

\textbf{Concept alignment.}
The contrastive loss compares whole representations and brings a matching pair closer together than the other pairs of the batch. As the coordinates of both representations are the concepts themselves, we also encourage each coordinate of the well to correlate with the same coordinate of the molecule. For this, we add a Barlow Twins loss~\cite{zbontar2021barlow} between the two modalities. We take the unit vectors $\mathbf v/\|\mathbf v\|_2$ and $\mathbf u/\|\mathbf u\|_2$ of the batch and standardize every coordinate over the batch. Let $C_{kl}$ be the correlation over the batch between coordinate $k$ of the wells and coordinate $l$ of the molecules.
Then
\begin{equation}
    \mathcal L_{\mathrm{BT}}
    =\frac{1}{K}\sum_{k=1}^{K}\bigl(1-C_{kk}\bigr)^2
    +\frac{\lambda_{\mathrm{off}}}{K}\sum_{k\neq l}C_{kl}^2 .
    \label{eq:app_bt}
\end{equation}
The first term asks a concept to rise and fall together in wells and in their molecules. The second term discourages a concept of the molecule from following another concept of the well.

\textbf{Interfragment regularization.}
Following SEAL~\cite{musial2025fragment}, we penalize the weights of the molecule encoder that pass messages between fragments. The penalty $\mathcal L_{\mathrm{SEAL}}$ is the $L_1$ norm of these weights and biases, summed over the layers.

\textbf{Prototype regularization.}
We use three terms to regularize the prototypes and their activations. For each channel $c$, let $\mathbf p_k^c$ denote the learned prototype vector for concept $k$, and let $\mathbf a_i^c$ denote the activation vector of cell $i$ over the $K_c$ concepts in that channel. We write $H(\mathbf q)=-\sum_k q_k\log q_k$ for Shannon entropy. The batch mean activation is
\[
    \bar{\mathbf a}^c
    = \frac{1}{B}\sum_{a=1}^{B}
      \sum_{i\in\mathcal W_a} w_i\,\mathbf a_i^c,
\]
where $w_i$ is the weight of cell $i$ within its well. Each well thus contributes equally to the batch mean.

The three terms are
\begin{equation}
    \begin{aligned}
        \mathcal L_{\mathrm{div}}
        &= \frac{1}{C}\sum_{c=1}^{C}
           \frac{1}{K_c(K_c-1)}
           \sum_{k\neq l}\cos^2\bigl(\mathbf p_k^c,\mathbf p_l^c\bigr),\\
        \mathcal L_{\mathrm{sp}}
        &= \frac{1}{C}\sum_{c=1}^{C}
           \frac{1}{B}\sum_{a=1}^{B}
           \sum_{i\in\mathcal W_a} w_i\,
           \frac{H(\mathbf a_i^c)}{\log K_c},\\
        \mathcal L_{\mathrm{cov}}
        &= \frac{1}{C}\sum_{c=1}^{C}
           \left(1-\frac{H(\bar{\mathbf a}^c)}{\log K_c}\right).
    \end{aligned}
    \label{eq:app_proto_terms}
\end{equation}
\emph{Diversity} encourages distinct prototypes within each channel to be orthogonal by penalizing their squared cosine similarity~\cite{wang2021interpretable}. \emph{Sparsity} encourages each cell to concentrate its activation on a few concepts within each channel~\cite{moffett2026cosine}. \emph{Coverage} encourages the batch mean activation to be uniform across the concepts in each channel, while allowing individual wells to have different activation profiles~\cite{boudiaf2020information}.

We combine the three terms as
\begin{equation}
    \mathcal L_{\mathrm{proto}}
    = \lambda_{\mathrm{div}}\mathcal L_{\mathrm{div}}
    + \lambda_{\mathrm{sp}}\mathcal L_{\mathrm{sp}}
    + \lambda_{\mathrm{cov}}\mathcal L_{\mathrm{cov}}.
    \label{eq:prototype_loss}
\end{equation}

% \FloatBarrier
\section{Dataset and preprocessing}
\label{sec:app_dataset}
We use the following datasets in our evaluation.

\textbf{JUMP-CP, cpg-target2.} A subset of JUMP Cell Painting (JUMP-CP)~\cite{chandrasekaran2023jump} that consists of compounds with strong phenotypic effects. It comprises 11 sources, 107 batches, 141 plates and 64,485 wells, with 301 unique perturbations~\cite{hayir2026morphohelm}. Each compound has many replicates across multiple laboratories.

\textbf{Bray.}
A screen from a single institution, the Broad Institute~\cite{bray2017dataset}, distributed through the GigaScience Database (GigaDB). U2OS cells were treated with 30,616 compounds on 406 plates. Each well was imaged at up to six sites in five fluorescence channels.

\textbf{BBBC036.}
An image set of the Broad Bioimage Benchmark Collection, collected at a single institution, the Broad Institute. Its images and profiles come from the GigaScience dataset of Bray et al.~\cite{bray2017dataset}, which is distributed through the GigaScience Database (GigaDB). It comprises 1 source, 1 batch, 406 plates and 153,370 wells~\cite{hayir2026morphohelm}. It contains 1,551 compounds annotated with a known mechanism of action from the Drug Repurposing Hub.

\begin{figure*}[p]
\begin{minipage}[c][\textheight][c]{\textwidth}
\centering
  \includegraphics[width=\linewidth]{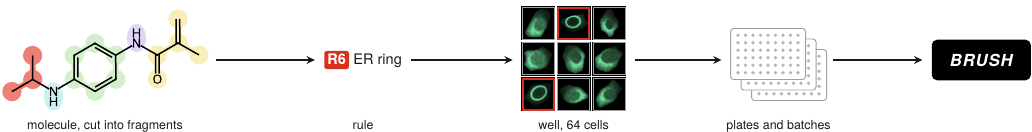}
  \caption{\textbf{FunnyCells plants known rules: a part of the molecule changes some cells of its well.}
    The molecule is cut into recognizable chemical substructures (pale colors). Rule R6 fires on its propyl group (red) and gives some cells of the molecule's well an ER ring (red frames). Wells are arranged on plates, and each batch of plates reproduces the imaging conditions of one real plate. Each molecule and the cells in its well form a training pair for a retrieval model such as BRUSH.}
  \label{fig:ch1_overview}

  \medskip
  \nextfloat
  \includegraphics[width=\linewidth]{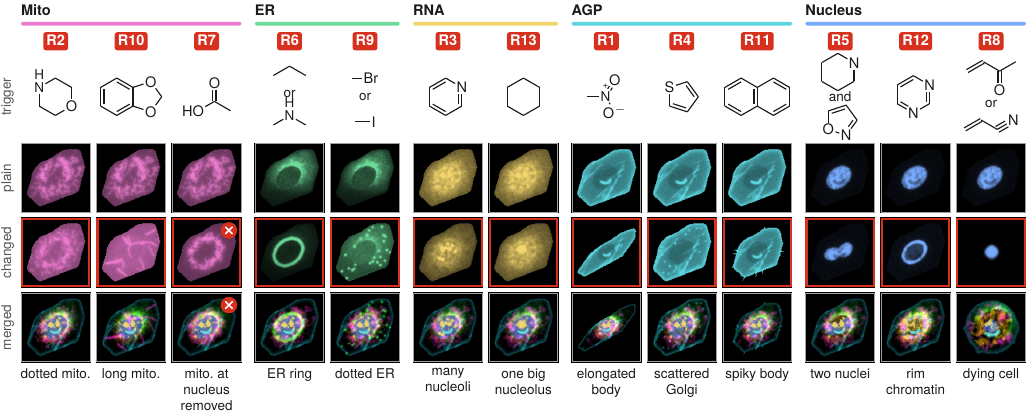}
  \caption{\textbf{Each of the 13 rules makes one clear change in one stain.} Each column shows one rule, grouped by the stain that shows the change. The top row shows the trigger: the chemical group or combination of groups in a molecule that activates the rule. The next two rows show the same cell in that stain, first without the change and then with it (red frame). The bottom row shows the cell with all five stains merged. R7 removes a look instead: the natural cells with mitochondria at the nucleus (red cross).
    We use the same example cell across columns so that the effects can be compared directly.}
  \label{fig:ch1_atlas}

\medskip
\begin{minipage}{\linewidth}
\centering
\small
\setlength{\tabcolsep}{5pt}
\captionsetup{type=table}
\caption{\textbf{The 13 rules of FunnyCells.} Type: describes how the rule works. Trigger: chemical group or groups that activate the rule. Each matching group must form a whole fragment, except for R8, whose trigger can occur anywhere in the molecule. Change: the look that the rule gives to some cells of its wells, and the stain that shows it. The final three columns give the number of molecules that trigger each rule in the training, validation, and test splits. A molecule can trigger more than one rule.}
\label{tab:ch1_rules}
\begin{tabular}{@{}lllllrrr@{}}
\toprule
Rule & Type & Trigger & Change & Stain & Train & Val. & Test \\
\midrule
R1 & single & nitro group & elongated body & AGP & 360 & 51 & 115 \\
R2 & single & morpholine & dotted mitochondria & Mito & 293 & 46 & 92 \\
R3 & single & pyridine & many nucleoli & RNA & 662 & 98 & 188 \\
R4 & single & thiophene & scattered Golgi & AGP & 396 & 61 & 111 \\
R5 & AND & saturated N-ring and aromatic 5-ring & two nuclei & Nucleus & 136 & 25 & 28 \\
R6 & OR & propyl chain or N-methylamine & ER ring & ER & 708 & 110 & 185 \\
R7 & depletion & carboxylic acid & removes mitochondria at the nucleus & Mito & 210 & 30 & 65 \\
R8 & toxic & Michael acceptor (enone or acrylonitrile) & dying cell & Nucleus & 185 & 23 & 64 \\
R9 & single & bromine or iodine & dotted ER & ER & 327 & 44 & 109 \\
R10 & single & benzodioxole & long mitochondria & Mito & 168 & 38 & 51 \\
R11 & single & naphthalene & spiky body & AGP & 132 & 16 & 38 \\
R12 & single & pyrimidine & chromatin at the nuclear rim & Nucleus & 190 & 23 & 45 \\
R13 & single & cyclohexane & one big nucleolus & RNA & 223 & 31 & 68 \\
\bottomrule
\end{tabular}
\end{minipage}
\end{minipage}
\end{figure*}
\begin{figure*}[t]
  \centering
  \includegraphics[width=\textwidth]{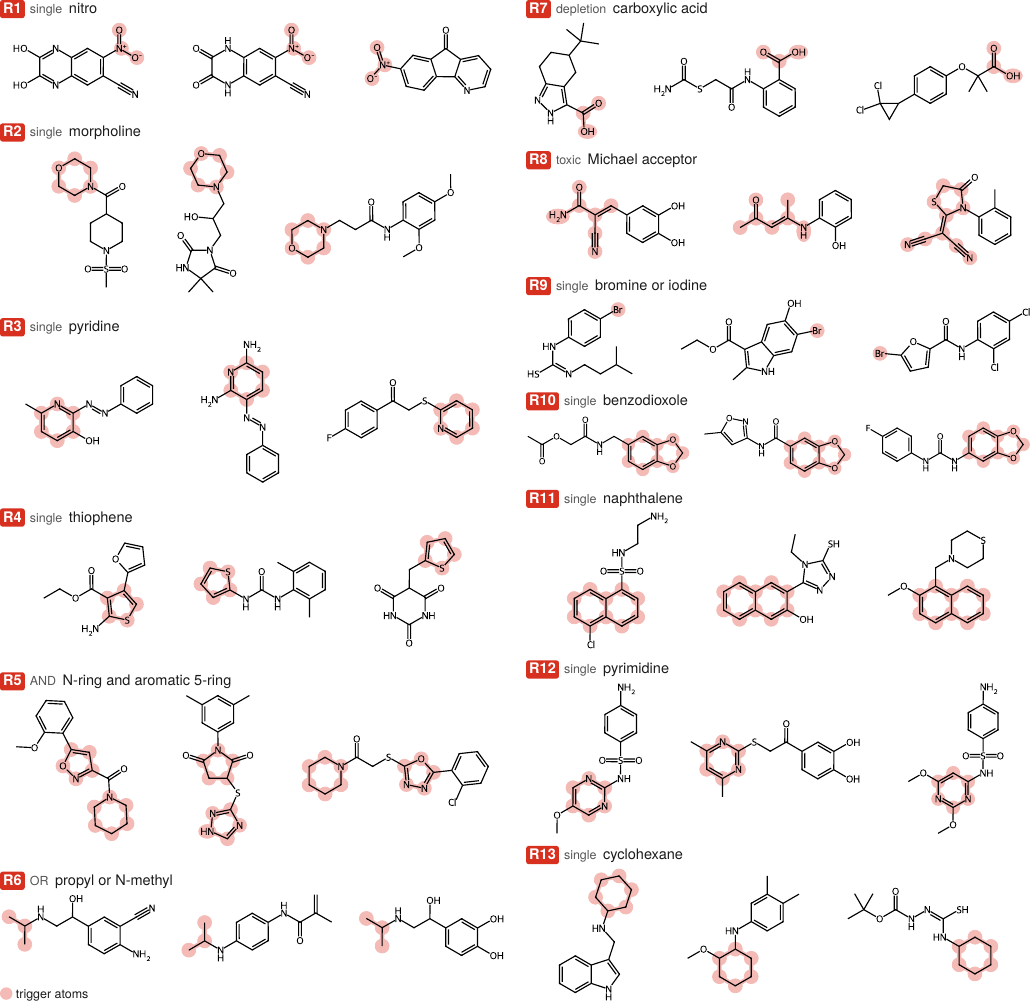}
  \caption{\textbf{The triggers are ordinary chemical groups of real test molecules.} Each card shows a rule with its logic and trigger, and three test molecules that trigger only this rule. Red: the trigger atoms, the ground truth of the atom I-AUROC. Molecules: from the four smallest single-rule test molecules of each rule, those without groups that resemble other triggers.}
  \label{fig:ch1_rules}
\end{figure*}

\begin{figure*}[t]
  \centering
  \includegraphics[width=\textwidth]{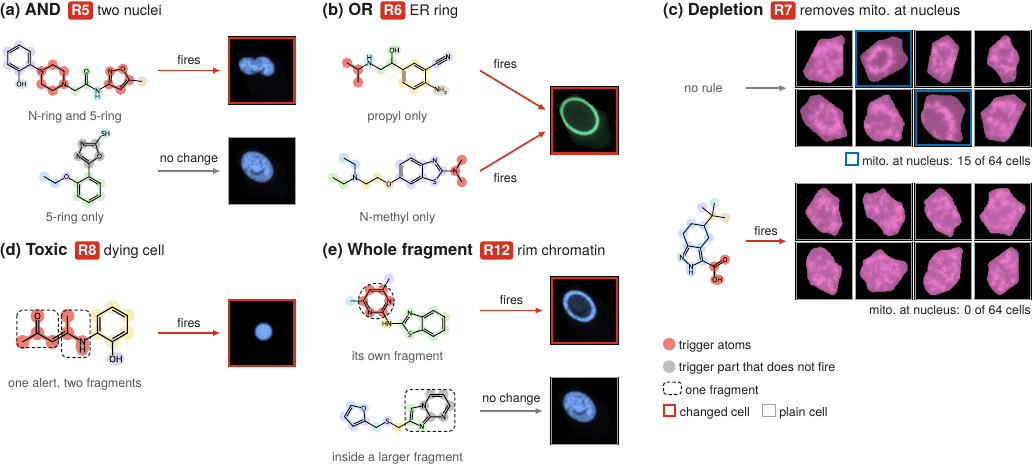}
  \caption{\textbf{The rules combine their triggers in five ways.} (a)~R5 fires only when both groups are present (red); one group alone (grey) changes nothing. (b)~R6 fires on either group. (c)~R7 removes cells: in a well without rules, about a quarter of the cells have mitochondria at the nucleus (blue frame); in the well of an acid, none do (8 typical cells of each well). (d)~R8 detects a toxic group anywhere in the molecule, even when it spans two fragments (dashed line). (e)~For the other rules, each trigger group must form a whole fragment. For example, R12 fires when pyrimidine forms its own fragment. A pyrimidine within a larger fused ring system does not trigger R12.}
  \label{fig:ch1_logic}
  \vspace{-10pt}
\end{figure*}
\begin{figure*}[t]
  \centering
  \includegraphics[width=\textwidth]{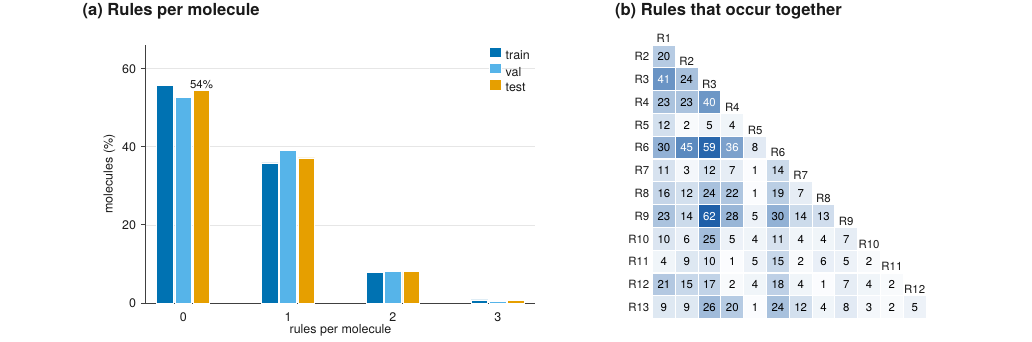}
  \caption{\textbf{Most molecules trigger at most one rule, and every pair of rules occurs together in some molecules.} (a)~Rules per molecule, as a share of each split. One training molecule with four rules is not shown. (b)~Molecules with both rules, over all splits. \Cref{tab:ch1_rules} gives the molecules of each rule.}
  \label{fig:ch1_stats}
\end{figure*}

\section{FunnyCells dataset}
\label{sec:app_funnycells}

We built FunnyCells, a synthetic Cell Painting dataset, to test whether a model can match a molecule to the correct well and identify the atoms and cells that explain the match. A chemical group can change how cells look, but real screens rarely annotate both the atoms responsible for an effect and the individual cells that exhibit it. In FunnyCells, we plant morphological changes in selected cells according to rules triggered by specific chemical groups in the molecule (\cref{fig:ch1_overview}). For each planted change, we know which atoms triggered it and which cells were affected.

FunnyCells uses the 10,578 compounds from the Bray screen and the data split of CellCLIP, as in our retrieval experiments. The simulated plates reproduce the imaging differences between real plates of the screen, and the files follow the original screen's format, so models built for the real data run on FunnyCells unchanged. We generated three worlds that differ only in the fraction of cells per well affected by each rule: 5\%, 10\% or 30\%. The main experiments use the 10\% world.
\begin{figure*}[t]
  \centering
  \includegraphics[width=\textwidth]{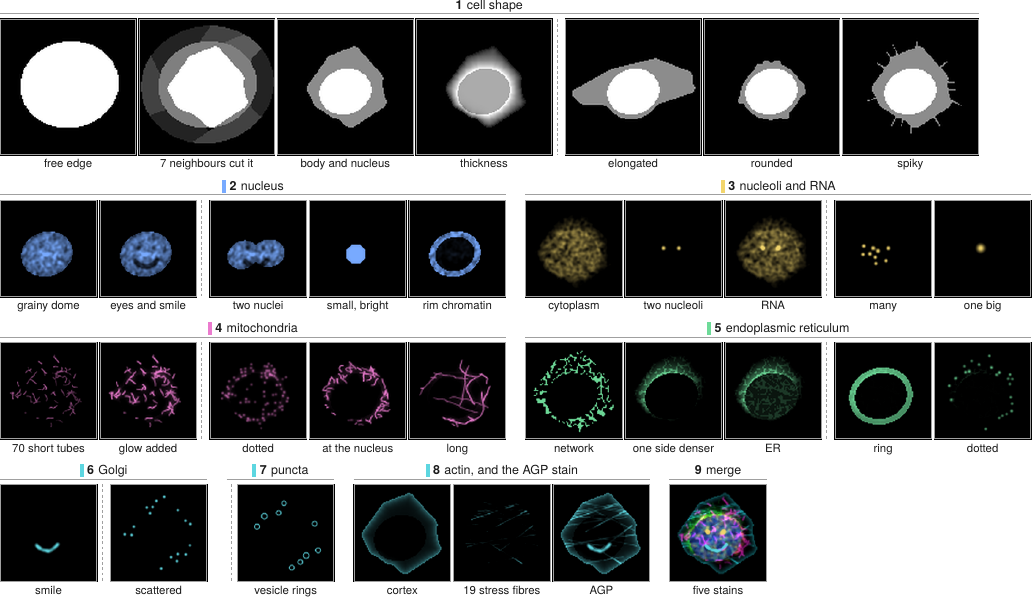}
  \caption{\textbf{Drawing a synthetic cell one part at a time.} The drawing steps on one plain cell (median plate).
    The numbers indicate the drawing order. The images to the left of each dashed line show how we draw that part of the plain cell. The images to the right show its variants, which change only the corresponding part. Row~1 shows the cell shape. Rows~2--4 show the individual parts. Each stain has its own color and brightness scale. In the plain cell, the nucleus outlines a face, the two nucleoli form its eyes, and the Golgi forms its smile.}
      \label{fig:ch1_drawing}
\end{figure*}

\subsection{Rules}
\label{sec:app_funnycells_rules}

Each FunnyCells rule links a chemical group, its trigger, to one distinct visible change in the cell morphology (\cref{tab:ch1_rules,fig:ch1_atlas}).
We want every change to have exactly one known cause, so each rule changes one part of the cell and no two rules share a change. Every stain shows two or three of the changes, so a model needs all five stains. The triggers are ordinary chemical groups that many real molecules carry (\cref{fig:ch1_rules}), and their atoms are the ground truth for atom attributions. We cut each molecule into fragments with the BRICS algorithm. For most rules, the trigger motif must form a whole fragment. For example, a pyrimidine within a larger fused ring system does not trigger R12.

In nine rules, a single chemical group triggers a single visible change. Of the remaining four, one requires both groups in a pair, one requires only one of the two groups, one removes a cell population, and one causes cell death (\cref{fig:ch1_logic}).

\textbf{AND (R5).} The change needs two groups: a saturated ring with nitrogen, such as piperidine, and an aromatic five-membered ring with a heteroatom other than thiophene, the trigger of R4. One group alone changes nothing, so a good explanation points to both.

\textbf{OR (R6).} A propyl chain or an N-methylamine is enough, so an explanation should point to the group that the molecule has.

\textbf{Depletion (R7).} A carboxylic acid removes cells instead of adding them: the natural cells with mitochondria at the nucleus, a quarter of all natural cells, disappear from its wells. A model has to notice that a common look is missing.

\textbf{Toxicity (R8).} A Michael acceptor anywhere in the molecule makes some cells die. This group often spans two or three fragments, so its trigger atoms are all the fragments it touches.

A single molecule can trigger several changes in the same well. In the test set, 9\% of molecules trigger two or three rules, while 54\% trigger none. Across all splits, every pair of rules occurs together in at least one molecule (\cref{fig:ch1_stats}). Wells with multiple changes let us test whether an explanation identifies which chemical group triggered each change.

\subsection{Cells}
\label{sec:app_funnycells_cells}

We draw cells instead of editing real images, because only then do we know every change. Each cell is a crop of 96$\times$96 pixels in the five Cell Painting stains: Nucleus, ER, RNA, AGP and Mito.

\textbf{Parts.} A cell has seven parts: the body, the nucleus, the nucleoli, the mitochondria, the ER, the Golgi and the puncta. Each part has a default look and up to three variants, such as an elongated body, two nuclei or dotted mitochondria. Each part also has its own random generator, so a variant changes only its own part and leaves the rest of the cell as it was. Only a change in body shape also shifts the positions of the parts inside it (\cref{fig:ch1_drawing}). This keeps the rules clean: a rule switches one part to one variant and nothing else. A plain cell, with every part in its default look, smiles: the nucleus is its face, the two nucleoli are its eyes and the Golgi is its smile.
\begin{figure*}[t]
  \centering
  \includegraphics[width=\textwidth]{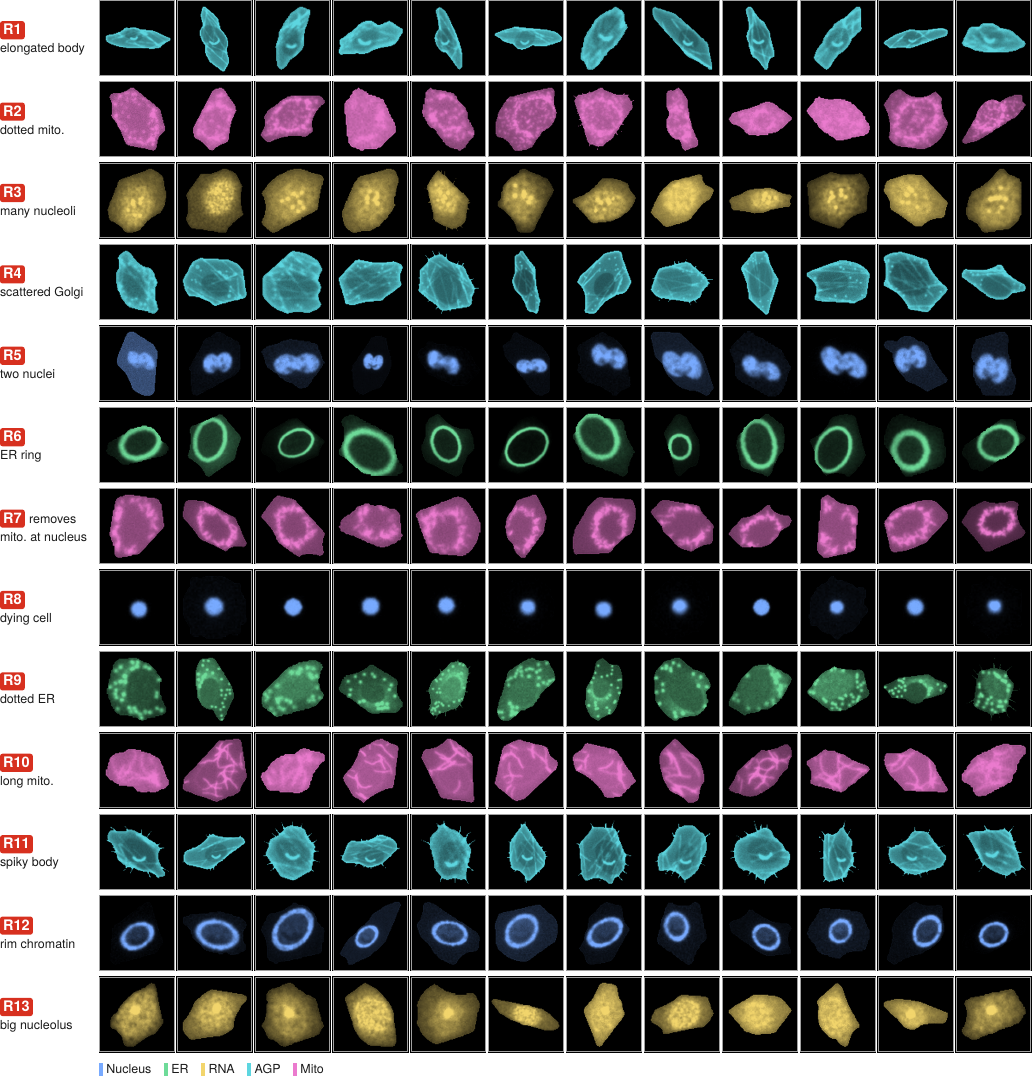}
  \caption{\textbf{The same look varies from cell to cell and from plate to plate.} Each row: the look of one rule on 12 cells, each with a random drawing seed and plate profile, in the look's stain.  The other parts of each cell keep their natural variants. R7's row shows the look it removes.}
  \label{fig:ch1_variability}
\end{figure*}

\textbf{Drawing.} We draw a cell in 12 steps (\cref{fig:ch1_drawing}) on a canvas of 192$\times$192 pixels of 0.65\,\textmu m, as in the real images.

\textbf{Step 1: cell shape.} The cell gets a radius $R$ of 22 to 42 pixels. Its free edge is an ellipse of radius about $1.2R$, up to twice as long as wide. Four to seven neighbors cut it with walls at $0.75R$ to $1.15R$ from the center, straight or (40\%) curved, as if a round neighbor pushes in. We round off the corners. The nucleus is an ellipse with a short half-axis of $0.4R$ to $0.6R$, a little off-center. The thickness is 1 next to the nucleus, falls towards 0.25 over 6 to 12 pixels, is 0.6 over the nucleus and fades to 0 at the edge. The variants are elongated (2.8 to 3.6 times as long as wide), rounded (small and round, with 5 to 10 blebs) and spiky (10 to 15 filopodia).
\begin{figure*}[t]
  \centering
  \includegraphics[width=\textwidth]{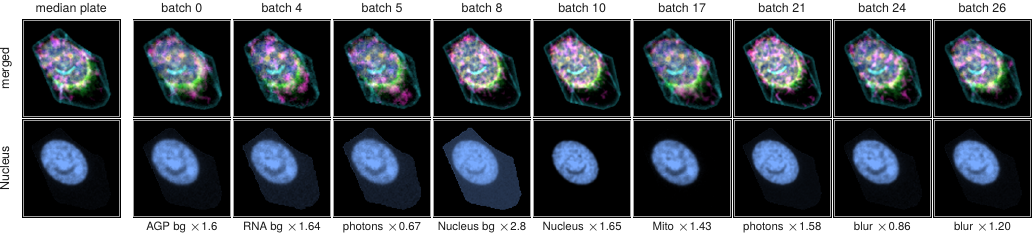}
  \caption{\textbf{Each batch copies the imaging of one real plate, so the same cell looks different in every batch.}
    One plain cell on the median plate and on 9 of the 30 batch profiles, merged and in Nucleus, as DINOv2 gets them.
    The profiles cover blur, background, brightness and noise. Under each column: its factor against the median plate
    (bg: background). Fewer photons give more noise.}
  \label{fig:ch1_plates}
\end{figure*}
\begin{figure*}[t]
  \centering
  \includegraphics[width=\textwidth]{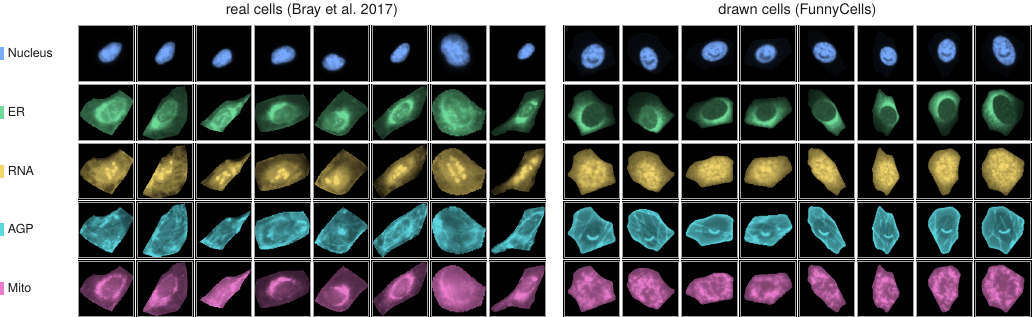}
  \caption{\textbf{Drawn cells resemble real cells in all five stains.} Left: 8 whole cells of one real well of Bray et al. Right: the first 8 drawn plain cells, imaged with the median settings of the 30 plates (median plate). Each column is one cell and each row one stain.}
  \label{fig:ch1_real}
\end{figure*}

\textbf{Step 2: nucleus.} The Nucleus stain is a grainy dome, 1 in the middle and 0.6 at the rim. The nucleus is the face of a smiling cell, round and tilted by at most $15^\circ$. The stain is up to 55\% weaker under the two eyes and along the smile, an arc of $120^\circ$. The variants are two nuclei (two smaller copies), small and bright, and rim chromatin (bright only near the rim). The last two have no nucleoli.

\textbf{Step 3: nucleoli and RNA.} The RNA stain follows the thickness, with a grain and a weak nucleus. The nucleoli are the eyes: two equal Gaussian spots with $\sigma$ of 1.3 to 1.6 pixels. The variants add 5 to 7 more spots (many) or replace the eyes with one spot of twice the width between them (one big).

\textbf{Step 4: mitochondria.} We draw one short, wiggly tube per 20 pixels of cytoplasm, with 2 to 4 random steps of 2.2 pixels. Most tubes start near the nucleus, where the cell is thick, and some over it. A soft glow follows. The variants are dotted, at the nucleus (tubes start only within 7 pixels of it) and long (12 to 20 tubes of 10 to 18
steps).
\begin{figure*}[t]
  \centering
  \includegraphics[width=\textwidth]{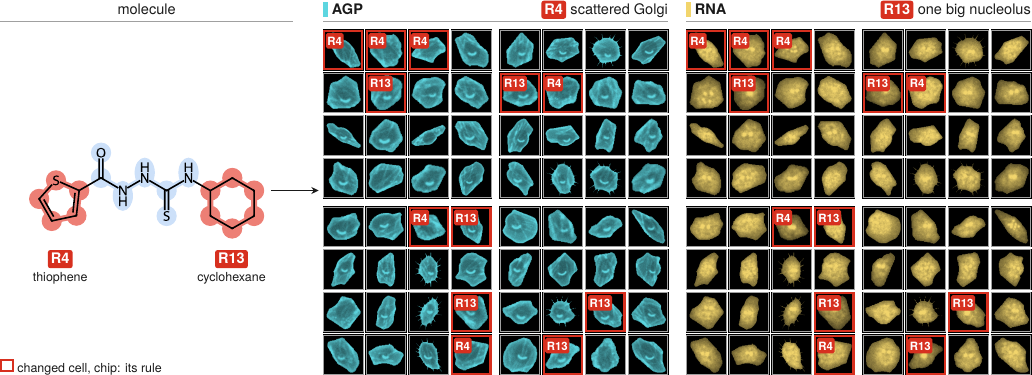}
  \caption{\textbf{A molecule with two rules gets two separate sets of changed cells.} Left: the molecule of the well, which triggers two rules. Pale colors mark its substructures, and red highlights the two triggers. Right: all 64 cells of the well (4 sites of 16 cells) in AGP and RNA. The AGP channel shows the scattered Golgi caused by R4, and the RNA channel shows the single large nucleolus caused by R13. Each rule changes six cells (10\% world). A red frame marks each changed cell, and the label identifies the rule that changed it.}
  \label{fig:ch1_tworule}
\end{figure*}

\textbf{Step 5: ER.} The ER is a fine network of thin lines where a smooth random texture crosses zero. It follows the thickness and is up to 1.8 times denser on one random side. A faint line circles the nucleus, and some ER lies over it. The variants dim the network to a quarter and add a bright ring around the nucleus, 5 pixels wide, or 20 to 35 bright dots.

\textbf{Step 6: Golgi.} The Golgi is the smile in AGP: small spots every 1.7 pixels along the arc under the eyes. Its variant scatters 12 to 20 brighter spots over the cytoplasm.

\textbf{Step 7: puncta.} A default cell has no puncta. The variant adds 5 to 9 small rings (vesicles) in AGP.

\textbf{Step 8: actin.} Actin gives AGP a base level, a bright cortex at the edge and 8 to 19 straight stress fibers roughly along the cell, all 40\% weaker over the nucleus. A rounded cell has no fibers, and filopodia are full of actin. AGP keeps, at each pixel, the brightest of actin, Golgi and puncta.

\textbf{Step 9: merge.} The five layers become the five stains, and the plate profile scales the brightness of each.

\textbf{Step 10: microscope.} Each stain gets (a) a blur of 0.9 to 1.3 pixels, (b) haze, its own light again at a quarter of the brightness, spread over 6 pixels, (c) a background of 0.3 (Nucleus) to 1.6 (Mito) times the brightness of its structures, and (d) shot noise for 600 photons per unit of brightness.

\textbf{Step 11: crop.} We crop the cell as real cells are cropped: its bounding box plus 10\% on each side, made square, resized to 96$\times$96 pixels, set to zero outside the cell and stored in 8 bits.

\textbf{Step 12: DINOv2 input.} DINOv2-base embeds each stain alone, as for real cells: scaled between its 1st and 99th percentiles, copied into three color channels, resized to 256 pixels and cut to the center
224.

\paragraph{Plates.} Imaging conditions vary across batches in real screens. To reproduce this variation in FunnyCells, we use the DMSO control wells from 30 plates in the Bray screen. Each simulated batch uses the settings measured on one real plate, including cell size, brightness and background for each stain, blur, and noise. As a result, the same drawn cell looks different across batches (\cref{fig:ch1_plates}).

\paragraph{Realism.} We tuned the drawing on real DMSO cells of the Bray screen, so that simple statistics of the crops, such as size, brightness and texture, fall in the range of real cells. Drawn cells look like real cells (\cref{fig:ch1_real}).

\paragraph{Looks and rules.} Every rule except R7 plants one look. For most rules, this is a variant of one cell part. R8 produces a dying cell with a round, shrunken body and a small, bright nucleus. R7 removes a look instead. Only the big nucleolus of R13 and the dying cell of R8 exist through rules alone. Every other variant also appears in 5\% of the natural cells (mitochondria at the nucleus in 25\%), and every look varies from cell to cell and from plate to plate (\cref{fig:ch1_variability}). As in real screens, one changed cell does not prove a rule, but the number of changed cells in a well does. A model has to read
the whole well, not a single cell.

\subsection{Wells, plates and worlds}
\label{sec:app_funnycells_wells}

A well has 64 cells, with 16 cells at each of four imaging sites. Each rule of the well's molecule changes a fixed number of its cells: 3, 6 or 19 in the 5\%, 10\% and 30\% worlds (at most 70\% of a well in total). All other cells are natural, so the well of a molecule without a rule looks like a DMSO well. A molecule with two rules gets two separate groups of changed cells, one per rule, so we know which cells each trigger explains (\cref{fig:ch1_tworule}). In the wells of R7, no cell shows mitochondria at the nucleus.

Each molecule has three wells, normally on three different plates. The 87 plates have 384 wells each, with DMSO in the last column, and form 30 batches of consecutive plates. We place the molecules of all splits at random, so every plate mixes training, validation and test molecules, as the real plates do. Each split draws its cells from its own library of drawings, so no drawn cell appears in two splits. The three worlds share the molecules, the plates and the wells, and only the number of changed cells differs. The worlds thus change one thing: how strong the signal of a rule is.

% \FloatBarrier
% \raggedbottom
\section{Training details}
\begin{table}[htbp]
\centering
\small
\setlength{\tabcolsep}{4pt}
\caption{Hyperparameters of BRUSH.}
\label{tab:app_hyperparameters}
\begin{tabular}{@{}ll@{}}
\toprule
Hyperparameter & Value \\
\midrule
Backbone & DINOv2 \\
Channels $C$ & 5 \\
Prototypes per channel $K_c$ & 32 ($K=160$) \\
Temperature $\tau_c$, learned & initialized to 0.1, clipped at 0.01 \\
SEAL layers & 4 \\
SEAL width & 1,024 \\
SEAL dropout & 0.1 \\
Fragment weighting width $d$ & 64 \\
% $\eta$, learned & initialized to 5, clipped at 1 \\\midrule
$\lambda_{\mathrm{BT}}$, off-diagonal weight & 1, $5\times10^{-3}$ \\
$\lambda_{\mathrm{div}}$, $\lambda_{\mathrm{sp}}$, $\lambda_{\mathrm{cov}}$ & $10^{-2}$, $10^{-3}$, $10^{-2}$ \\
$\lambda_{\mathrm{SEAL}}$ & $10^{-4}$ \\
Optimizer & AdamW~\cite{loshchilov2017decoupled}, $\beta=(0.9, 0.999)$ \\
Learning rate & $3\times10^{-4}$ \\
Schedule & Cosine scheduler~\cite{loshchilov2016sgdr} \\
Batch size $B$ & 224 \\
Epochs & 100  \\
Precision & bfloat16 mixed \\
Seeds & 42, 43, 44 \\
GPU & single NVIDIA GH200/H100 \\
\bottomrule
\end{tabular}
\end{table}
\begin{table}[t]
\centering
\small
\caption{\textbf{Learnable and total parameters, in millions.} Learnable: trained in contrastive training. Frozen: the image feature extractor and, for BRUSH, Cellpose-SAM (about 305M).}
\label{tab:learnable_parameters}
\begin{tabular}{@{}lrrr@{}}
\toprule
Model & Learnable & Frozen & Total \\
\midrule
CLOOME & 29.29  & 0 & 29.3 \\
CLOOME$^{\ddagger}$ & 15.58 & 21.5 & 37.1 \\
CLOOME$^{\ddagger}$ (CLOOB) & 15.58  & 21.5 & 37.1 \\
MolPhenix$^{*}$ (S2L) & 12.62  & 21.5 & 34.1 \\
MolPhenix$^{*}$ (SigLIP) & 12.62  & 21.5 & 34.1 \\
PhenMol & 27.24  & 1,136.5 & 1,163.7 \\
CellCLIP (Base) & 194.36 & 86.6 & 280.9 \\
CellCLIP (Giant) & 449.88 & 1,136.5 & 1,586.4 \\
BRUSH (Small) & 13.08 & 327.1 & 340.1 \\
BRUSH (Base) & 13.15 & 391.6 & 404.7 \\
BRUSH (Giant) & 13.27 & 1,441.5 & 1,454.8 \\
\bottomrule
\end{tabular}
\end{table}

\label{sec:app_training}
\paragraph{Training.}
For the retrieval evaluation, BRUSH is trained on pairs of a well and the molecule that treated it. We train for 100 epochs with a batch size of 224 in bfloat16 mixed precision, using the AdamW optimizer and a learning rate of $3\times10^{-4}$. We run each training with three seeds (42, 43 and 44). We limit the number of cells per well to 256 and sample them evenly from the sites of the well. \Cref{tab:app_hyperparameters} lists all hyperparameters. We encode the DINOv2 features offline, store them as 16-bit floating-point numbers, and reuse them in training and evaluation. The other benchmarks use the representations of the model trained on Bray~\cite{bray2017dataset}, without any fine-tuning. BRUSH trains for approximately 3 hours. 
 
\paragraph{Learnable parameters.}
\label{sec:app_parameters}
\Cref{tab:learnable_parameters} compares the trainable, frozen, and total parameters. With DINOv2-Giant as the image backbone for both methods, BRUSH trains 13.27M parameters and CellCLIP trains 449.88M, a reduction of 97.1\%. Including the frozen image backbone and, for BRUSH, the Cellpose-SAM segmentation model, BRUSH has 1,454.8M total parameters and CellCLIP has 1,586.4M, a reduction of 8.3\%.

\section{Evaluation metrics details}
\label{sec:app_metrics}

\subsection{Cross-modal retrieval}
Cross-modal retrieval asks whether a model can identify the molecule that produced a given phenotype or, in the other direction, the well treated with a given molecule. We evaluate retrieval using Recall@$k$, the fraction of queries whose correct match ranks among the top $k$ candidates. On the Bray screen, we have $N$ test pairs $(\mathcal W_n,\mathcal G_n)$, each consisting of a well and the molecule used to treat it. The model embeds each well $\mathcal W_n$ as $\mathbf v_n$ and each molecule $\mathcal G_n$ as $\mathbf u_n$. We compute the cosine similarity between every well and every molecule,

\begin{equation}
    S_{nm}=\frac{\mathbf v_n^\top\mathbf u_m}
    {\|\mathbf v_n\|_2\,\|\mathbf u_m\|_2},
    \qquad n,m\in\{1,\ldots,N\}.
    \label{eq:app_score_matrix}
\end{equation}
For molecule-to-well retrieval, molecule $\mathcal G_m$ is the query, and we rank the wells by decreasing $S_{nm}$. Let $r_m$ be the rank of its paired well $\mathcal W_m$. Recall@$k$ is then
\begin{equation}
    \mathrm{R@}k=\frac{1}{N}\sum_{m=1}^{N}\mathds{1}[r_m\leq k],
    \label{eq:app_recall}
\end{equation}
where $\mathds{1}[\cdot]$ is the indicator function. We evaluate well-to-molecule retrieval in the same way, using each well as the query and the molecules as candidates. We report R@1, R@5, and R@10.

\subsection{MoA enrichment}
\label{sec:metrics_enrichment}
MoA enrichment asks whether compounds with the same mechanism of action (MoA) have similar image profiles. We use the MoA labels only to evaluate the ranking (not used in a training).

\paragraph{Odds ratio.}
Let $n$ be the number of compounds with an MoA annotation. A compound $q$ is a query if at least one other compound shares its MoA. We denote the set of such queries by $\mathcal Q$. For each query $q$, we rank the other $n-1$ compounds by the cosine similarity of their image profiles to the profile of $q$. The top 1\% form the retrieval set $\mathcal T_q$.

Among the retrieved compounds, let $a$ be the number that share the MoA of $q$ and $b$ the number with a different MoA. $c$ is the number of compounds with the MoA of $q$ that are not retrieved, and $d$ the number of compounds with different MoA that are not retrieved. The odds ratio measures how strongly the retrieval set is enriched in the MoA of $q$,
\begin{equation}
  \mathrm{OR}_q=\frac{a\,d}{b\,c}.
  \label{eq:metrics_or}
\end{equation}
Following MorphoHELM~\cite{hayir2026morphohelm}, we add $\frac{1}{2}$ to all four counts if any count is zero. This correction keeps the odds ratio finite and positive, even for MoAs shared by few compounds. We report the geometric mean of the odds ratios across queries.

\paragraph{Fraction significant.}
We also report the fraction of queries with significant enrichment. For each query $q$, we draw $M=100$ random sets from the other $n-1$ compounds, each of the same size as $\mathcal T_q$. We compute the odds ratio $\mathrm{OR}_q^{(i)}$ for each random set $i$. The empirical $p$-value is the fraction of these sets whose odds ratio is at least as large as the observed $\mathrm{OR}_q$,
\begin{equation}
    p_q=\frac{1}{M}\sum_{i=1}^{M}
    \mathds{1}\bigl[\mathrm{OR}_q^{(i)}\geq\mathrm{OR}_q\bigr].
    \label{eq:metrics_p}
\end{equation}
The fraction significant is the fraction of queries in $\mathcal Q$ with $p_q<0.05$,
\begin{equation}
    \text{Frac.\ sig.}=\frac{1}{|\mathcal Q|}
    \sum_{q\in\mathcal Q}\mathds{1}\bigl[p_q<0.05\bigr].
    \label{eq:metrics_frac}
\end{equation}
The geometric mean odds ratio summarizes the strength of enrichment across queries. The fraction significant tells us how often that enrichment is statistically significant.

\subsection{Replicate retrieval}
\label{sec:metrics_replicates}

We follow the replicate retrieval benchmark of MorphoHELM~\cite{hayir2026morphohelm}, which measures whether a query well retrieves other wells treated with the same compound. This task compares individual wells and tests whether replicates are close in the embedding space. We compare well embeddings by cosine similarity.

\paragraph{Restriction levels.}
With no restriction (NR), all wells except the query are candidates. Replicates can share a batch, a source, or a position on the plate, each of which can make wells look similar for technical reasons. We therefore evaluate three restrictions separately. We exclude candidates from the same batch as the query (not same batch, NSB), from the same source (not same source, NSS), or at the same plate position (not same layout, NSL). A query is eligible under a restriction if at least one other well treated with the same compound remains among the candidates.

\paragraph{Recall@1.}
Following MorphoHELM's released implementation, we report, for each restriction, the percentage of eligible query wells whose nearest candidate was treated with the same compound.

\paragraph{Mean average precision.}
For each compound with at least two wells, we randomly select one query well. We keep queries with at least one eligible replicate and call this set $\mathcal Q$.

For each query $w$, we rank candidate wells by cosine similarity. Let $R_w$ be the number of replicates in the ranking. If the $r$th replicate appears at rank $\rho_r$, then $r$ of the first $\rho_r$ wells are replicates. Average precision (AP) averages this fraction over all replicates. Mean average precision (mAP) averages AP over queries,
\begin{equation}
    \mathrm{AP}(w)=\frac{1}{R_w}\sum_{r=1}^{R_w}\frac{r}{\rho_r},
    \qquad
    \mathrm{mAP}=\frac{1}{|\mathcal Q|}\sum_{w\in\mathcal Q}\mathrm{AP}(w).
    \label{eq:metrics_map}
\end{equation}

\subsection{MoA classification}
\label{sec:metrics_moa_classification}

MoA classification measures how well the linear probe described in \cref{sec:app_eval} can predict a compound's MoA from its frozen representation.

\paragraph{Top-$k$ accuracy.}
Top-$k$ accuracy is the fraction of test compounds whose true MoA is among the $k$ classes with the highest predicted probabilities. We report the mean and standard deviation of top-1 and top-5 accuracy across the five folds.

\subsection{FunnyCells}
\label{sec:app_i_auroc}
\paragraph{Atom and cell I-AUROC.}
The I-AUROC is the area under the ROC curve (AUROC) with which a model's attribution scores separate the planted causes from the rest. For a molecule $m$, $\mathbf y_m$ marks its trigger atoms and $\mathbf a_m$ holds the scores of its atoms. For the test set, $\mathbf y$ marks the changed cells of all 2,116 wells and $\mathbf c$ holds the scores of these cells, each scored for its well's match with its own molecule. Then
\begin{align}
    \text{Atom I-AUROC} &= \frac{1}{|\mathcal M|}\sum_{m \in \mathcal M}\operatorname{AUROC}(\mathbf y_m, \mathbf a_m), \\
    \text{Cell I-AUROC} &= \operatorname{AUROC}(\mathbf y, \mathbf c).
\end{align}
The cell I-AUROC thus pools all test cells, including those of wells where no rule changed anything. In \cref{tab:funnycells,tab:ch2_doses}, $\mathcal M$ holds the 736 test molecules with a single rule that adds cells. In the results per rule (\cref{fig:ch2_perrule_worlds}) and per number of rules (\cref{fig:ch2_multirule}), $\mathcal M$ holds the molecules of each group, the trigger atoms of all their rules count, and the cell I-AUROC is computed per well and averaged.

% \FloatBarrier
\section{Evaluation details}
\label{sec:app_eval}
\paragraph{Cross-modal evaluation.}
We train BRUSH on the Bray screen, as in CLOOME and CellCLIP. The dataset comprises 10,578 small-molecule perturbations and 284,034 five-channel Cell Painting images. Following protocol provided by CellCLIP, we split the data by perturbation into training (70\%), validation (10\%), and test (20\%) sets. We evaluate retrieval using one well per test identifier. The 2,116 test identifiers represent 2,115 distinct chemical structures because one structure has two Broad identifiers. With the duplicate entry removed, BRUSH achieves the same R@1, R@5, and R@10 in both retrieval directions to two decimal places. We report CellCLIP benchmark for cross-modal retrieval on the Bray screen. We trained PhenMol using released code by the authors, with DINOv2 as the image encoder.
\begin{table*}[t]
\centering
\small
\setlength{\tabcolsep}{5pt}
\caption{\textbf{Replicate retrieval on JUMP, all metrics and baselines.} Recall@1 and mAP in \%. NR: no restriction. NSB, NSS, NSL: candidate wells from the batch, the source or the well position of the query are excluded. Chance Recall@1 is 0.33\%. \textbf{Bold}: best. \underline{Underline}: second best.}
\label{tab:app_replicates}
\begin{tabular}{@{}lcccccccc@{}}
\toprule
& \multicolumn{4}{c}{Recall@1\,$\uparrow$} & \multicolumn{4}{c}{mAP\,$\uparrow$} \\
\arrayrulecolor{beige}\cmidrule(lr){2-5}\cmidrule(l){6-9}\arrayrulecolor{black}
Method & NR & NSB & NSS & NSL & NR & NSB & NSS & NSL \\
\midrule
\multicolumn{9}{@{}l}{\textit{Reference}} \\
ResNet101 (untrained) & 3.56 & 4.12 & 1.78 & 0.87 & 0.62 & 0.64 & 0.52 & 0.19 \\
\midrule
\multicolumn{9}{@{}l}{\textit{Off-the-shelf features}} \\
CellProfiler & \underline{25.38} & \textbf{28.49} & \underline{14.64} & 5.04 & \underline{4.66} & \underline{4.82} & \underline{3.93} & 0.68 \\
ResNet101 (ImageNet) & 18.92 & 20.06 & 11.09 & 4.59 & 3.33 & 3.45 & 2.61 & 0.66 \\
DINOv2 CLS & 20.33 & 21.73 & 12.77 & \underline{5.07} & 3.53 & 3.69 & 3.12 & \underline{0.74} \\
DINOv2 patch mean & 18.34 & 19.93 & 11.43 & 4.82 & 3.04 & 3.20 & 2.71 & 0.61 \\
OpenPhenom & 17.59 & 20.13 & 9.13 & 4.20 & 2.34 & 2.50 & 1.74 & 0.47 \\
SubCell & 16.81 & 18.39 & 10.12 & 3.97 & 2.44 & 2.59 & 2.03 & 0.51 \\
\midrule
\multicolumn{9}{@{}l}{\textit{Contrastive methods}} \\
CLOOME & 18.37 & 22.24 & 5.65 & 4.38 & 1.69 & 1.86 & 0.93 & 0.35 \\
CellCLIP & 14.70 & 18.01 & 7.26 & 3.92 & 1.96 & 2.11 & 1.40 & 0.38 \\
\oursrule
\ours \oursname & \textbf{26.16} & \underline{27.60} & \textbf{17.51} & \textbf{5.75} & \textbf{5.22} & \textbf{5.38} & \textbf{4.40} & \textbf{0.86} \\
\ours \vsrow{1}{vs.\ best baseline} & \dpospct{3} & {\scriptsize\textcolor{negpurple}{$-$3\%}} & \dpospct{20} & \dpospct{13} & \dpospct{12} & \dpospct{12} & \dpospct{12} & \dpospct{16} \\
\bottomrule
\end{tabular}
\end{table*}
\begin{table}[t]
\centering
\small
\setlength{\tabcolsep}{5pt}
\caption{\textbf{MoA enrichment on BBBC036.} Share of the 1,074 queries with significant enrichment and geometric mean odds ratio (OR). \textbf{Bold}: best. \underline{Underline}: second best. $^{\dagger}$Trained without the annotated compounds. CLOOME, PhenMol and CellCLIP saw query compounds in training.}
\label{tab:bbbc036_moa_no_pca}
\begin{tabular}{@{}lcc@{}}
\toprule
Method & Frac. Sig. Queries (\%) & OR\,$\uparrow$ \\
\midrule
\multicolumn{3}{@{}l}{\textit{Reference}} \\
ResNet101 (untrained) & 1.9 & 9.19 \\
\midrule
\multicolumn{3}{@{}l}{\textit{Off-the-shelf features}} \\
CellProfiler & 2.8  & 9.35 \\
ResNet101 (ImageNet) & 2.2  & 9.24 \\
DINOv2 CLS & 7.1 & 10.53 \\
DINOv2 patch mean & 6.8 & 10.42 \\
OpenPhenom & 5.1 & 10.08 \\
SubCell & 7.0  & 10.44 \\
\midrule
\multicolumn{3}{@{}l}{\textit{Contrastive methods}} \\
CLOOME & 7.0  & 10.65 \\
PhenMol & 7.1 & 10.47 \\
CellCLIP & \underline{9.8} & \underline{11.26} \\
\oursrule
\ours \oursname$^{\dagger}$ & \textbf{10.2} & \textbf{11.47} \\
\ours \vsrow{1}{vs.\ best baseline} & \dpos{0.5}{4} & \dpos{0.21}{2} \\
\bottomrule
\end{tabular}
\vspace{-13pt}
\end{table}

\paragraph{MoA classification.}
We train linear probes to predict a compound’s MoA from its frozen well and molecular representations. We test whether the MoA of a compound can be predicted from them with a single linear layer. We use the 1,088 compounds with known MoA annotation in BBBC036 and keep the classes with at least five compounds, which gives 505 compounds in 43 classes. Of these, 356 are training compounds of the split and 149 come from its validation and test. We use five-fold cross-validation, stratified by MoA, in which all compounds with the same Bemis--Murcko scaffold lie in one fold. We predict the MoA from the wells and from the molecule, and average the representations of the replicate wells of a compound. As references, we report random chance, the most frequent MoA, the cell count of the wells, the ECFP4 fingerprint (2,048-bit Morgan fingerprint, radius 2)~\cite{rogers2010extended}, and the CellProfiler~\cite{carpenter2006cellprofiler} features. For the learned baselines, we extract embeddings using released checkpoints.

\paragraph{Replicate retrieval.}
We benchmark BRUSH on MorphoHELM~\cite{hayir2026morphohelm}, which evaluates how well learned representations transfer to other laboratories on cpg-target2 dataset. The task asks whether a well finds the other wells of its compound among the wells of all compounds. The benchmark provides four levels of restriction. With no restriction (NR), the candidates of a query well are all other wells. Not same batch (NSB) excludes the candidates from the batch of the query, not same source (NSS) excludes those from its source, and not same layout (NSL) excludes those at its well position. We evaluate replicate retrieval on cpg-target2 using the protocol and code released by MorphoHELM. We use released checkpoints for the learned baselines.

\paragraph{MoA Enrichment.}
MoA classification asks how easily the MoA labels can be distilled from a representation. MoA enrichment asks instead whether compounds with the same MoA have similar image profiles, without using any labels. We reuse the benchmark of MorphoHELM~\cite{hayir2026morphohelm} on BBBC036. A compound is a query if at least one other compound has its MoA, which holds for 1,074 compounds. The profile of a compound is the average of the representations of its wells. Of the annotated compounds, 758 are training compounds of the split, which could affect the results, because the benchmark retrieves with the representations directly, without any fine-tuning. We therefore train BRUSH again without them for this benchmark. This removes 760 compounds, the 758 and two more that have the same structure under another identifier, and leaves 6,643 training compounds, so that no query compound is in the training set of BRUSH. We used released baseline checkpoints and followed the MorphoHELM evaluation protocol.
% \FloatBarrier
\section{Extended results}
\label{sec:app_results}

\paragraph{Replicate retrieval.}

\Cref{tab:app_replicates} shows extended results of replicate retrieval. When all wells from the query's source are excluded, the setting that evaluates retrieval across laboratories, BRUSH reaches a Recall@1 of \textbf{17.51\%}, against \textbf{14.64\%} for CellProfiler. Without restrictions, BRUSH reaches \textbf{26.16\%}, against \textbf{25.38\%}. With the batch of the query excluded, CellProfiler is higher, with \textbf{28.49\%} against \textbf{27.60\%}. In mAP, BRUSH has the highest value in all four settings, for example \textbf{4.40\%} against \textbf{3.93\%}.

\paragraph{MoA enrichment.}
\Cref{tab:bbbc036_moa_no_pca}  reports MoA enrichment on BBBC036. We report the benchmark without the projection to principal components, which keeps the concept coordinates of BRUSH. BRUSH has the largest share of significantly enriched queries, \textbf{10.2\%} (110 of 1,074), and the highest odds ratio \textbf{11.47}, although it is the only contrastive model in the table that saw no query compound in training. The best baseline is CellCLIP with 9.8\%, and the difference between them is small.

\section{FunnyCells Results}
\label{sec:app_results_synth}

FunnyCells plants every cause of a match, so we can check not only whether a model retrieves the right items, but also whether it does so for the right reasons. We ask three questions. Does BRUSH find the matches? Do its explanations point to the planted causes? And are they faithful, so that removing what they point to removes the match? We compare BRUSH with the two post-hoc baselines of \cref{tab:funnycells} (\cref{sec:app_funnycells_baselines}) on the 2,116 test molecules and their wells. A match is correct if both items have the same set of rules. I-AUROC measures how well an attribution ranks the trigger atoms above the other atoms of a molecule, and the changed cells above the other cells of a well (see~\cref{sec:app_i_auroc}).

\paragraph{Setting.} Unless stated otherwise, we report the 10\% world, where a rule changes 6 of the 64 cells of a well, as means over three seeds. Examples come from seed 0.

\subsection{Baselines}
\label{sec:app_funnycells_baselines}

Both baselines need a post-hoc explainer, and both read the same cell features (\cref{eq:cell_features}), splits and seeds as BRUSH.

\paragraph{GCN + GNNExplainer.} To isolate what the fragments add, GCN is BRUSH with the whole molecule as a single fragment. SEAL then uses one message map for all bonds and pools all atoms, so it reduces to the graph convolutional network it is built on~\cite{musial2025fragment}. Everything else is shared with BRUSH, including the morphology branch, the objective (with $\lambda_{\mathrm{SEAL}}=0$, as there are no bonds between fragments) and the training schedule. GCN retrieves as well as BRUSH (\cref{tab:ch2_doses}), so a gap in attribution cannot come from a weaker model. Its score still decomposes exactly over cells, so its cell attributions are its own contributions, but its atoms need GNNExplainer~\cite{ying2019gnnexplainer}. We use the defaults of PyTorch Geometric with two small changes: the mask penalties act from the first step, because we fit many molecules at once, and the error is normalized by the spread of the true-pair scores, because the default penalty weights assume an error of order one.

\paragraph{CellCLIP + Integrated Gradients.} CellCLIP~\cite{lu2026cellclip} is the strongest contrastive baseline on real data (\cref{tab:retrieval_benchmark}). We use the released model with its authors' recipe and change only two things. First, an item is a well with its cells as instances, instead of a compound with its site images, because FunnyCells changes single cells and the cell I-AUROC needs one attribution per cell. Second, we train for 25 instead of 50 epochs, chosen on the validation set, because longer training memorizes the training pairs through the unique compound names in the captions. Integrated Gradients~\cite{sundararajan2017axiomatic} attributes the score to the cells and to the SMILES tokens of the caption, and we share each token's attribution among the atoms it covers.

\subsection{Retrieval and attribution}
\label{sec:app_funnycells_retrieval}
\begin{figure*}[t]
  \centering
  \includegraphics[width=\textwidth]{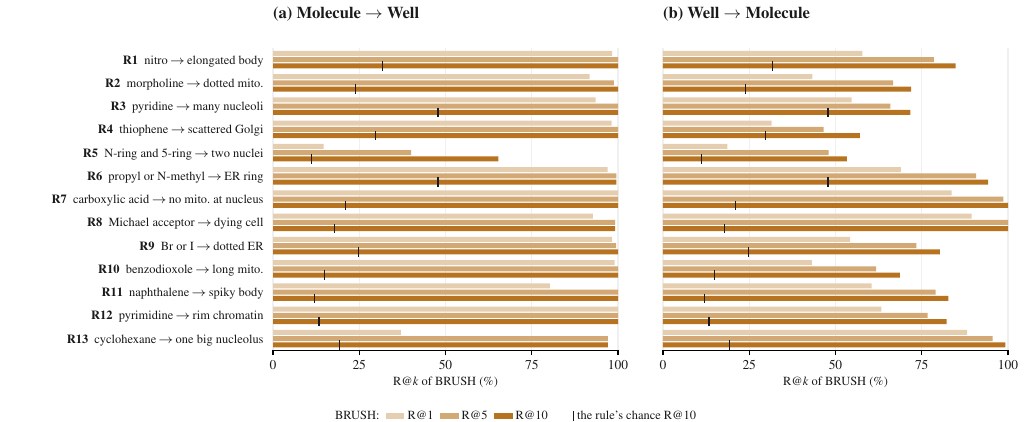}
  \caption{\textbf{From a molecule, BRUSH almost always finds a well of the same rule.}
    Retrieval of BRUSH per rule, for the test molecules (wells) with only this rule: R@1, R@5 and R@10 (pale to full color), (a)~from molecules to wells and (b)~from wells to molecules. Black tick: the rule's chance R@10. As in \cref{tab:funnycells}, the queries are the 966 test molecules (wells) with at least one rule, ranked against all 2,116 test wells (molecules), and chance is a random ranking.}
  \label{fig:ch2_perrule}
\end{figure*}
\begin{figure*}[t]
  \centering
  \includegraphics[width=\textwidth]{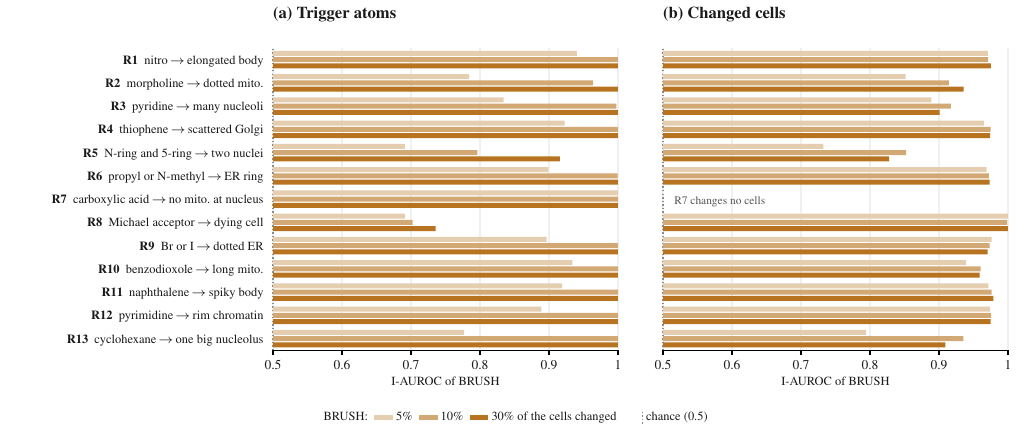}
  \caption{\textbf{The more cells a rule changes, the better BRUSH finds its trigger atoms.} I-AUROC of BRUSH per rule, for the test molecules (wells) with only this rule, (a)~for the trigger atoms and (b)~for the changed cells, when a rule changes 5\%, 10\% or 30\% of the cells (pale to full color). Dotted: chance.}
  \label{fig:ch2_perrule_worlds}
\end{figure*}
\begin{figure*}[t]
  \centering
  \includegraphics[width=0.9\textwidth]{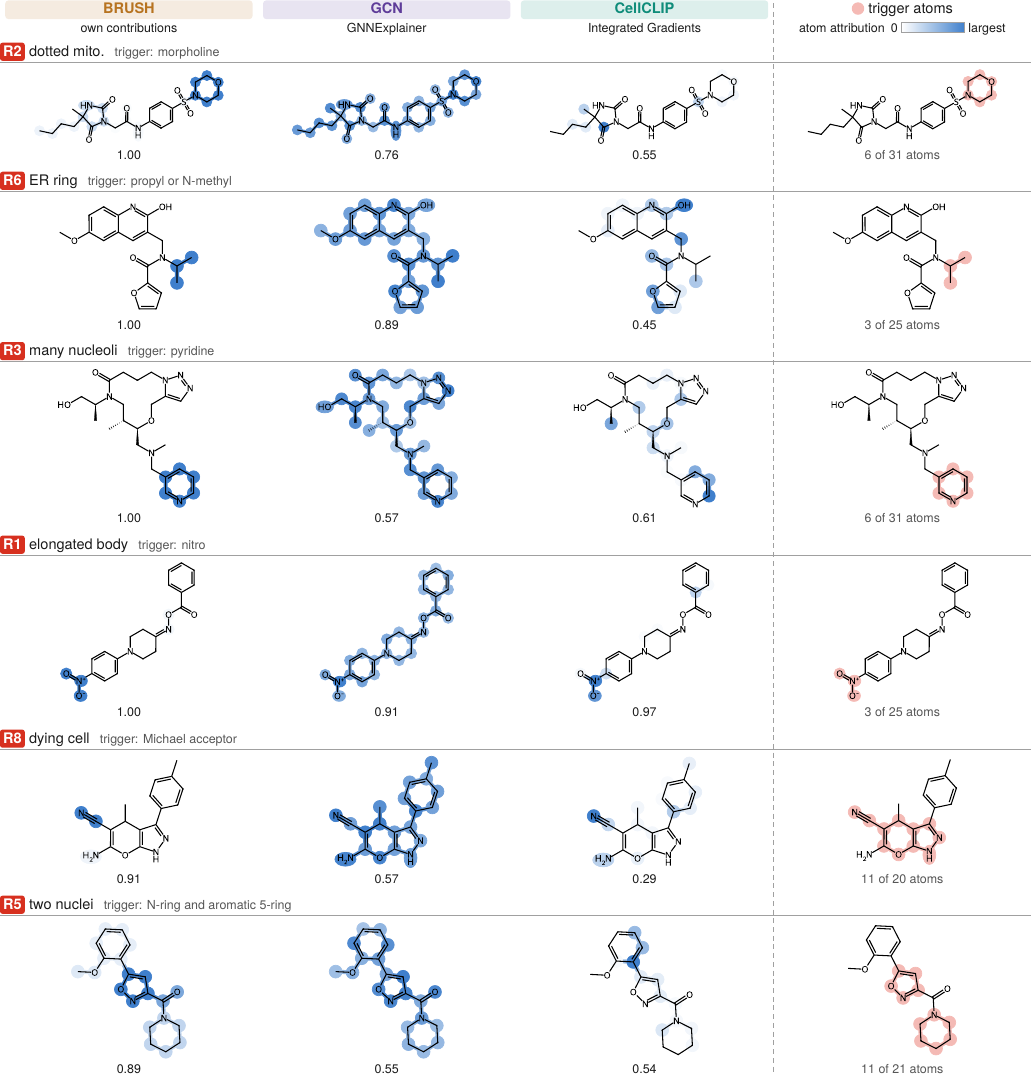}
  \caption{\textbf{BRUSH finds the trigger atoms, while the post-hoc explainers mostly miss them.} Atom attributions of the three models (white to blue) and the trigger atoms (right), for a typical test molecule of one rule per stain and of R5. Number: the molecule's atom I-AUROC.}
  \label{fig:ch2_models_atoms}
\end{figure*}

\paragraph{Share of changed cells.} The share of changed cells sets the difficulty of a world: at 5\%, only three cells of a well carry the signal. Retrieval improves with this share for all models, with BRUSH and GCN on par and CellCLIP behind (\cref{tab:ch2_doses}). The atom attributions separate the models. BRUSH finds the trigger atoms in every world, with an I-AUROC of 0.97 in the 10\% world against 0.64 for the best post-hoc explainer. On cells, BRUSH and GCN are on par, as they share the morphology branch.

\paragraph{Per rule.} An average can hide differences between rules, so \cref{fig:ch2_perrule,fig:ch2_perrule_worlds} split the results by rule. From a molecule, BRUSH retrieves almost every rule perfectly. The attributions find the trigger of every rule: even for R5 and R8, whose triggers span several fragments, the top atom is a trigger atom for most molecules. More changed cells make the atom attributions sharper, while the cell attributions change much less. Many unchanged cells that BRUSH ranks high show the rule's look by nature (\cref{sec:app_funnycells_cells}), so BRUSH points to the look, whether a rule planted it or not.

\paragraph{Atom attributions.} \Cref{fig:ch2_models_atoms} shows why BRUSH finds the trigger and the post-hoc explainers do not. BRUSH attributes the score to its own fragments, so its top atom is a trigger atom for 99\% of the single-rule test molecules, against about half for GNNExplainer and Integrated Gradients. Its attributions are also stable across seeds, while those of Integrated Gradients are not.

\subsection{Rule logic}
\label{sec:app_funnycells_logic}
\begin{figure*}[t]
  \centering
  \includegraphics[width=\textwidth]{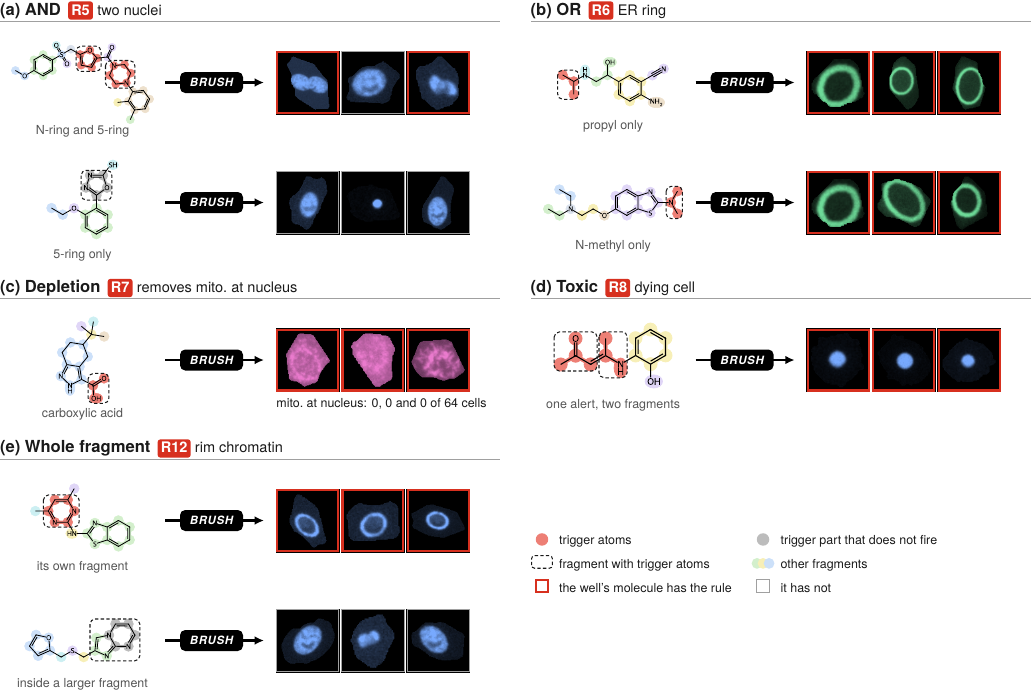}
  \caption{\textbf{BRUSH follows the logic of the rules.} For a test molecule of each case of \cref{fig:ch1_logic}, the three wells that BRUSH ranks first, each shown by its cell with the largest contribution. Top of (a): the R5 molecule that BRUSH matches best. Red frame: the well's molecule has the rule. Seed 2.}
  \label{fig:ch2_logic}
\end{figure*}

\begin{table}[!tb]
\centering
\scriptsize
\caption{\textbf{BRUSH follows the logic of the rules.} Share of the rule's test wells in the top 10\% of BRUSH's ranking, for the test molecules of each case of \cref{fig:ch1_logic} (\%, mean\,$\pm$\,s.d.\ over three seeds, chance 10\%).}
\label{tab:ch2_logic}
\setlength{\tabcolsep}{4pt}
\renewcommand{\arraystretch}{0.95}
\begin{tabular}{@{}lc@{}}
\toprule
Test molecules & Rule's wells in the top 10\% \\
\midrule
\multicolumn{2}{@{}l}{\textit{AND (R5)}} \\
both groups & 48.7\std{3.6} \\
only the saturated N-ring & 17.3\std{0.3} \\
only the aromatic 5-ring & 13.4\std{0.2} \\
\midrule
\multicolumn{2}{@{}l}{\textit{OR (R6)}} \\
only the propyl chain & 77.7\std{1.1} \\
only the N-methylamine & 76.9\std{0.5} \\
both groups & 81.2\std{1.8} \\
\midrule
\textit{Depletion (R7):} carboxylic acid & 100.0\std{0.0} \\
\textit{Toxicity (R8):} alert across two fragments & 99.0\std{1.1} \\
\midrule
\multicolumn{2}{@{}l}{\textit{Whole fragment: own fragment / inside a larger one}} \\
R9, bromine or iodine & 84.5 / -- \\
R10, benzodioxole & 86.4 / 5.3 \\
R11, naphthalene & 93.6 / 4.8 \\
R12, pyrimidine & 93.2 / 3.5 \\
R13, cyclohexane & 92.0 / 4.4 \\
\bottomrule
\end{tabular}
\end{table}

Four rules follow their own logic: an AND, an OR, a depletion and a toxic alert that spans fragments (\cref{fig:ch1_logic}). They test whether BRUSH learns the logic of a rule rather than a fragment, and \cref{tab:ch2_logic,fig:ch2_logic} show that it does. Either group of the OR rule retrieves the R6 wells on its own,
the acids of R7 retrieve wells in which a look is missing, and the R8 alert works across fragments. All other rules fire only on a whole fragment, and BRUSH reads molecules in the same way: a trigger inside a larger fragment brings no more rule wells than chance. BRUSH also follows the logic of R5: one group alone stays near chance, while both groups together bring about half of the R5 wells into the top 10\%, five times more than chance.

\begin{figure*}[t]
  \centering
  \includegraphics[width=\textwidth]{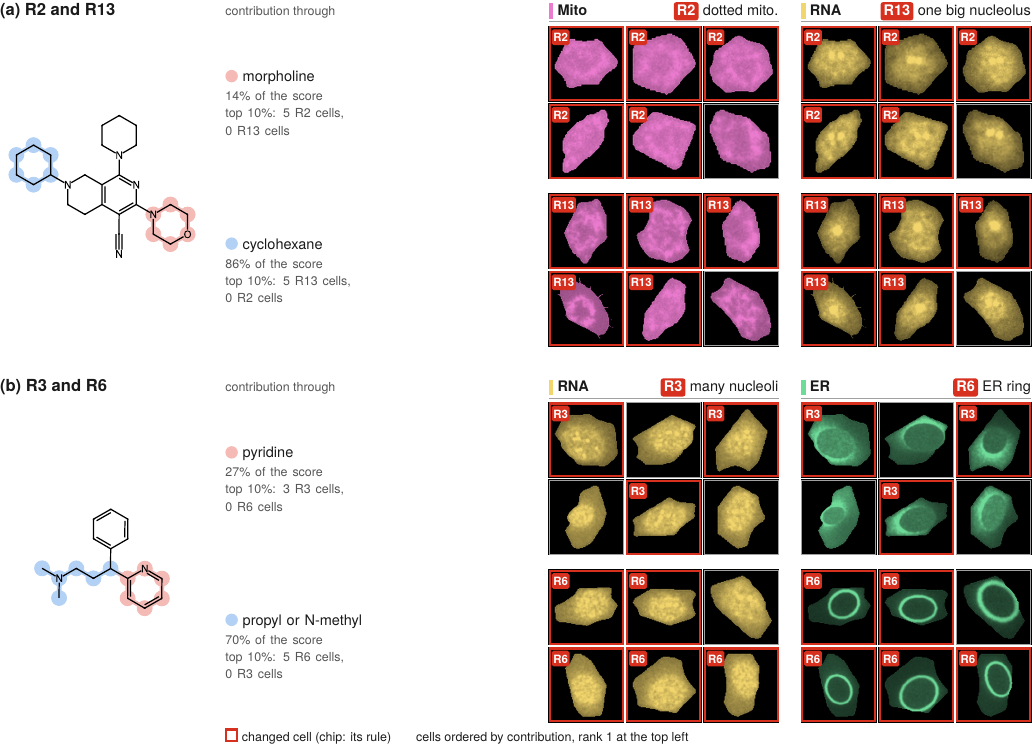}
  \caption{\textbf{BRUSH keeps the two rules of a molecule apart.} For two random test wells whose molecule has two rules, the top 10\% of the cells by the contribution that flows through each trigger, shown in the stains of both rules, so each look appears only on the diagonal. Red frame: the cell was changed by the rule in its chip.}
  \label{fig:ch2_tworule}
  % \vspace{}
\end{figure*}

\subsection{Molecules with several rules}
\label{sec:app_funnycells_multirule}
\begin{figure}[t]
  \centering
  \includegraphics[width=\columnwidth]{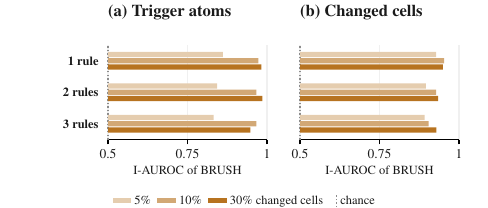}
  \caption{\textbf{The attributions of BRUSH stay high for molecules with several rules.} I-AUROC of BRUSH, for the test molecules (wells) with one, two or three rules, (a)~for the trigger atoms and (b)~for the changed cells, when a rule changes 5\%, 10\% or 30\% of the cells (pale to full color). Dotted: chance.}
  \label{fig:ch2_multirule}
  
\end{figure}

\begin{table}[t]
\centering
\caption{\textbf{BRUSH finds the trigger atoms in all three worlds.} FunnyCells test set when a rule changes 5\%, 10\% or 30\% of a well's cells, mean\,$\pm$\,s.d.\ over three seeds. R@10 (\%) counts a match as correct if it has the same rules. \textbf{Bold}: best in each world.}
\label{tab:ch2_doses}
\setlength{\tabcolsep}{4pt}
\resizebox{\columnwidth}{!}{%
\begin{tabular}{@{}lcccc@{}}
\toprule
& \multicolumn{2}{c}{R@10\,$\uparrow$} & \multicolumn{2}{c}{I-AUROC\,$\uparrow$} \\
\arrayrulecolor{beige}\cmidrule(lr){2-3}\cmidrule(l){4-5}\arrayrulecolor{black}
Method & Mol.\,$\to$\,Well & Well\,$\to$\,Mol. & Atoms & Cells \\
\midrule
Chance & 25.6 & 25.6 & 0.50 & 0.50 \\
\midrule
\multicolumn{5}{@{}l}{\textit{5\% changed cells}} \\
GCN + GNNExplainer & 77.7\std{1.0} & \textbf{47.0}\std{1.5} & 0.60\std{0.01} & 0.91\std{0.00} \\
CellCLIP + IG & 48.7\std{6.0} & 35.9\std{0.9} & 0.51\std{0.02} & 0.61\std{0.04} \\
\oursrule
\ours \oursname & \textbf{79.8}\std{1.9} & 45.5\std{1.6} & \textbf{0.86}\std{0.02} & \textbf{0.92}\std{0.01} \\
\midrule
\multicolumn{5}{@{}l}{\textit{10\% changed cells}} \\
GCN + GNNExplainer & \textbf{97.5}\std{0.2} & \textbf{82.4}\std{0.3} & 0.64\std{0.01} & \textbf{0.95}\std{0.00} \\
CellCLIP + IG & 75.1\std{5.3} & 55.9\std{1.9} & 0.61\std{0.01} & 0.74\std{0.04} \\
\oursrule
\ours \oursname & 97.3\std{0.0} & 80.1\std{0.6} & \textbf{0.97}\std{0.00} & \textbf{0.95}\std{0.00} \\
\midrule
\multicolumn{5}{@{}l}{\textit{30\% changed cells}} \\
GCN + GNNExplainer & \textbf{98.8}\std{0.2} & 99.9\std{0.0} & 0.71\std{0.01} & \textbf{0.93}\std{0.00} \\
CellCLIP + IG & 95.5\std{0.1} & 97.6\std{1.0} & 0.86\std{0.02} & 0.85\std{0.01} \\
\oursrule
\ours \oursname & \textbf{98.8}\std{0.1} & \textbf{100.0}\std{0.0} & \textbf{0.98}\std{0.00} & \textbf{0.93}\std{0.00} \\
\bottomrule
\end{tabular}}
% \vspace{}
\end{table}
Molecules with several rules test two things: whether the contributions of separate triggers add up, and whether BRUSH can tell which trigger explains which cells. In the test set, 181 molecules trigger two or three rules (\cref{fig:ch1_stats}), and each rule changes its own cells (\cref{fig:ch1_tworule}).
\paragraph{Retrieval and attribution.} A match must have the same set of rules, so chance drops from 31.0\% for one rule to 2.3\% for two rules and 0.6\% for three. Their mean, weighted by the number of queries (785, 169 and 12), is the 25.6\% chance of \cref{tab:funnycells,tab:ch2_doses}. BRUSH still finds a well with the same rules among the first ten for about 90\% of these molecules, as does GCN, while CellCLIP drops to about half. The attributions hold up as well: the atom I-AUROC of BRUSH stays at the level of single-rule molecules, and the cell I-AUROC stays high (\cref{fig:ch2_multirule}).

\paragraph{Which trigger explains which cells.} Fragment contributions decompose further over cells, so every trigger has its own cell attributions (\cref{fig:ch2_tworule}). The contribution of a trigger picks the changed cells of its own rule over those of the other rules (I-AUROC of 0.96) and over the unchanged cells. The baselines explain only the whole score, so they cannot separate the triggers.

\subsection{Faithfulness}
\label{sec:app_funnycells_faithfulness}
\begin{figure*}[t]
  \centering
  \includegraphics[width=\textwidth]{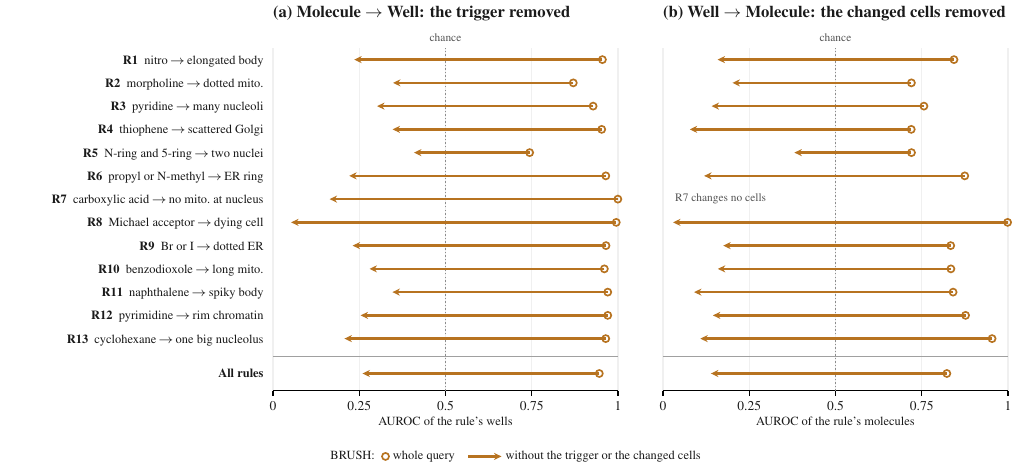}
  \caption{\textbf{Removing the planted cause turns a query away from its rule.} AUROC of BRUSH per rule between the items with the query's rule and the items without a rule, before (circle) and after (arrow head) the intervention: (a)~a molecule without its trigger, (b)~a well without its changed cells. Below 0.5, the edited query prefers the items without a rule. Dotted: chance.}
  \label{fig:ch2_iv_arrows}
\end{figure*}
\begin{figure*}[t]
  \centering
  \includegraphics[width=\textwidth]{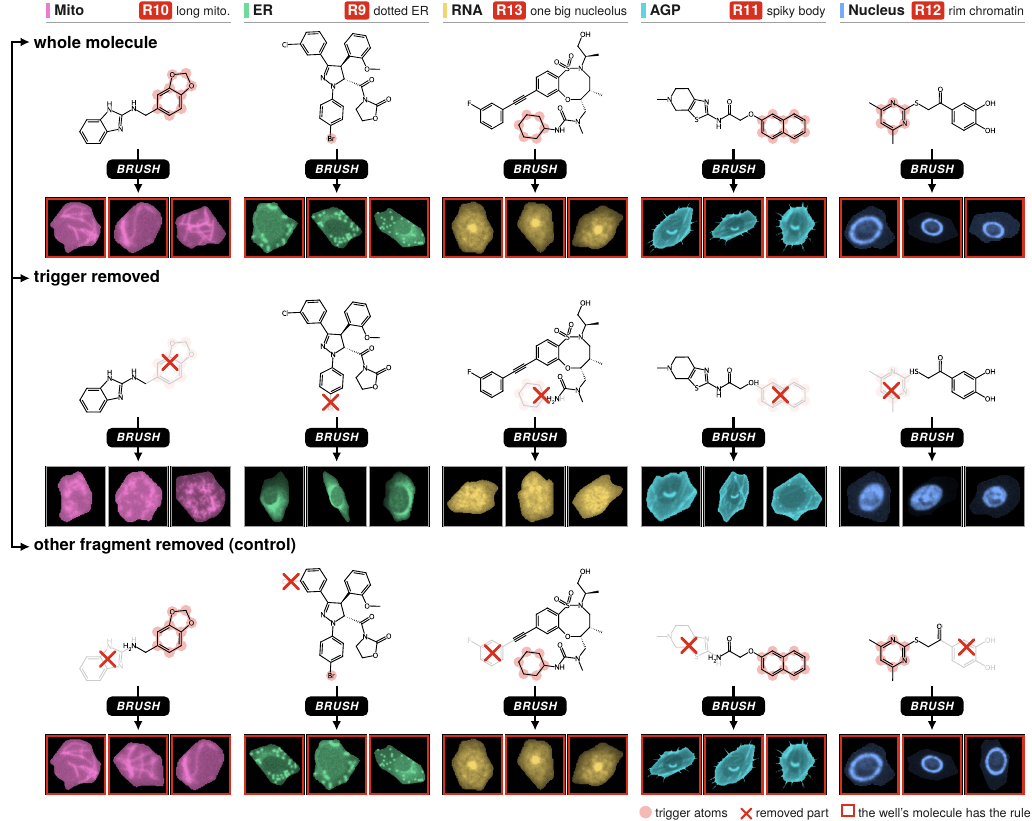}
  \caption{\textbf{Removing the trigger removes the match, but removing another fragment does not.} For one test molecule per stain, the three wells that BRUSH ranks first for the whole molecule, without its trigger and without another fragment of similar size. Red cross: the removed part. Red frame: the well's molecule has the rule.}
  \label{fig:ch2_iv_molecule}
\end{figure*}
\begin{figure*}[t]
  \centering
  \includegraphics[width=\textwidth]{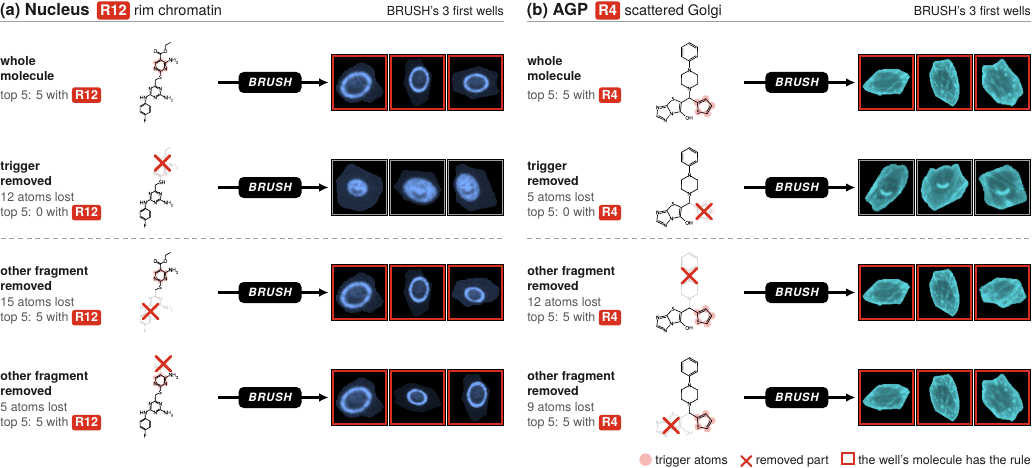}
  \caption{\textbf{Large fragments can be removed without losing the match, but the trigger cannot.} For two test molecules, the three wells that BRUSH ranks first for the whole molecule, without its trigger and without two other fragments. Each row gives the heavy atoms removed and how many of the first five wells have the rule. Red cross: the removed part. Red frame: the well's molecule has the rule.}
  \label{fig:ch2_iv_anyfrag}
\end{figure*}
\begin{figure*}[t]
  \centering
  \begin{minipage}[t]{\columnwidth}
    \centering
    \includegraphics[width=\columnwidth]{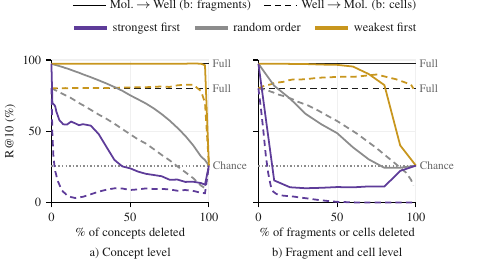}
    \caption{\textbf{Deleting the strongest parts first breaks retrieval, but deleting the weakest parts first does not.} R@10 of BRUSH while (a)~concepts or (b)~fragments of the molecule and cells of the well are deleted from the query in the order of their contribution, as in \cref{fig:faithfulness}. Full: nothing deleted.}
    \label{fig:ch2_del_concfrag}
  \end{minipage}\hfill
  \begin{minipage}[t]{\columnwidth}
    \centering
    \includegraphics[width=\columnwidth]{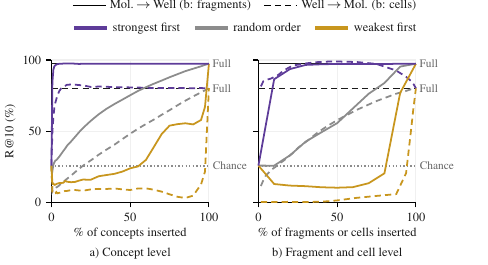}
    \caption{\textbf{A few strong concepts, fragments or cells are enough to retrieve the right match.} R@10 of BRUSH
      while (a)~concepts or (b)~fragments of the molecule and cells of the well are inserted into an empty query in
      the orders of \cref{fig:ch2_del_concfrag}. Full: everything inserted.}
    \label{fig:ch2_ins_concfrag}
  \end{minipage}
\end{figure*}

An explanation is faithful if removing what it points to changes the prediction. FunnyCells lets us remove both the
true causes and the parts that a model points to.

\textbf{Interventions.} We remove the planted cause from a query, that is, the trigger atoms of a molecule or the changed cells of a well, and repeat retrieval against the unchanged gallery (\cref{fig:ch2_iv_arrows}). We then measure whether the query still prefers items with its rule over items without any rule (AUROC, where 0.5 means no preference). As the edited query has no rule left, a model that relies on the cause should fall below 0.5. This is what happens for BRUSH: without their trigger, the molecules of every rule turn away from it (AUROC from 0.95 to 0.26), while removing
another fragment, even a large one, leaves the match intact (\cref{fig:ch2_iv_molecule,fig:ch2_iv_anyfrag}). Wells behave the same: removing the changed cells turns them away from their rule, while removing as many random cells does not.

\textbf{Other worlds and models.} The interventions behave the same in the other two worlds and for GCN. CellCLIP, in contrast, also loses part of its match when other fragments are removed, so its matches rely on more than the trigger.

\textbf{Deletion and insertion.} The score of BRUSH is a sum of concept, fragment and cell terms, so we can also delete the parts of a query in the order of their contribution \cref{fig:faithfulness}). Deleting the strongest parts first breaks retrieval quickly: removing only the strongest of the 160 concepts drops R@10 from 97\% to 70\% (\cref{fig:ch2_del_concfrag}). Deleting the weakest parts first barely changes it. Conversely, a few strong concepts, fragments or cells alone are enough to retrieve the right match (\cref{fig:ch2_ins_concfrag}).

\textbf{Sanity check.} With cascading randomization~\cite{adebayo2018sanity}, we replace the trained layers of BRUSH with random ones from the top down. Already the first step brings retrieval and both I-AUROCs close to chance, and the attributions no longer agree with the trained ones. The attributions of BRUSH therefore depend on what it learned.

\subsection{Concepts}
\label{sec:app_funnycells_concepts}
\begin{figure*}[p]
  \centering
  \includegraphics[width=\textwidth]{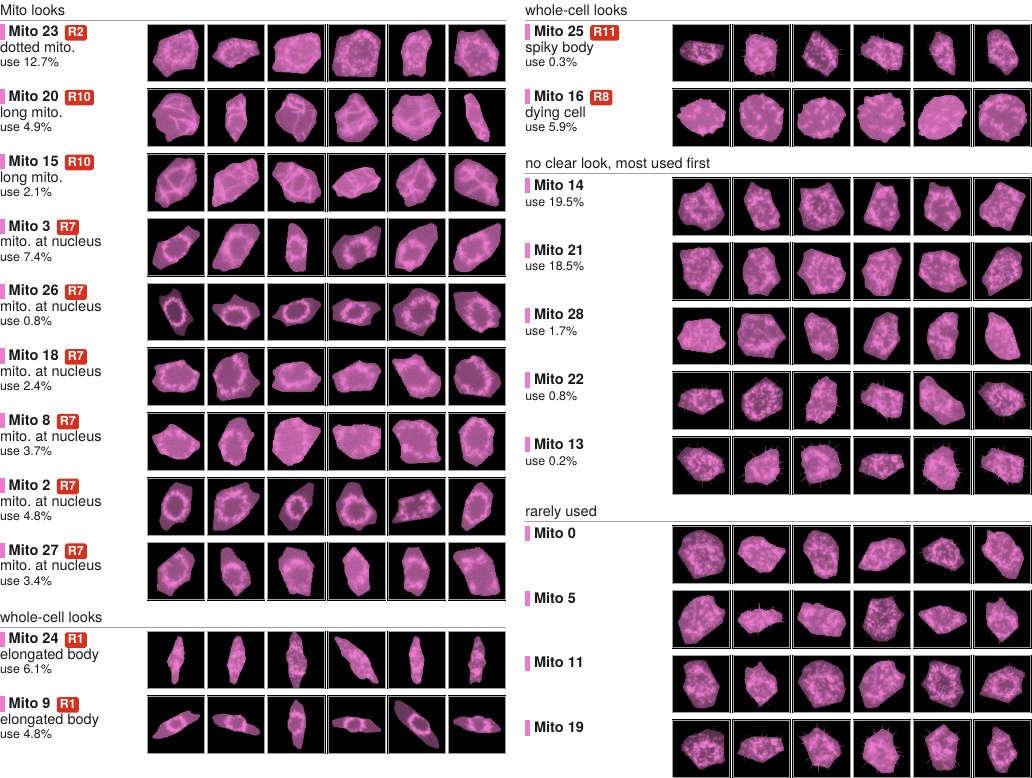}
  \caption{\textbf{BRUSH learns a concept for every planted Mito look.} The Mito concepts of BRUSH, grouped into concepts named after a look of this stain, after a whole-cell look, without a clear look (most used first) and four rarely used ones. Per concept: the rule and the look it stands for, its use (the share of test cells whose strongest Mito concept it is) and its six strongest test cells. R7 removes the look ``mito.\ at nucleus''.}
  \label{fig:ch2_atlas_mito}
\end{figure*}
\begin{figure*}[p]
  \centering
  \includegraphics[width=\textwidth]{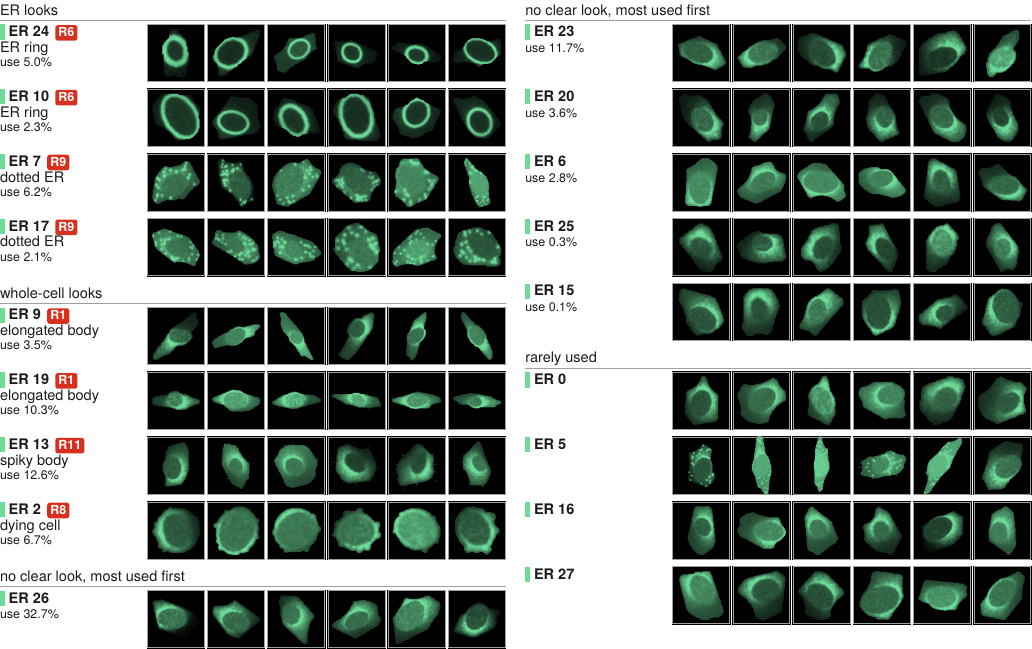}
  \caption{\textbf{BRUSH learns a concept for every planted ER look.} The ER concepts of BRUSH, grouped into concepts named after a look of this stain, after a whole-cell look, without a clear look (most used first) and four rarely used ones. Per concept: the rule and the look it stands for, its use (the share of test cells whose strongest ER concept it is) and its six strongest test cells.}
  \label{fig:ch2_atlas_er}
\end{figure*}
\begin{figure*}[p]
  \centering
  \includegraphics[width=\textwidth]{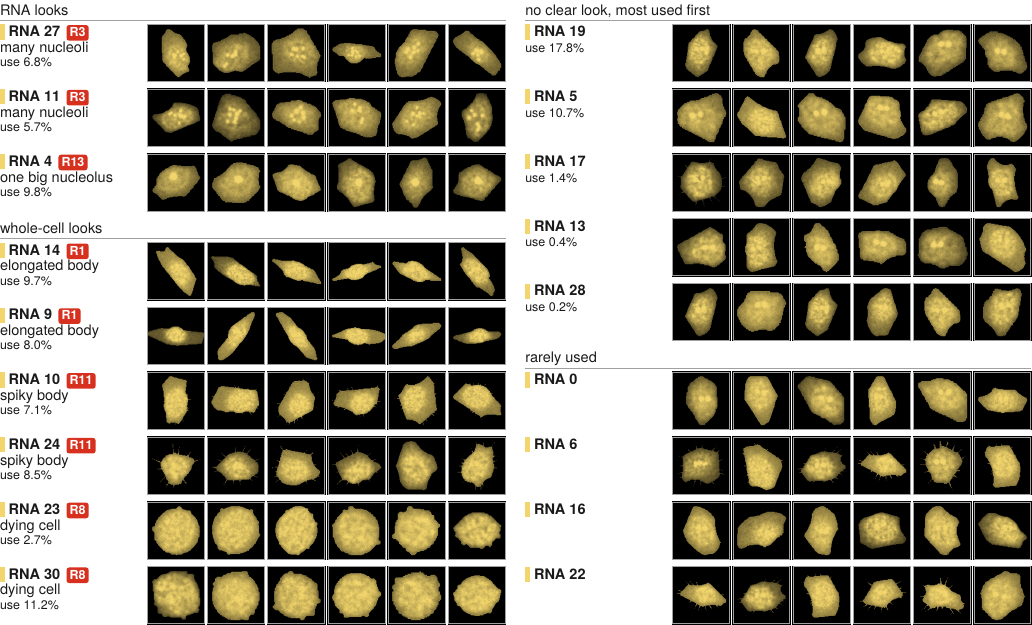}
  \caption{\textbf{BRUSH learns a concept for every planted RNA look.} The RNA concepts of BRUSH, grouped into concepts named after a look of this stain, after a whole-cell look, without a clear look (most used first) and four rarely used ones. Per concept: the rule and the look it stands for, its use (the share of test cells whose strongest RNA concept it is) and its six strongest test cells.}
  \label{fig:ch2_atlas_rna}
\end{figure*}
\begin{figure*}[p]
  \centering
  \includegraphics[width=\textwidth]{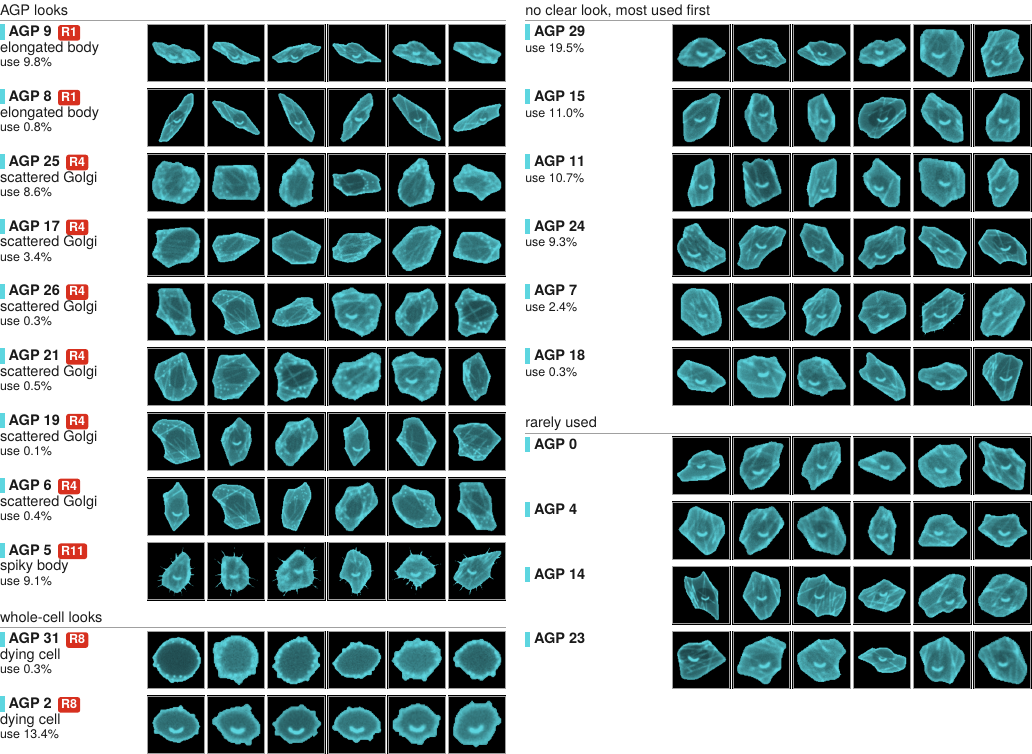}
  \caption{\textbf{BRUSH learns a concept for every planted AGP look.} The AGP concepts of BRUSH, grouped into concepts named after a look of this stain, after a whole-cell look, without a clear look (most used first) and four rarely used ones. Per concept: the rule and the look it stands for, its use (the share of test cells whose strongest AGP concept it is) and its six strongest test cells.}
  \label{fig:ch2_atlas_agp}
\end{figure*}
\begin{figure*}[p]
  \centering
  \includegraphics[width=\textwidth]{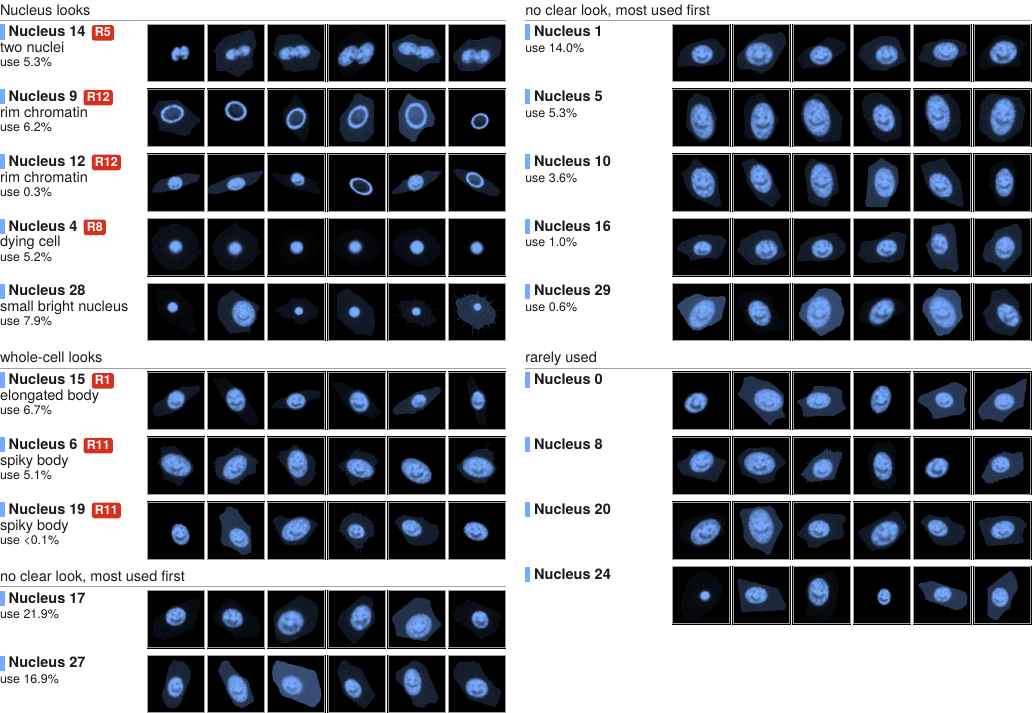}
  \caption{\textbf{BRUSH learns a concept for every planted Nucleus look.} The Nucleus concepts of BRUSH, grouped into concepts named after a look of this stain, after a whole-cell look, without a clear look (most used first) and four rarely used ones. Per concept: the rule and the look it stands for, its use (the share of test cells whose strongest Nucleus concept it is) and its six strongest test cells.}
  \label{fig:ch2_atlas_dna}
\end{figure*}

A planted look is only useful for the explanation if BRUSH has a concept for it. It learns 32 concepts per stain, including one for every planted look: in every seed, the best concept of the look's stain separates the cells with the look from all other cells (AUROC of at least 0.91). \Cref{fig:ch2_atlas_mito,fig:ch2_atlas_er,fig:ch2_atlas_rna,fig:ch2_atlas_agp,fig:ch2_atlas_dna} show the concepts of each stain with the cells they match best. Some natural looks, such as a small bright nucleus, get concepts of their own.

\section{Ablations}
\label{sec:app_ablations}
We evaluate BRUSH ablations on bidirectional retrieval in the Bray screen. Every row is trained with three seeds, with the same settings as in the main BRUSH model. 
\begin{table}[t]
\centering
\caption{\textbf{Ablation of image encoders.} Recall@$k$ in \% on the Bray for Cross-modal retrieval, mean\,$\pm$\,s.d.\ over three seeds, for three sizes of the frozen DINOv2 backbone. \textbf{Bold}: best.}
\label{tab:ablation_backbone_image}
\resizebox{\columnwidth}{!}{%
\begin{tabular}{@{}lccc@{}}
\toprule
Image encoder & R@1 & R@5 & R@10 \\
% \midrule
% CellCLIP & 1.18\std{0.20} & 4.49\std{0.06} & 7.37\std{0.20} \\
\midrule
\multicolumn{4}{@{}l}{\textit{Molecule\,$\to$\,Well (\%) $\uparrow$}} \\
DINOv2-small & $1.10 \pm 0.23$ & $4.87 \pm 0.13$ & $7.40 \pm 0.10$ \\
DINOv2-base & $1.34 \pm 0.14$ & $4.88 \pm 0.35$ & $7.89 \pm 0.17$ \\
DINOv2-giant & $\mathbf{1.64 \pm 0.18}$ & $\mathbf{5.23 \pm 0.18}$ & $\mathbf{7.94 \pm 0.17}$ \\
\midrule
\multicolumn{4}{@{}l}{\textit{Well\,$\to$\,Molecule (\%) $\uparrow$}} \\
% \midrule
% CellCLIP & 1.25\std{0.10} & 4.82\std{0.10} & 7.39\std{0.23} \\
\midrule
DINOv2-small & $1.48 \pm 0.22$ & $4.99 \pm 0.29$ & $7.58 \pm 0.23$ \\
DINOv2-base & $\mathbf{1.65 \pm 0.08}$ & $5.17 \pm 0.31$ & $7.92 \pm 0.34$ \\
DINOv2-giant & $\mathbf{1.65 \pm 0.25}$ & $\mathbf{5.67 \pm 0.29}$ & $\mathbf{8.22 \pm 0.05}$ \\
\bottomrule
\end{tabular}%
}
\end{table}

\subsection{Effect of different image encoders}
We compare the small, base, and giant variants of the frozen DINOv2 image encoder on the Bray screen (\cref{tab:ablation_backbone_image}). The giant encoder achieves the highest mean recall in five of the six comparisons and ties with the base encoder in the sixth. The small encoder consistently yields the lowest mean recall. The base encoder thus offers a smaller alternative that stays within 0.50 percentage points of the giant encoder across both retrieval directions.

\subsection{Effect of different molecule encoders}
\begin{table}[t]
\centering
\caption{\textbf{Ablation of molecule encoders.} Recall@$k$ in \% on the Bray for Cross-modal retrieval, mean\,$\pm$\,s.d.\ over three seeds. \textbf{Bold}: best.}
\label{tab:ablation_backbone_molecule}
\small % or \footnotesize
\setlength{\tabcolsep}{6pt}
\resizebox{\columnwidth}{!}{%
\begin{tabular}{@{}lccc@{}}
\toprule
Molecule encoder & R@1 & R@5 & R@10 \\
\midrule
\multicolumn{4}{@{}l}{\textit{Molecule\,$\to$\,Well (\%) $\uparrow$}} \\
GCN & $1.72 \pm 0.12$ & $4.98 \pm 0.07$ & $7.69 \pm 0.03$ \\
Fingerprint MLP & $\mathbf{1.73 \pm 0.12}$ & $4.73 \pm 0.43$ & $6.79 \pm 0.35$ \\
BERT & $1.34 \pm 0.20$ & $4.82 \pm 0.31$ & $7.39 \pm 0.55$ \\
SEAL (BRUSH) & $1.64 \pm 0.18$ & $\mathbf{5.23 \pm 0.18}$ & $\mathbf{7.94 \pm 0.17}$ \\
\midrule
\multicolumn{4}{@{}l}{\textit{Well\,$\to$\,Molecule (\%) $\uparrow$}} \\
GCN & $\mathbf{1.80 \pm 0.31}$ & $5.48 \pm 0.25$ & $7.97 \pm 0.34$ \\
Fingerprint MLP & $1.67 \pm 0.07$ & $4.65 \pm 0.40$ & $6.98 \pm 0.41$ \\
BERT & $1.51 \pm 0.08$ & $4.82 \pm 0.13$ & $7.55 \pm 0.03$ \\
SEAL (BRUSH) & $1.65 \pm 0.25$ & $\mathbf{5.67 \pm 0.29}$ & $\mathbf{8.22 \pm 0.05}$ \\
\bottomrule
\end{tabular}
}
\end{table}
We replace SEAL by a GCN~\cite{kipf2016semi}, a fingerprint MLP on ECFP4~\cite{rogers2010extended} and BERT~\cite{devlin2019bert}, the text encoder of CellCLIP (\cref{tab:ablation_backbone_molecule}). The GCN is on par with SEAL, which is expected, as both are message-passing graph neural networks. BERT, which reads the SMILES string and has many more parameters, is worse. The fingerprint MLP, motivated by CLOOME~\cite{sanchez2023cloome}, also underperforms in R@5 and R@10. SEAL therefore gives strong results and, in addition, explanations through its interpretable design.

\subsection{Effect of different loss functions.}
We compare four choices of contrastive loss (\cref{tab:ablation_loss}): SigLIP~\cite{zhai2023sigmoid}, CWCL as used in CellCLIP~\cite{lu2026cellclip}, S2L~\cite{fradkin2024molecules}, and InfoNCE~\cite{oord2018representation}. Among these four losses, InfoNCE achieves the highest mean recall on five of the six metrics. SigLIP leads on molecule-to-well R@10 ($8.19\%$ versus $7.94\%$ for InfoNCE).

With InfoNCE fixed, we evaluate BRUSH with and without the Barlow Twins term. The Barlow Twins term encourages correlation between corresponding well and molecule concepts. Adding it improves retrieval recall on average.
\begin{table}[t]
\centering
\caption{\textbf{Ablation of the contrastive loss.} Recall@$k$ in \% on the Bray for Cross-modal retrieval, mean\,$\pm$\,s.d.\ over three seeds. InfoNCE is the loss of BRUSH. \textbf{Bold}: best.}
\label{tab:ablation_loss}
\scriptsize
\setlength{\tabcolsep}{6pt}
\resizebox{\columnwidth}{!}{%
\begin{tabular}{@{}lccc@{}}
\toprule
Loss & R@1 & R@5 & R@10 \\
\midrule
\multicolumn{4}{@{}l}{\textit{Molecule\,$\to$\,Well  (\%) $\uparrow$}} \\
SigLIP & $1.35 \pm 0.07$ & $5.10 \pm 0.17$ & $\mathbf{8.19 \pm 0.36}$ \\
CWCL & $1.39 \pm 0.05$ & $4.74 \pm 0.07$ & $7.77 \pm 0.21$ \\
S2L & $0.44 \pm 0.12$ & $1.76 \pm 0.14$ & $3.32 \pm 0.19$ \\
InfoNCE & $\mathbf{1.64 \pm 0.18}$ & $\mathbf{5.23 \pm 0.18}$ & $7.94 \pm 0.17$ \\
InfoNCE w/o $\mathcal L_{\mathrm{BT}}$ & $1.37 \pm 0.13$ & $5.07 \pm 0.34$ & $7.94 \pm 0.22$ \\
\midrule
\multicolumn{4}{@{}l}{\textit{Well\,$\to$\,Molecule  (\%) $\uparrow$}} \\
SigLIP & $1.45 \pm 0.20$ & $4.99 \pm 0.38$ & $7.77 \pm 0.38$ \\
CWCL & $1.45 \pm 0.05$ & $4.95 \pm 0.19$ & $7.58 \pm 0.28$ \\
S2L & $0.35 \pm 0.07$ & $2.17 \pm 0.16$ & $3.88 \pm 0.13$ \\
InfoNCE & $1.65 \pm 0.25$ & $\mathbf{5.67 \pm 0.29}$ & $\mathbf{8.22 \pm 0.05}$ \\
InfoNCE w/o $\mathcal L_{\mathrm{BT}}$ & $\mathbf{1.69 \pm 0.22}$ & $5.23 \pm 0.22$ & $7.86 \pm 0.42$ \\
\bottomrule
\end{tabular}%
}
\end{table}

\begin{table}[t]
\centering
\caption{\textbf{Ablation of the morphology branch.} Recall@$k$ in \% on the Bray for Cross-modal retrieval, mean\,$\pm$\,s.d.\ over three seeds. \emph{No concepts} is a version of BRUSH without concepts. \emph{Fixed prototypes} keeps the prototypes at their initialization, and the next row also fixes $\tau_c$ and $\mathbf b^c$. \emph{No centering} skips the centering of the cell features. \textbf{Bold}: best among the variants with concepts.}
\label{tab:ablation_morphology}
\scriptsize
\setlength{\tabcolsep}{4pt}
\resizebox{\columnwidth}{!}{%
\begin{tabular}{@{}lccc@{}}
\toprule
Morphology branch & R@1 & R@5 & R@10 \\
\midrule
\multicolumn{4}{@{}l}{\textit{Molecule\,$\to$\,Well (\%) $\uparrow$}} \\
\midrule
No concepts & $1.47 \pm 0.05$ & $5.47 \pm 0.35$ & $8.59 \pm 0.38$ \\
\midrule
Fixed prototypes & $0.76 \pm 0.19$ & $2.85 \pm 0.14$ & $4.62 \pm 0.31$ \\
\quad + fixed $\tau_c$ and $\mathbf b^c$ & $0.68 \pm 0.14$ & $2.74 \pm 0.14$ & $4.57 \pm 0.14$ \\
No centering & $1.42 \pm 0.08$ & $5.07 \pm 0.20$ & $\mathbf{8.00 \pm 0.20}$ \\
BRUSH & $\mathbf{1.64 \pm 0.18}$ & $\mathbf{5.23 \pm 0.18}$ & $7.94 \pm 0.17$ \\
\midrule
\multicolumn{4}{@{}l}{\textit{Well\,$\to$\,Molecule (\%) $\uparrow$}} \\
\midrule
No concepts & $1.92 \pm 0.07$ & $5.92 \pm 0.38$ & $9.04 \pm 0.03$ \\
\midrule
Fixed prototypes & $0.66 \pm 0.17$ & $2.52 \pm 0.15$ & $4.76 \pm 0.27$ \\
\quad + fixed $\tau_c$ and $\mathbf b^c$ & $0.77 \pm 0.07$ & $2.68 \pm 0.18$ & $4.87 \pm 0.38$ \\
No centering & $\mathbf{1.70 \pm 0.14}$ & $5.45 \pm 0.15$ & $7.99 \pm 0.25$ \\
BRUSH & $1.65 \pm 0.25$ & $\mathbf{5.67 \pm 0.29}$ & $\mathbf{8.22 \pm 0.05}$ \\
\bottomrule
\end{tabular}%
}
\end{table}

\begin{table}[t]
\centering
\caption{\textbf{Ablation of the number of cells per well at inference.} Recall@$k$ (\%) on the Bray dataset, averaged over both retrieval directions and reported as mean $\pm$ s.d. over three seeds. ``All'' uses every
segmented cell in each well. Best results are in bold.}
\label{tab:ablation_cells}
\resizebox{\columnwidth}{!}{%
\begin{tabular}{@{}lccc@{}}
\toprule
Cells per well & R@1 & R@5 & R@10 \\
\midrule
\multicolumn{4}{@{}l}{\textit{Averaged over both directions (\%) $\uparrow$}} \\
8 & $0.44 \pm 0.03$ & $2.03 \pm 0.11$ & $3.64 \pm 0.29$ \\
16 & $0.72 \pm 0.06$ & $3.04 \pm 0.05$ & $4.99 \pm 0.08$ \\
32 & $0.98 \pm 0.05$ & $3.72 \pm 0.11$ & $6.15 \pm 0.11$ \\
64 & $1.26 \pm 0.08$ & $4.60 \pm 0.22$ & $7.33 \pm 0.23$ \\
128 & $1.43 \pm 0.09$ & $4.90 \pm 0.03$ & $7.62 \pm 0.08$ \\
256 & $1.65 \pm 0.19$ & $5.45 \pm 0.12$ & $8.08 \pm 0.08$ \\
All & $\mathbf{1.73 \pm 0.21}$ & $\mathbf{5.79 \pm 0.02}$ & $\mathbf{8.51 \pm 0.24}$ \\
\bottomrule
\end{tabular}%
}
\end{table}

\subsection{Morphology branch.}
We ran several experiments on the need for the concepts, for learning them, and for centering the cell features (\cref{tab:ablation_morphology}). First, we remove the concepts and map the averaged DINOv2 features to the shared representation. This baseline without interpretability retrieves better, which is the expected trade-off, but the difference is moderate. Second, we do not train the prototypes at all, and the results are much worse. Fixing the temperatures $\tau_c$ and the reference $\mathbf b^c$ in addition gives the same low results. Third, we train BRUSH without centering. BRUSH with centering is better on four of the six metrics, the two are on par, and its prototypes are more distinct: two prototypes of the same channel have a mean squared cosine similarity of 0.04, against 0.26 without centering.

\subsection{Cells per well.}
\Cref{tab:ablation_cells} changes the number of cells per well at inference. More cells give better retrieval at every step, up to all segmented cells. Capping each well at 256 cells reduces memory use at a modest cost in recall.

\section{Qualitative results}
\label{sec:app_quali}
\begin{figure*}[t]
  \centering
  \includegraphics[width=\linewidth]{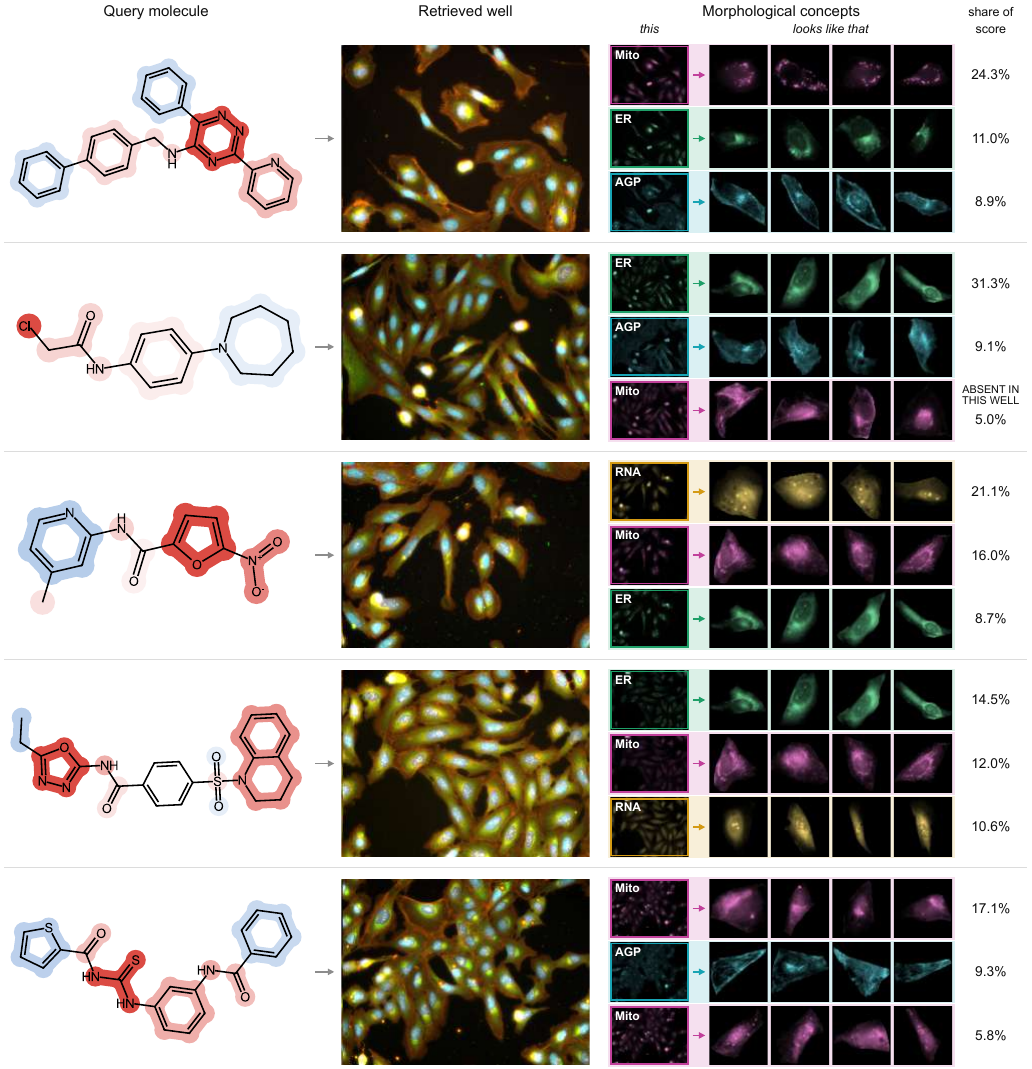}
  \caption{\textbf{Retrieval examples with explanations from BRUSH, Molecule\,$\to$\,Well.}
  Each row is a query molecule (left) and the well that BRUSH retrieves (middle). The molecule shows the molecular attribution: red and blue mark fragments that increase and decrease the molecule--well matching score, respectively (darker: larger contribution). Right: the three concepts with the largest share of the matching score, each shown with the corresponding imaging channel of the retrieved well (\emph{this}) and four example cells of the concept (\emph{looks like that}). Concepts marked \emph{absent in this well} are absent from the well, and the molecule also predicts them to be absent, this agreement adds to the matching score as well.}
  \label{fig:supp_retrieval_mol_to_well}
\end{figure*}

\begin{figure*}[t]
  \centering
  \includegraphics[width=\linewidth]{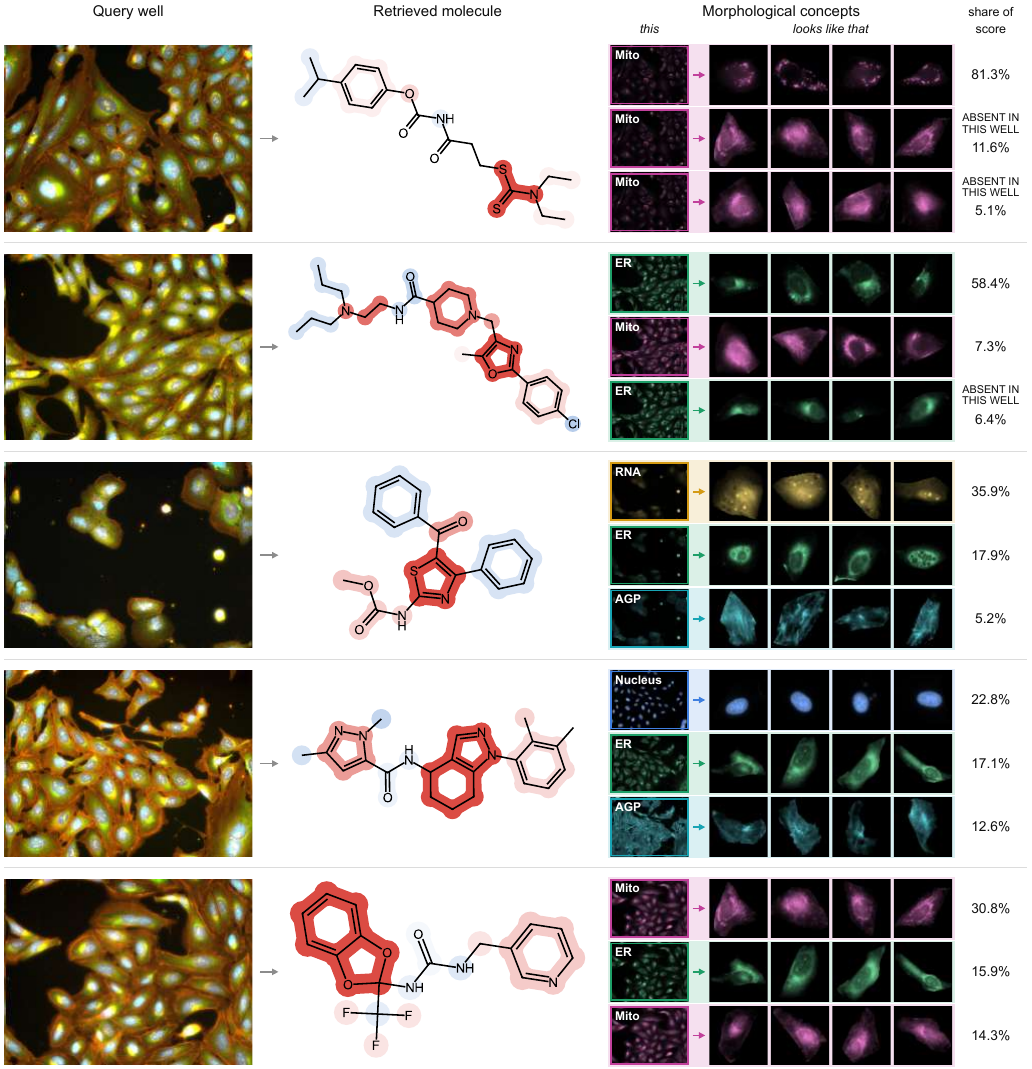}
  \caption{\textbf{Retrieval examples with explanations from BRUSH, Well\,$\to$\,Molecule.} Each row is a query well (left) and the molecule that BRUSH retrieves (middle), shown with its molecular attribution. Concepts as in   Fig.~\ref{fig:supp_retrieval_mol_to_well}.}
  \label{fig:supp_retrieval_well_to_mol}
\end{figure*}

\begin{figure*}[htbp]
    \centering
    \includegraphics[width=0.80\textwidth]{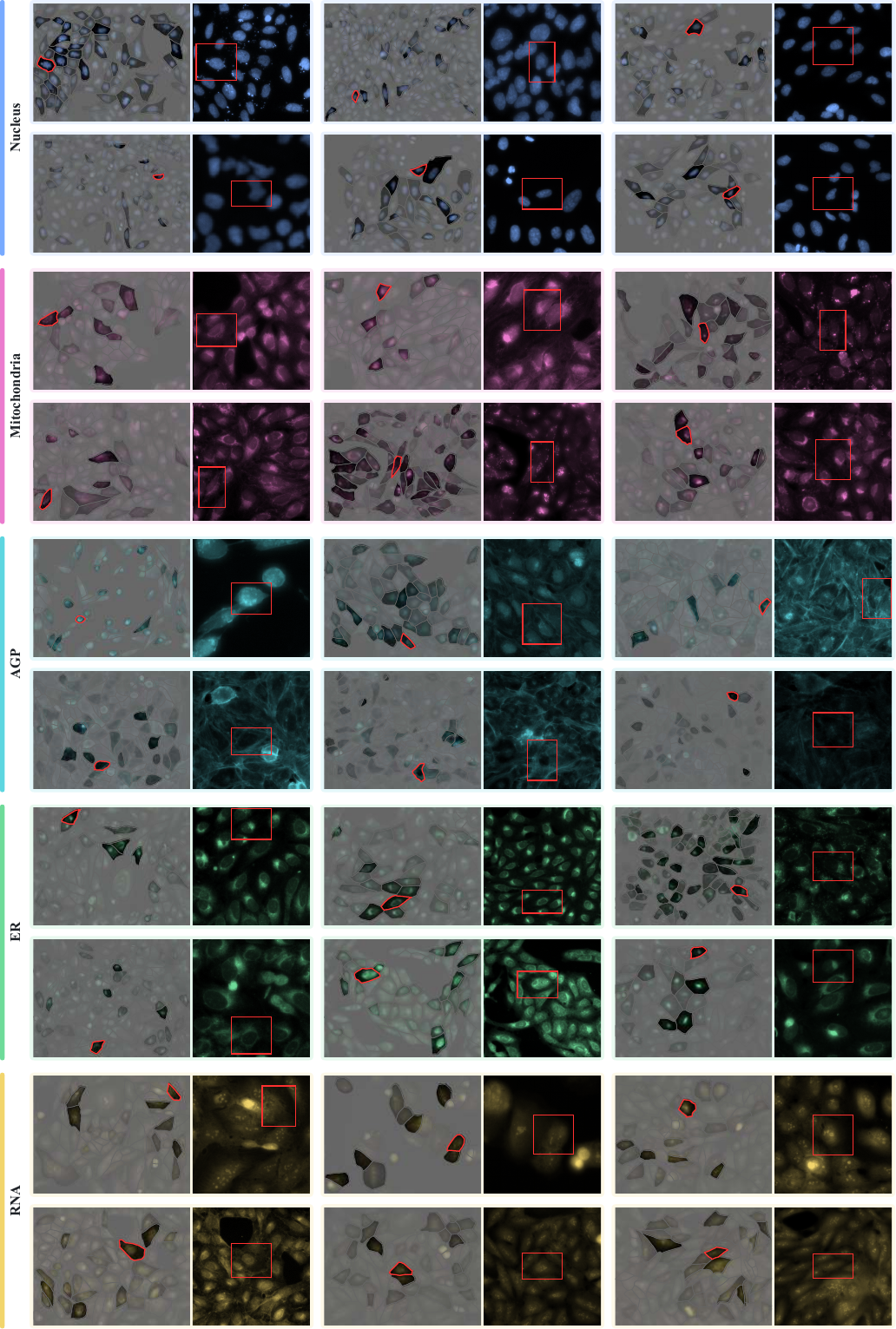}
    \caption{\textbf{Concept activations in imaging sites.} Six selected concepts for each of the five channels. For each concept, the left image shows one imaging site in which every segmented cell is shaded by its activation of the concept: cells with a low activation are covered in gray, and cells with a high activation show the stain.}
    \label{fig:atlas6_all_q}
\end{figure*}

\begin{figure*}[htbp]
    \centering
    \includegraphics[width=0.92\textwidth]{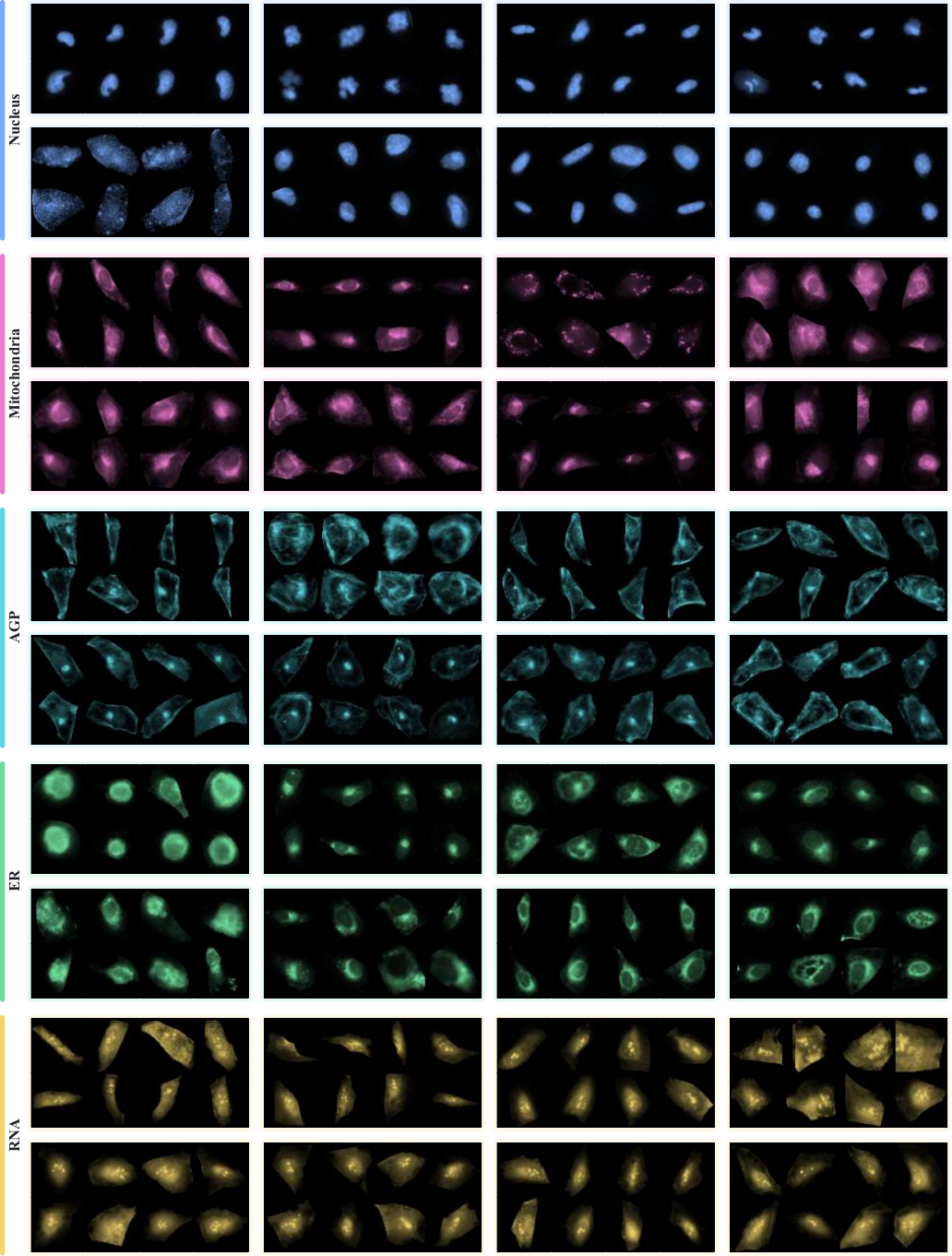}
    \caption{\textbf{Example cells of concepts.} Eight selected concepts per channel. Each tile shows the eight training cells with the highest activation for that concept. Every cell is shown in the channel of the concept, with the pixels outside its mask set to zero.}
    \label{fig:concepts_prototypes}
\end{figure*}

\Cref{fig:supp_retrieval_mol_to_well,fig:supp_retrieval_well_to_mol} show example retrievals of held-out compounds with their explanations: five per direction, each ranked first by BRUSH. \Cref{fig:atlas6_all_q} shows concepts of each channel in whole imaging sites, with every cell shaded by its activation (low: gray, high: stain). \Cref{fig:concepts_prototypes} shows eight concepts per channel, each by the eight cells that activate it most.

\end{document}